\pdfoutput=1
\documentclass[Afour,sageh,times]{sagej}
\usepackage{amsmath,amsfonts}
\usepackage[noend,ruled,linesnumbered]{algorithm2e}
\usepackage{array}
\usepackage{textcomp}
\usepackage{url}
\usepackage{verbatim}

\usepackage{xspace}
\usepackage{arydshln}
\usepackage{gensymb}
\usepackage{amssymb}
\usepackage{pifont}
\usepackage{color}
\usepackage{xcolor}

\usepackage{bm}
\usepackage{bbm}
\usepackage{ulem}

\usepackage{multirow}
\usepackage{alltt}
\usepackage[linktoc=all,colorlinks,bookmarksopen,bookmarksnumbered,citecolor=blue,urlcolor=blue]{hyperref}
\usepackage{cleveref}

\usepackage{float}
\usepackage{enumerate}
\usepackage{siunitx}
\usepackage{epstopdf}
\usepackage{pbox}
\usepackage{booktabs}
\usepackage{nicematrix}
\usepackage{makecell}
\usepackage{ctable}
\usepackage{xparse}
\usepackage{threeparttable}

\usepackage{latexsym,ifthen,rotating,calc,textcase}
\usepackage{natbib}
\usepackage{endnotes}

\newcommand\BibTeX{{\rmfamily B\kern-.05em \textsc{i\kern-.025em b}\kern-.08em
T\kern-.1667em\lower.7ex\hbox{E}\kern-.125emX}}

\def\volumeyear{2026}

\makeatletter
\DeclareRobustCommand\onedot{\futurelet\@let@token\@onedot}
\def\@onedot{\ifx\@let@token.\else.\null\fi\xspace}
\def\eg{\textit{e.g}\onedot} 
\def\ie{\textit{i.e}\onedot}

\def\etal{\textit{et al}\onedot}

\def\journalname{Preprint}
\def\@maketitle{%
\vspace*{-34pt}%
\null%
\begin{center}
\begin{sf}
\begin{minipage}[t]{\textwidth-57.625mm}
  \vskip 12.5pt%
  {\raggedright\titlesize\textbf{\@title}\par}%
  \vskip 1.5em%
  \vskip 12.5mm%
\end{minipage}\hspace{15mm}\begin{minipage}[t]{42.625mm}
\hbox{}\scriptsize\journalname\\
\hbox{}\copyright\ The Author(s) \volumeyear
\end{minipage}
{\par\large%
  \lineskip .5em%
  {\raggedright\textbf{\@author}\par}}
\vskip 40pt%
{\noindent\usebox\absbox\par}
{\vspace{20pt}%
  {\noindent\normalsize\@keywords}\par}
\end{sf}
\end{center}
\vspace{22pt}
\par%
}
\def\ps@title{%
\def\@oddhead{\parbox{\textwidth}{\mbox{}\\[-1pt]%
\noindent\rule{\textwidth}{0.5pt}}}%
\let\@evenhead\@oddhead
\def\@oddfoot{}%
\let\@evenfoot\@oddfoot}
\def\ps@sagepage{%
\let\@mkboth\@gobbletwo
\def\@evenhead{\parbox{\textwidth}{%
\normalsize\sagesf\thepage\hfill\itshape\journalname\\[-6pt]
\noindent\rule{\textwidth}{0.25pt}}}%
\def\@oddhead{\parbox{\textwidth}{%
\normalsize\sagesf{\itshape{\leftmark}}\hfill\thepage\\[-6pt]
\noindent\rule{\textwidth}{0.25pt}}}%
\def\@evenfoot{}%
\def\@oddfoot{}}
\makeatother

\newcolumntype{M}[1]{>{\centering\arraybackslash}m{#1}}

\begin{document}

\runninghead{Lin et al.}

\title{DEMO: Deep patch proposal network and multi-factor optimization for event-inertial odometry}

\author{Fuling Lin\affilnum{1,}$^{*}$, Weipeng Guan\affilnum{1,}$^{*}$, Peiyu Chen\affilnum{1}, Yi Zhou\affilnum{2}, Peng Lu\affilnum{1}}

\affiliation{\affilnum{1}Adaptive Robotic Controls Lab (ArcLab), Department of Mechanical Engineering, The University of Hong Kong, Hong Kong SAR, China\\
\affilnum{2}Neuromorphic Automation and Intelligence Lab (NAIL), School of AI \& Robotics, Hunan University, Changsha 410012, China\\
\\
$^{*}$Authors are with equal contributions}

\corrauth{Peng Lu, The University of Hong Kong, Hong Kong SAR, China.}

\email{lupeng@hku.hk}

\begin{abstract}

Event cameras offer a promising solution for pose tracking during high-speed motion and high dynamic range situations.
Nevertheless, the sparse and motion-dependent nature of event data still poses significant challenges to both conventional and learning-based methods.
To address this, we introduce DEMO, an innovative framework that integrates an event-based deep patch proposal network (PPN) with multi-factor optimization.
The PPN identifies informative event patches from the feature representation used for data association, improving the consistency between patch proposal and correspondence estimation.
Additionally, a cascaded non-maximum suppression (CasNMS) sampling strategy is proposed to select high-confidence patches with broad spatial coverage from the PPN score map.
A unified sparse learning-optimization framework is further developed to seamlessly integrate the learning-based frontend with a factor graph optimization backend, decoupling the frontend via a differentiable bundle adjustment layer for flexible multiple constraint incorporation.
The design enables tight integration of multi-factor optimization (e.g., IMU) and incorporates camera-proximity associations to enhance long-term consistency.
Extensive experiments across diverse event-based real-world benchmarks demonstrate the state-of-the-art performance of the DEMO system.
Specifically, we achieve remarkable reductions in pose tracking error, decreasing it by 75\% on the UZH-FPV and by 67\% on the Stereo-HKU compared to existing event-based benchmarks.
Video demos and code are available at: \url{https://demo-eio.github.io/}.

\end{abstract}


\maketitle
\section{Introduction}
\label{sec:intro}

Event cameras, a bio-inspired technology of silicon retinas, are novel visual sensors that asynchronously report pixel-wise intensity changes with microsecond temporal resolution~\citep{Posch2014IEEE_EventCamera,Gallego2022TPAMI_EventCamera}.
Unlike conventional frame-based cameras that capture image sequences,
event cameras capture logarithmic brightness changes asynchronously without relying on a fixed sampling rate.
This sensing mechanism offers compelling advantages, including high dynamic range, low latency, high temporal resolution, and the potential to mitigate motion blur, which make event cameras a promising alternative to frame-based cameras for simultaneous localization and mapping (SLAM) in challenging scenarios, such as high-speed motion and adverse illumination environments.

Similar to frame-based methods~\citep{Mur-Artal2015TRO_ORB-SLAM,Forster2017TRO_SVO,Engel2018TPAMI_DSO,Qin2018TRO_VINSMono}, conventional event-based SLAM can be classified into three primary categories: (i) feature-based methods~\citep{Rebecq2017BMVC_EventFrame,Vidal2018RAL_UltimateSLAM,Chen2023RAL_ESVIO,Guan2024TASE_PL-EVIO}, which detect and track handcrafted features from events to minimize reprojection errors; (ii) direct-based methods~\citep{Rebecq2017RAL_EVO,Hidalgo-Carrio2022CVPR_EDS,Niu2025TRO_ESVO2}, which directly utilize all events to minimize photometric errors or leverage the generative model of events; and (iii) hybrid approaches~\citep{Guan2024AIS_EVI-SAM}, which combine aspects of both.
However, the irregular and sparse structure of event data continues to hinder these methods from establishing robust and consistent data associations, particularly under incomplete observations or sudden motion variations.

Recently, learning-based visual SLAM methods~\citep{Teed2021NeurIPS_DROID,Teed2023NeurIPS_DPVO} have demonstrated remarkable performance through leveraging deep neural networks for powerful feature representation and robust data associations.
Capitalizing on these developments, DEVO~\citep{Klenk20243DV_DEVO} achieves substantial accuracy improvements in the event modality.
It adopts the patch-based structure from DPVO~\citep{Teed2023NeurIPS_DPVO} to avoid costly dense event correspondences and integrates a learned patch selector to mitigate the random sampling strategy of DPVO.
However, DEVO selects patches using a scoring module that is separate from the feature representation used to establish subsequent correspondences.
This separation introduces a \textit{receptive field misalignment}: patches assigned high confidence by the selector may not always provide reliable matching cues for downstream pose estimation.
Moreover, the inherent randomness of multinomial sampling~\citep{Klenk20243DV_DEVO} introduces variations in patch selection, even under identical predicted scores, thereby causing unstable patch association.

On the other hand, monocular visual-only systems struggle with inherent scale ambiguity, while they encounter challenges in cross-modal data interaction and fusion when extended to multi-modal modalities.
Conventional methods~\citep{Rebecq2017BMVC_EventFrame,Guan2022IROS_EVIO,Chen2023RAL_ESVIO,Niu2025TRO_ESVO2} naturally integrate an inertial measurement unit (IMU), as the minimal configuration, to recover the metric scale and enhance the accuracy and robustness of the visual SLAM.
To leverage the robust learning-based event data association and benefit from the inertial constraints but without requiring IMU training, DEIO~\citep{Guan2025ICCVW_DEIO} proposes a learning-optimization combined framework that improves robustness and accuracy compared to DEVO.
However, it reuses DEVO's pretrained weights without redesigning the frontend and thus inherits the receptive field misalignment issue.
It also lacks a mechanism to correct accumulated pose drift.

Motivated by these limitations, we propose DEMO, a monocular event-inertial odometry framework that revisits both event patch proposal in the frontend and multi-factor optimization in the backend.
DEMO derives patch proposals from the representation used for matching and integrates the resulting event constraints with inertial and camera-proximity factors in a unified optimization problem.
This design improves the reliability of sparse event correspondences while preserving the flexibility of factor graph optimization.
To maintain generalization capability, the learnable frontend is trained only on synthetic event data and then coupled with the multi-factor backend for real-world deployment.
Our main contributions are summarized as follows:

\begin{enumerate}

\item
We propose DEMO, a novel EIO that integrates a learning-based frontend with a factor graph optimization backend.

\item 
We propose a novel event-based PPN that shares weights with the feature extraction network, thereby generating cost-free patch proposals while inherently eliminating the issue of receptive field misalignment.
It is trained end-to-end with a dedicated supervised loss and enhanced with a CasNMS sampling strategy to ensure consistent patch selection across the same predicted scores.

\item
We propose a unified and general sparse learning-optimization framework.
Leveraging sparse event constraints from a differentiable bundle adjustment (DBA) layer, it flexibly incorporates multiple factors, including inertial measurements for metric-scale pose estimation and camera-proximity factors for improving long-term consistency.

\item 
Comprehensive experiments on four challenging event-based real-world benchmarks demonstrate the superior performance of DEMO.
The source code is released to foster further research.

\end{enumerate}

\section{Related Work}
\label{section: Related Work}

\subsection{Traditional Event-based SLAM}

Traditional event-based SLAM methods can be organized by how they relate event observations to scene geometry for state estimation.
Direct methods avoid explicit pairwise matching by optimizing residuals between event-induced measurements and a reference representation, whereas feature-based methods explicitly establish correspondences across time or views from geometric primitives.

\subsubsection{Direct-based methods:}
In direct methods, the reference representation and residual model jointly determine how event measurements are associated with scene structure.
EVO~\citep{Rebecq2017RAL_EVO} uses EMVS~\citep{Rebecq2018IJCV_EMVS} to build an online semi-dense 3D edge map, and tracks the camera by aligning its projected edge template with a binary event image accumulated from recent events.
Photometric methods define the association through the event generation model.
Gallego~\etal.~\citep{Gallego2018TPAMI} track an event camera from photometric depth maps with a Bayesian event-generation model, whereas Bryner~\etal.~\citep{Bryner2019ICRA} use a photometric 3D map and estimate motion by aligning observed and predicted brightness changes.
EDS~\citep{Hidalgo-Carrio2022CVPR_EDS} further couples events with intensity frames, comparing brightness increments predicted from 3D points with event-induced observations and refining poses and depth through photometric bundle adjustment.
Cross-modal methods improve the reference by using geometric priors from complementary sensors.
Zuo~\etal.~\citep{Zuo2024TRO} build semi-dense 3D priors and register event-camera poses through polarity-aware 3D-2D edge alignment with signed time-surface maps.
Another way to obtain the reference without external priors is to infer it online from stereo event streams.
ESVO~\citep{Zhou2021TRO_ESVO} estimates semi-dense 3D edge structure from stereo time surfaces and establishes implicit association by registering the warped semi-dense map to the negative of the current left time surface.
Building upon ESVO, Niu~\etal.~\citep{Niu2024ICRA_ESVIOAA,Niu2025TRO_ESVO2} incorporate IMU measurements and adaptive event accumulation to improve event preprocessing, stereo depth estimation, and pose registration.
The association quality of direct methods is therefore limited by the reliability of the chosen representation and residual model.

\subsubsection{Feature-based methods:}
In contrast, feature-based methods make data association explicit by extracting geometric primitives, maintaining their correspondences across time or views, and using the resulting tracks in geometric residuals.
Early methods track features directly in the event stream.
Zhu~\etal.~\citep{Zhu2017CVPR_EVIO} associate events with local feature tracks and fuse them with IMU measurements in a filtering framework.
However, maintaining long-lived tracks directly from raw events remains difficult under sparse and motion-dependent observations.
Some methods accumulate events into image-like representations and reuse frame-based detectors and trackers for correspondence construction~\citep{Rebecq2017BMVC_EventFrame,Vidal2018RAL_UltimateSLAM}.
This strategy enables standard feature tracks and reprojection residuals, but makes the association quality dependent on event accumulation and motion compensation.
Mueggler~\etal.~\citep{Mueggler2018TRO_Continuous-Time} further handle asynchronous measurements with a continuous-time trajectory, allowing event and inertial observations to be associated at their native timestamps.
Another line of work improves explicit association by enriching the geometric primitives used for matching.
Mono-EIO~\citep{Guan2022IROS_EVIO} uses event-corner features for graph-based visual-inertial optimization, while PL-EVIO~\citep{Guan2024TASE_PL-EVIO} augments point associations with event-based line features.
Chamorro~\etal.~\citep{Chamorro2022RAL,Chamorro2023CVPRW} further exploit line primitives by associating events with projected 3D lines.
Multi-sensor systems extend the correspondence structure across views and modalities.
ESVIO~\citep{Chen2023RAL_ESVIO} constructs temporal and spatial event-corner correspondences across stereo streams, while Choi~\etal.~\citep{Choi2025RAL} combines event-based point and line features with frame-based point features to strengthen multi-modal feature association.
Hybrid systems further combine explicit feature correspondences with implicit direct alignment.
EVI-SAM~\citep{Guan2024AIS_EVI-SAM} uses feature-based reprojection constraints for long-term association and direct relative-pose constraints for short-term inter-frame registration.
Feature-based methods provide explicit data associations, but the reliability of such associations depends on primitive extraction and correspondence maintenance.
Both processes remain sensitive to the sparse and motion-dependent nature of event streams, making stable association difficult in complex scenes.

\subsection{Learning Event-based SLAM}

Learning-based methods have recently emerged as a promising alternative for event-based SLAM, aiming to estimate motion directly from raw event data or to extract deep features for data association through data-driven models.
Zhu~\etal.~\citep{Zhu2019CVPR_Voxel} pioneer the first end-to-end learning framework for event-based egomotion estimation, where a neural network predicts camera motion directly from a pair of event volumes.
Ye~\etal.~\citep{Ye2020IROS} extend the SfMLearner~\citep{Zhou2017CVPR} framework to the event domain by employing separate depth and pose networks for event-based optical flow estimation, where supervision is derived from the warping error between the reference frame and its inversely warping neighboring frames.
However, these methods suffer from poor generalization beyond the training scenarios, which restricts their practical applicability.
To improve robustness, several approaches~\citep{Soliman2024TIV_DH-PTAM,Chen2025arXiv_SuperEIO,Burkhardt2025arXiv_SuperEvent} adopt deep neural networks for feature extraction and description in the estimation pipeline.
Specifically, DH-PTAM~\citep{Soliman2024TIV_DH-PTAM} utilizes the SuperPoint detector~\citep{DeTone2018CVPRW_SuperPoint} directly, whereas SuperEIO~\citep{Chen2025arXiv_SuperEIO} and SuperEvent~\citep{Burkhardt2025arXiv_SuperEvent} extend SuperPoint to the event domain by learning event-specific keypoints and descriptors for feature matching.

A more recent line of learning-based VO converges on DPVO~\citep{Teed2023NeurIPS_DPVO}, which replaces dense feature maps with a sparse set of image patches that are tracked across frames through a recurrent update operator and optimized via DBA.
This patch-based representation retains the benefits of learned feature matching while keeping optimization lightweight, and has become a common backbone for recent event-based VO methods.
DEVO~\citep{Klenk20243DV_DEVO} extends DPVO to the event domain by incorporating a voxel-based representation of events to estimate sparse patch-level optical flow for DBA, demonstrating strong generalization from synthetic training data to several real-world event-based benchmarks.
RAMP-VO~\citep{Pellerito2024IROS_RAMPVO} also builds upon DPVO, using RAMP encoders to fuse events and image data within the same patch-based pipeline.
However, the absolute scale remains unobservable in these monocular VO systems without additional information or inertial measurements.
DEIO~\citep{Guan2025ICCVW_DEIO} further extends the DEVO pipeline by incorporating IMU measurements into the DBA, introducing the first learning-based EIO that handles scale ambiguity while retaining the same patch-based frontend.

For these patch-based event methods, the quality of selected patches directly determines the reliability of learned event-to-event associations.
Since event data are sparse and motion-dependent, reliable association requires patches to be placed in regions that provide discriminative features for optical flow estimation.
However, existing methods address this requirement only partially.
RAMP-VO~\citep{Pellerito2024IROS_RAMPVO} selects patches based on event counts, which do not necessarily correspond to task-optimal regions.
DEVO~\citep{Klenk20243DV_DEVO} introduces a learned patch selector, but its scoring branch is architecturally separate from the feature extractor used for optical flow estimation and captures a narrower spatial context, leading to a receptive field misalignment that reduces the reliability of selected patches.
DEIO~\citep{Guan2025ICCVW_DEIO} inherits this limitation as it reuses the pretrained DEVO frontend.

Against this backdrop, our proposed DEMO couples patch proposal to the feature representation used for correspondence estimation.
Its PPN predicts patch scores directly from the matching features, aligning the scoring and matching receptive fields and resolving the misalignment in DEVO that DEIO inherits through reuse of the DEVO frontend.
A supervised score loss regresses predicted scores to a derived confidence target based on geometric projection agreement, producing more discriminative patch--background responses than DEVO's weakly separated patch scores.
To reduce the variability of stochastic patch selection, DEMO uses deterministic CasNMS, yielding repeatable patch sets for fixed score maps and improving pose-estimation stability.
The backend extends DEIO's event--inertial factor graph with camera-proximity factors, providing a flexible formulation for incorporating complementary constraints into state estimation.
The resulting multi-factor optimization is solved using a CUDA-accelerated implementation.

\begin{figure*}[tb]
    \centering
    \includegraphics[width=2\columnwidth]{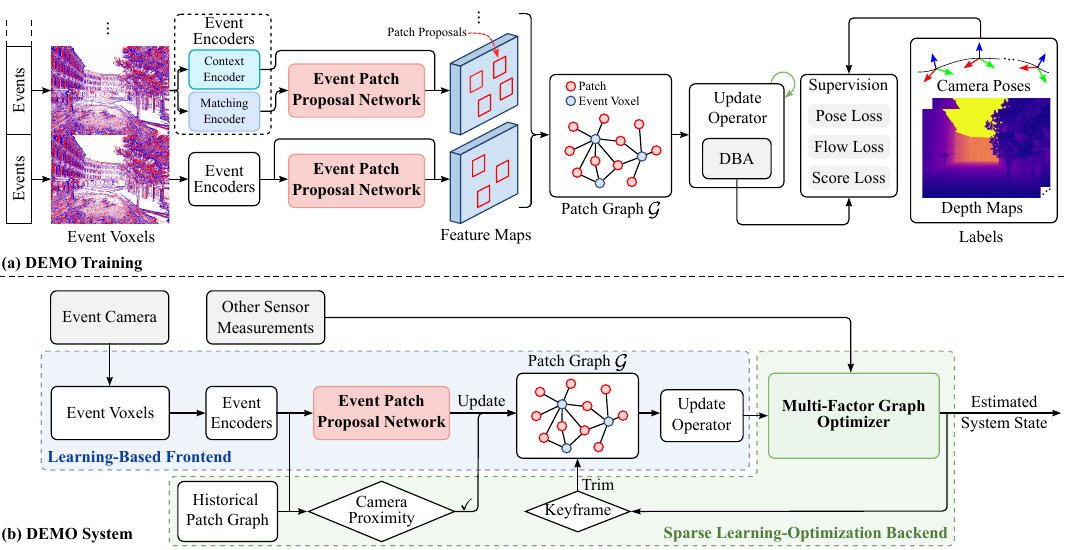}
    \caption{
        Overview of our proposed DEMO system.
        It integrates an event-based PPN with multi-factor optimization, decoupling the frontend via a DBA layer for flexible multiple constraint incorporation.
        (a) During training, a unified event-based network is trained to provide robust data associations of sparse event patches. 
        The proposed PPN highlights the coordinates of patches that contribute to estimating patch trajectories. 
        It shares convolutional layers with the event matching feature encoder to eliminate the receptive field misalignment between the sampling and feature spaces.
        (b) At runtime, the Hessian information, derived from the DBA layer in the update operator, is utilized to tightly integrate event patch correspondence with other constraints (\eg, inertial and proximity-induced constraints) through an event patch-based co-visibility factor graph optimization.
    }
    \label{fig:framework_overview}
\end{figure*}

\section{System Overview}
\label{sec:overview}

The structure of the proposed event-inertial odometry, DEMO, is illustrated in Fig.~\ref{fig:framework_overview}. 
DEMO outlines an effective integration of a learning-based frontend and a geometrically constrained backend using factor graph optimization.
The system preprocesses asynchronous events into a voxel-based representation, enabling compatibility with convolutional networks for event feature encoding (Sec.~\ref{subsec:event}). 
A novel event-based patch proposal network is specifically tailored to generate event patch proposals with predicted scores indicating whether a patch contributes to optical flow and pose estimation (Sec.~\ref{subsec:ppn}). 
After extracting aligned patch features and constructing a patch graph within a temporal window, a deep recurrent update operator is applied to estimate the sparse event flow. 
The learnable modules in DEMO are trained offline with synthetic event data (Sec.~\ref{subsec:frontend_training}).

The sparse learning-optimization framework in DEMO formulates the system state estimation as a nonlinear factor graph optimization to tightly integrate multiple factors.
Event factors are formulated as Hessian constraints derived from a DBA layer that incorporates the predicted optical flow (Sec.~\ref{subsec:event_factor}). 
In addition to maintaining a local patch graph within the sliding window, camera-proximity associations are periodically detected by evaluating the camera's previously visited locations, thereby enhancing long-term consistency (Sec.~\ref{subsec:lc_factor}). 
In parallel, inertial measurements are preintegrated between consecutive frames to provide motion priors, and the resulting IMU factors are tightly integrated into the factor graph (Sec.~\ref{subsec:imu_factor}). 
The proposed marginalization mechanism separates the marginalization of event and inertial measurements. 
Specifically, event factors are implicitly propagated by Hessian matrix construction, while inertial measurements are explicitly marginalized to produce marginalization factors (Sec.~\ref{subsubsec:margin_factor}).
Through optimizing the unified co-visibility factor graph incorporating multiple factors, the camera poses and patch depths are jointly estimated, with keyframes selected based on the evaluation of optical flow magnitude (Sec.~\ref{subsec:system_details}).

\section{Learning-Based Frontend}
\label{sec:frontend}

The frontend of the proposed DEMO is designed to estimate sparse optical flow in the event field and to construct patch-based correspondences, which serve as event constraints for the DEMO backend.
It mainly comprises three components: event encoders, an event patch proposal network, and an update operator, as illustrated in Fig.~\ref{fig:framework_overview}~(a).

\subsection{Event Patch Graph}
\label{subsec:event}
The event patch graph in DEMO follows the sparse patch-based formulation used in DPVO~\citep{Teed2023NeurIPS_DPVO} and DEVO~\citep{Klenk20243DV_DEVO}. 
To make the subsequent formulations self-contained, we briefly revisit the patch graph model in this subsection.

\subsubsection{Event Encoding:}
\label{subsubsec:event_encoding}
Event cameras operate asynchronously, recording per-pixel brightness changes in the form of event streams where each event represents a polarity $p$ observed at pixel $(x, y)$ and timestamp $t$. 
The polarity $p = 1$ indicates an increase in brightness, while $p = -1$ indicates a decrease.
The resulting asynchronous events form a set of tuples $(x,y,t,p)$, which are partitioned into short-term segments according to a predefined temporal interval $\Delta f$.
To address the irregular and asynchronous nature of event data, we adopt a voxel-based representation~\citep{Zhu2019CVPR_Voxel} to convert each event segment $\{(x, y, t, p)\mid t \in [t_i - \Delta f, t_i]\}$ into a structured three-dimensional tensor $\mathbf{E}_{i} \in \mathbb{R}^{D \times H \times W}$, where $D$ denotes the number of temporal bins used to discretize the interval.
By transforming asynchronous events into voxel grids, the task of estimating optical flow in the event domain from segment $i$ to segment $j$ can be reformulated as predicting flow between their corresponding voxel representations $\mathbf{E}_{i}$ and $\mathbf{E}_{j}$.
Besides, this transformation enables convolutional networks to effectively extract the spatiotemporal features of event voxels, providing a compact representation for event segments.
In this work, two encoders derived from the first two residual blocks of ResNet~\citep{He2016CVPR_ResNet,Klenk20243DV_DEVO}, differing in hidden dimensions but sharing the same spatial downsampling factor of 4, are utilized as event encoders to extract context features $\mathbf{F}_{\text{c}}\in\mathbb{R}^{D_{\text{c}}\times \frac{H}{4}\times \frac{W}{4}}$ and matching features $\mathbf{F}_{\text{m}}\in\mathbb{R}^{D_{\text{m}}\times \frac{H}{4}\times \frac{W}{4}}$, respectively.
The context feature encodes information around the neighborhood of each patch, while the matching feature facilitates establishing event correspondences over different event segments.
These features are further utilized to estimate the optical flow across the event patch graph.

\begin{figure}[t]
    \centering
    \includegraphics[width=\columnwidth]{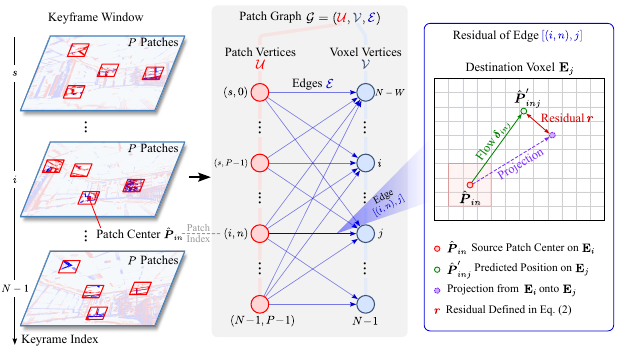}
    \caption{
    Illustration of the event patch graph.
    The graph $\mathcal{G}=(\mathcal{U},\mathcal{V},\mathcal{E})$ connects patch vertices $\mathcal{U}$ to event voxel vertices $\mathcal{V}$, where each directed patch-level edge $[(i,n),j]\in\mathcal{E}$ induces a residual Eq.~(\ref{eq:proj_residual}).
    }
    \label{fig:patch_vis}
\end{figure}

\subsubsection{Patch Graph:}
\label{subsubsec:patch}
Although dense optical flow provides redundancy that can mitigate incorrect matches, it is less effective in scenes where events are spatially sparse.
To achieve a better trade-off between accuracy and efficiency, we leverage sparse patch-based matching and represent the scene using a structured patch graph~\citep{Teed2023NeurIPS_DPVO}.
Each event patch $\boldsymbol{P} \in \mathbb{R}^{p^2 \times 2}$ of size $p \times p$ is defined as a local grid of pixel coordinates centered at 
$\hat{\boldsymbol{P}} = [\hat{x}, \hat{y}]$:
\begin{equation}
    \boldsymbol{P} = 
        \left[
            (\hat{x} + \delta x, \hat{y} + \delta y) 
            \middle| 
            \delta x, \delta y\in
            \left[
                -\left\lfloor \frac{p}{2} \right\rfloor, \left\lfloor \frac{p}{2} \right\rfloor 
            \right] \cap \mathbb{Z}
        \right]
\end{equation}
where all pixels within the patch share the same inverse depth $d_{in}\in\mathbb{R}_{+}$.
We index keyframes globally and denote the most recent keyframe index by $N-1$. The event patch graph is modeled as a directed bipartite graph $\mathcal{G}=(\mathcal{U},\mathcal{V},\mathcal{E})$, where $\mathcal{U}$ and $\mathcal{V}$ contain the patch and target event-voxel vertices participating in the graph, respectively, as illustrated in Fig.~\ref{fig:patch_vis}. We denote the $n$-th patch hosted by source event voxel $i$ by $(i,n)\in\mathcal{U}$. The edge set $\mathcal{E}\subseteq\{[(i,n),j]\mid(i,n)\in\mathcal{U},\ j\in\mathcal{V}\}$ records the selected sparse projection associations from source patches to target event voxels.
For clarity, we define $\mathcal{N}_{ij}=\{n\mid[(i,n),j]\in\mathcal{E}\}$ and $\mathcal{E}_{\mathrm{pair}}=\{(i,j)\mid\mathcal{N}_{ij}\neq\varnothing\}$ to group observations by source and target frames.
Each pair $(i,j)$ thus represents all patch-level edges from frame $i$ to frame $j$, while $\mathcal{E}$ retains its original patch-level meaning. We further define $\mathcal{I}=\{i\mid\exists j:\,(i,j)\in\mathcal{E}_{\mathrm{pair}}\}$ as the source-frame indices represented in the graph.

Leveraging the extracted convolutional features of patches, we apply the recurrent update operator~\citep{Teed2023NeurIPS_DPVO} to all patch-level edges in the graph $\mathcal{G}$ to estimate the patch flow $\boldsymbol{\delta}_{inj}\in\mathbb{R}^{2}$ from the center of each source patch $\hat{\boldsymbol{P}}_{in}$ to its projected location on the corresponding destination event voxel $\mathbf{E}_j$.
For an edge $[(i,n),j]$, the predicted patch center $\hat{\boldsymbol{P}}'_{inj}=\hat{\boldsymbol{P}}_{in}+\boldsymbol{\delta}_{inj}$ is a fixed target during each DBA solve. Using world-to-camera poses $\boldsymbol{T}_{w}^{c_i},\boldsymbol{T}_{w}^{c_j}\in\mathbb{SE}(3)$, the patch residual is
\begin{equation}\label{eq:proj_residual}
    \boldsymbol{r}_{inj}(\boldsymbol{T}_{w}^{c_i},d_{in},\boldsymbol{T}_{w}^{c_j})
    = \Pi\!\left[\boldsymbol{T}_{c_i}^{c_j}
    \Pi^{-1}\!\left(\hat{\boldsymbol{P}}_{in},d_{in}\right)\right]
    \!-\!\hat{\boldsymbol{P}}'_{inj}.
\end{equation}
Here, $\boldsymbol{T}_{c_i}^{c_j}=\boldsymbol{T}_{w}^{c_j}(\boldsymbol{T}_{w}^{c_i})^{-1}$ denotes the transform from camera frame $i$ to frame $j$, and $\Pi(\cdot)$ is the pinhole projection function. The grouped event factor for frame pair $(i,j)$ aggregates the residuals of all patches in $\mathcal{N}_{ij}$ as
\begin{equation}\label{eq:event_pair_cost}
    \begin{aligned}
    E_{\mathrm{event}}^{(i,j)}(\boldsymbol{T}_{w}^{c_i},\boldsymbol{d}_{i},\boldsymbol{T}_{w}^{c_j})
    &=\frac{1}{2}\sum_{n\in\mathcal{N}_{ij}}
    \left\|\boldsymbol{r}_{inj}\right\|^2_{\operatorname{diag}(\boldsymbol{\omega}_{inj})}\\
    &=\frac{1}{2}\left\|\boldsymbol{r}_{\mathrm{event}}^{(i,j)}\right\|^2_{\boldsymbol{W}_{\mathrm{event}}^{(i,j)}}.
    \end{aligned}
\end{equation}
The vector $\boldsymbol{r}_{\mathrm{event}}^{(i,j)}$ stacks the residuals $\boldsymbol{r}_{inj}$ for $n\in\mathcal{N}_{ij}$, and $\boldsymbol{W}_{\mathrm{event}}^{(i,j)}$ is diagonal with entries formed by stacking the component-wise confidence weights $\boldsymbol{\omega}_{inj}$ in the same order.
These weights are predicted by the update operator.
We use $\boldsymbol{d}_{i}$ for the vector of inverse depths of the patches hosted by source frame $i$.

Let $\mathcal{W}=\{N-W,\ldots,N-1\}$ denote the most recent $W$ keyframes in the local optimization window. Poses within $\mathcal{W}$ are optimized, whereas poses outside this window are held at their stored estimates. Accordingly, $\widetilde{\boldsymbol{T}}_{w}^{c_\ell}$ denotes a variable pose for $\ell\in\mathcal{W}$ and the stored estimate $\overline{\boldsymbol{T}}_{w}^{c_\ell}$ otherwise.
The DBA objective can then be written over frame pairs as
\begin{equation}\label{eq:dba}
\begin{aligned}
    &\big\{
        \{ {\boldsymbol{T}_{w}^{c_k}}' \}_{k\in\mathcal{W}},
        \{ \boldsymbol{d}_{i}' \}_{i\in\mathcal{I}}
    \big\}
    \\&
    \quad\quad=\mathop{\arg\min}_{\substack{\{\boldsymbol{T}_{w}^{c_k}\}_{k\in\mathcal{W}}\\
    \{\boldsymbol{d}_{i}\}_{i\in\mathcal{I}}}}
    \sum_{(i,j)\in\mathcal{E}_{\mathrm{pair}}}
    E_{\mathrm{event}}^{(i,j)}(\widetilde{\boldsymbol{T}}_{w}^{c_i},\boldsymbol{d}_{i},\widetilde{\boldsymbol{T}}_{w}^{c_j}).
\end{aligned}
\end{equation}
The DBA layer therefore maps the predicted patch flows to updates of the most recent $W$ camera poses and the patch depths involved in the graph.
During DBA, invalid projected patches are assigned zero weights and do not contribute to the pose and depth update.

\subsection{Event Patch Proposal Network}
\label{subsec:ppn}
Extracting reliable event patches is essential for maintaining reliable data associations, which are crucial for the optimization in Eq.~(\ref{eq:dba}) that relies on the event patch graph $\mathcal{G}$.
Although randomly selecting patches works well for dense image data~\citep{Teed2023NeurIPS_DPVO}, this strategy becomes less effective for event data, which is inherently sparse and spatially non-uniform.
In such cases, patches may fall into non-discriminative regions with insufficient event activity, resulting in unstable feature tracking in pose estimation.

To address this limitation, we propose a PPN that selects high-confidence event patches and provides dynamic guidance for adaptively cropping relevant event regions. 
The PPN is devised to take an event voxel $\boldsymbol{E}$ as input and output $P$ center coordinates of patches $\{[\hat{x}, \hat{y}]_{n}\}_{n=0,\dots,P-1}$.
The patch proposal process can be modeled with a small fully convolutional network, followed by a sampling operation.
The fully convolutional network is employed to generate a score map, which indicates the confidence of event patches that contribute to estimating patch flows.

\begin{figure}[t]
    \centering
    \includegraphics[width=\columnwidth]{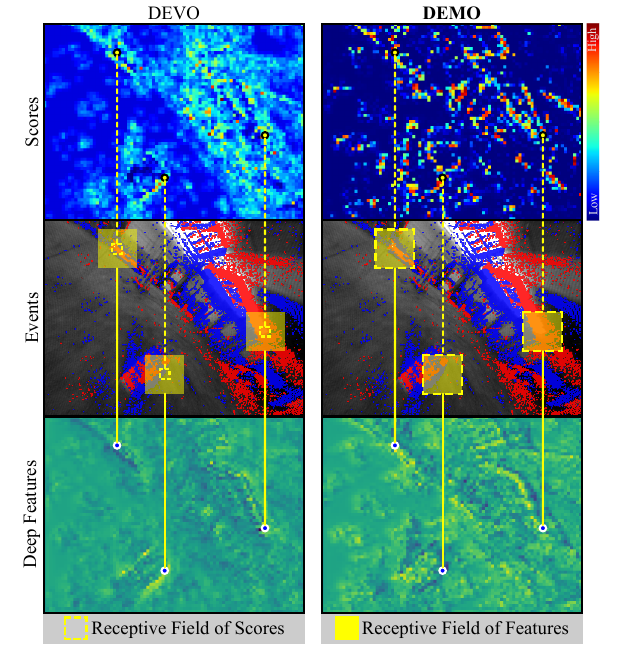}
    \caption{
    Visualization of receptive fields of the score of feature maps.
    In DEVO, the score space exhibits a fundamental discrepancy with the feature space utilized for optical flow estimation in the feature extractor.
    In contrast, our DEMO ensures consistent receptive field alignment between the scoring and feature extraction branches, leading to more reliable patch correspondence.
    }
    \label{fig:receptive_misalignment}
\end{figure}

\subsubsection{PPN:}
\label{subsubsec:ppn_design}
In the patch graph, patch features are extracted from the feature space rather than directly from raw event voxels.
Although~\citep{Klenk20243DV_DEVO} introduces an additional scoring network that operates on event voxels, this design may lead to a \textit{receptive field misalignment} between the resulting score map used for patch selection and the feature map used for patch extraction, as illustrated in Fig.~\ref{fig:receptive_misalignment}.
The misalignment arises due to differences in convolutional architectures between the scorer and the feature extractor.
For example, in our event encoders, one location on the feature map corresponds to a 51$\times$51 region of event activity in the original voxel space, whereas the score map in~\citep{Klenk20243DV_DEVO} only considers a 12$\times$12 region.
While the smaller receptive field of the scorer may act as a stricter prior for patch selection, it leads to inconsistency in local geometric representations: the scores are computed based on features that differ from those used for optical flow estimation.
To resolve this issue without introducing extra network parameters for re-analyzing event features, our PPN shares weights with the matching feature extraction network of the event encoder. 
We append two stacked 1$\times$1 convolutional layers with a ReLU activation, followed by a sigmoid activation to produce a patch score map $\boldsymbol{S}\in\mathbb{R}^{1\times\frac{H}{4}\times\frac{W}{4}}$.
This design ensures that patch scoring is fully aligned with the feature representation used in our framework, while keeping the network compact and consistent.

\subsubsection{PPN Loss Function:}
Since direct annotations of patch confidence are not available, we derive a confidence target using ground-truth camera poses and inverse depths together with the optimized estimates.
Specifically, the quality of each patch is measured by leveraging the minimum flow residual $r_{inj,\text{flow}}$ among all $p\times p$ flow residuals computed within the patch:
\begin{equation}\label{eq:flow_residual}
    \begin{aligned}
    r_{inj,\text{flow}}
    =\min_{\boldsymbol{p}\in\boldsymbol{P}_{in}}
    \Big\Vert
    &\Pi\!\left[
    \boldsymbol{T}_{c_i,\mathrm{gt}}^{c_j}
    \Pi^{-1}\!\left(\boldsymbol{p},d_{in,\mathrm{gt}}\right)
    \right]\\
    &-
    \Pi\!\left[
    {\boldsymbol{T}_{c_i}^{c_j}}'
    \Pi^{-1}\!\left(\boldsymbol{p},d_{in}'\right)
    \right]
    \Big\Vert_{\ell_{2}}
    \end{aligned}
\end{equation}
where $\boldsymbol{T}_{c_i,\mathrm{gt}}^{c_j}=\boldsymbol{T}_{w,\mathrm{gt}}^{c_j}(\boldsymbol{T}_{w,\mathrm{gt}}^{c_i})^{-1}$ and ${\boldsymbol{T}_{c_i}^{c_j}}'={\boldsymbol{T}_{w}^{c_j}}'({\boldsymbol{T}_{w}^{c_i}}')^{-1}$ denote the ground-truth and optimized relative poses, respectively.
The primed poses and inverse-depth vector are the optimized estimates from Eq.~(\ref{eq:dba}).
The scalar $d_{in,\mathrm{gt}}$ is the ground-truth inverse depth of patch $(i,n)$, and $d_{in}'$ is the corresponding component of $\boldsymbol{d}_{i}'$.
A smaller residual $r_{inj,\text{flow}}$ indicates closer agreement between the ground-truth and DBA-optimized projections for the corresponding edge.
Because the optimized poses and depths are jointly estimated over the patch graph, this residual is graph-conditioned and reflects the patch's utility within the overall odometry solution.
Accordingly, the confidence score of patch $(i,n)$ aggregates this graph-conditioned projection consistency over its outgoing edges:
\begin{equation}\label{eq:scoring_func}
    \tilde{S}_{in} 
    =
    \frac{1}{N_{in}}\sum_{\scriptstyle j:\,[(i,n),j]\in\mathcal{E}}
    \exp\left(-
        \frac{
            r_{inj,\text{flow}}
        }{\xi}
    \right)
\end{equation}
where $N_{in}$ is the number of outgoing edges from patch $(i,n)$ in $\mathcal{E}$.
$\xi$ is a hyperparameter that controls the exponential decay rate.
The scoring function Eq.~(\ref{eq:scoring_func}) serves as a derived confidence target based on the agreement between ground-truth and optimized projections across the patch graph.
We train the PPN using this derived target by minimizing the following $\ell_1$ loss:
\begin{equation}\label{eq:demo_score_loss}
    \mathcal{L}_{\text{score}}
    =
    \frac{1}{|\mathcal{U}|}\sum_{(i,n)\in\mathcal{U}}
    \left\Vert
        \boldsymbol{S}_{i}\left[(\hat{x}, \hat{y})_{n}\right] - \tilde{S}_{in}
    \right\Vert_{\ell_1}
\end{equation}
where $|\mathcal{U}|$ is the total number of patches in the patch graph.
$\boldsymbol{S}_{i}\left[(\hat{x}, \hat{y})_{n}\right]$ denotes the confidence score sampled at the $n$-th patch center coordinate from the score map $\boldsymbol{S}_{i}$, which is predicted by the PPN for event voxel $\mathbf{E}_{i}$.
During training, only edges with valid patch projections contribute to the confidence target and score loss.
The confidence target is treated as a fixed label.
Gradients are stopped through the DBA-optimized poses and inverse depths when forming $\tilde{S}_{in}$, so the score loss does not back-propagate through the DBA states.
The matching features are also detached before entering the PPN head to prevent the auxiliary scoring objective from directly altering the shared representation used for correspondence estimation.
Although the score loss is evaluated only at selected patches, these sparse examples train a shared fully convolutional mapping from representations to scores, allowing the learned scoring behavior to generalize to other spatial locations.

\begin{figure}[t]
    \centering
    \includegraphics[width=\columnwidth]{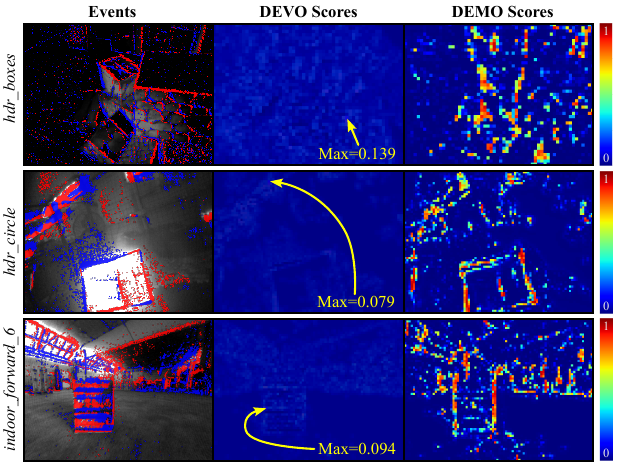}
    \caption{Scores optimized by the score loss~\citep{Klenk20243DV_DEVO} and the proposed PPN loss in Eq.~(\ref{eq:demo_score_loss}).
    Our score map exhibits stronger discriminative responses, effectively suppressing activations in event-sparse regions.
    The image is only for visualization.
    }
    \label{fig:comp_scores_map}
\end{figure}

Compared to the scorer loss in~\citep{Klenk20243DV_DEVO}, which employs an implicit supervision strategy, the proposed PPN loss function adopts an explicit supervision paradigm. 
Specifically, our design directly regresses the predicted score toward a well-defined quality target Eq.~(\ref{eq:scoring_func}), enabling more interpretable and stable optimization.
Besides, the scorer loss in~\citep{Klenk20243DV_DEVO} relies on the confidence weights $\boldsymbol{\omega}$ predicted by the update operator, which lacks direct supervision during training.
This results in an ambiguous learning signal that may lead to unreliable score predictions.
Consequently, the learned scoring function may deviate from the intended behavior. 
As shown in Fig.~\ref{fig:comp_scores_map}, its predicted scores fail to clearly distinguish foreground from background.
In contrast, the scores obtained using our proposed PPN loss are more discriminative, effectively highlighting valuable patches for tracking.

\subsubsection{Sampling Strategy:}
\label{subsubsec:casnms}
\begin{figure}[t]
    \centering
    \includegraphics[width=\columnwidth]{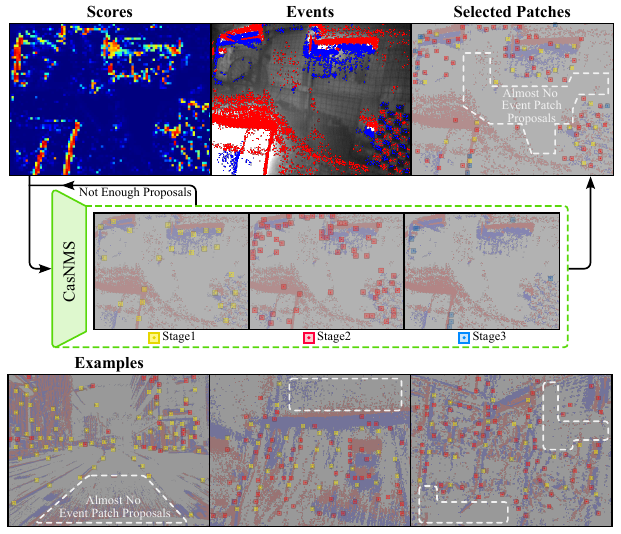}
    \caption{
    CasNMS sampling strategy.
    The sampled patches are widely distributed across the event plane, enabling better spatial coverage and diversity.
    The squares are shown only for visualization.
    In the network, patch extraction is performed directly on the downsampled feature map using a $3\times3$ neighborhood.
    }
    \label{fig:sampling_strategy}
\end{figure}

3$P$-random sampling and pooled multinomial sampling~\citep{Klenk20243DV_DEVO} are commonly adopted to select patch center coordinates, which typically prioritize locations with high confidence scores while promoting broad spatial distribution across the event plane.
However, the inherent randomness of these strategies introduces substantial variability in patch selection, resulting in inconsistent pose estimation outcomes despite the same predicted scores, primarily due to divergent sampling realizations.
To address this issue, we propose a deterministic cascaded non-maximum suppression (NMS) strategy, termed CasNMS sampling, as illustrated in Fig.~\ref{fig:sampling_strategy}.
CasNMS applies a cascaded selection procedure that stops once $P$ patch proposals are obtained.
In Stage 1, NMS with a larger radius $R_1$ is applied to suppress redundant candidates and promote broad spatial coverage of the selected proposals.
For each remaining proposal, we compute the mean and variance of confidence scores within its $R_1\times R_1$ neighborhood.
Only proposals exceeding the predefined mean and variance thresholds are retained as discriminative candidates.
If the number of valid proposals is insufficient, the scores around previously selected proposals are reset to zero to avoid duplicate sampling.
Stage 2 then applies NMS with radius 1 to collect additional proposals.
If fewer than $P$ proposals are still selected, Stage 3 fills the remaining slots with the top-scoring available locations.
The proposed CasNMS sampling strategy ensures robust and stable patch selection with broad spatial coverage.
The selected proposal locations $\{[\hat{x}, \hat{y}]_{n}\}_{n=0,\dots,P-1}$ serve as patch centers for extracting context and matching features.

\subsection{Frontend Offline Training}
\label{subsec:frontend_training}

With the patch proposal and sampling process defined, frontend training optimizes the learnable modules in Fig.~\ref{fig:framework_overview}(a): the event encoders, the PPN, and the recurrent update operator.

\subsubsection{Overall Loss:}
The overall training objective combines supervision on event camera poses, patch optical flow, and patch scores:
\begin{equation}
    \mathcal{L} = \lambda_1\mathcal{L}_{\text{pose}} + \lambda_2\mathcal{L}_{\text{flow}} + \lambda_3\mathcal{L}_{\text{score}}
\end{equation}
where $\lambda_1$, $\lambda_2$, and $\lambda_3$ are the weights balancing different loss terms. 
The score loss $\mathcal{L}_{\text{score}}$, defined in Eq.~(\ref{eq:demo_score_loss}), is supervised by the derived confidence target in Eq.~(\ref{eq:scoring_func}).
The pose loss $\mathcal{L}_{\text{pose}} $ is computed by:
\begin{equation}
    \mathcal{L}_{\text{pose}}
    = 
    \frac{1}{N_{\text{p}}}\sum_{\substack{(i,j)\in\mathcal{E}_{\mathrm{pair}}\\ i\neq j}}
    \left\Vert
        \text{Log}_{\mathbb{SE}(3)}
        \left[
            \left(\boldsymbol{T}_{c_{i},\text{gt}}^{c_{j}}\right)^{-1}
            {\boldsymbol{T}_{c_{i}}^{c_{j}}}'
        \right]
    \right\Vert
\end{equation}
where $N_{\text{p}}=|\{(i,j)\in\mathcal{E}_{\mathrm{pair}}\mid i\neq j\}|$ denotes the number of distinct-frame pairs represented in the patch graph.
$\text{Log}:\mathbb{SE}(3)\to\mathbb{R}^{6}$ computes the increment between the ground truth pose $\boldsymbol{T}_{\text{gt}}$ and the updated pose $\boldsymbol{T}'$, and the local increment is expressed in the tangent vector space at $\boldsymbol{T}_{\text{gt}}$. 
The flow loss remains patch-wise and therefore uses the original patch-level edge set. It aggregates the flow residuals from Eq.~(\ref{eq:flow_residual}) over $\mathcal{E}_{\text{f}}=\{[(i,n),j]\in\mathcal{E}\mid 0 < \vert i- j\vert\leq \Delta T_{\text{f}}\}$:
\begin{equation}
\begin{aligned}
    \mathcal{L}_{\text{flow}} 
    = 
    \frac{1}{\vert\mathcal{E}_{\text{f}}\vert}\sum_{[(i,n),j]\in\mathcal{E}_{\text{f}}} 
    r_{inj,\text{flow}}
\end{aligned}
\end{equation}
where $\vert\mathcal{E}_{\text{f}}\vert$ denotes the number of edges in $\mathcal{E}_{\text{f}}$ and $\Delta T_{\text{f}}$ is the maximum allowable temporal gap for patch flow estimation.

\subsubsection{Model:}
\label{subsubsec:frontend_model}
The event encoders for extracting context and matching features are adapted from the first two residual blocks of ResNet~\citep{He2016CVPR_ResNet,Klenk20243DV_DEVO}, with the input dimension corresponding to the number of temporal bins $D=\text{5}$ used for event voxel generation.
The context encoder has a hidden dimension of $D_{\text{c}}=\text{384}$ and omits normalization layers between the convolution and activation steps, while the matching encoder uses a hidden dimension of $D_{\text{m}}=\text{128}$ and includes instance normalization.
The PPN consists of two stacked convolutional layers. It first reduces the channel dimension of the matching features by a factor of 4, and then outputs a single-channel score map.
The recurrent update operator in our frontend follows the design proposed in~\citep{Teed2023NeurIPS_DPVO}.

\subsubsection{Training:}
\label{subsubsec:frontend_training_protocol}
Our training data is generated using the ESIM~\citep{Rebecq2018CoRL_ESIM} simulator on scenes from the TartanAir~\citep{Wang2020IROS_TartanAir} dataset, which provides image and depth data in photo-realistic simulation environments.
The generated event voxels are augmented with photometric augmentation~\citep{Klenk20243DV_DEVO} to reduce the sim-to-real gap.
The loss weights $\lambda_1$, $\lambda_2$, and $\lambda_3$ are set to 10, 0.1, and 0.05, respectively.
The total number of training steps is set to 240 K.

In each training step, the recurrent update operator performs 18 iterations, with supervision for the PPN loss applied only at the final iteration where the flow prediction is most accurate.
All modules are trained from scratch with the AdamW optimizer~\citep{Loshchilov2019ICLR_AdamW}, using a OneCycleLR learning rate schedule that linearly warms up to 8$\times$10$^{-\text{5}}$ for the first 1\% of training steps, followed by a linear decay for the remainder of training.
Each training step uses a batch size of 1 with a sequence of 15 event voxels, where the first 8 voxels are used to initialize the basic structure of the initial patch graph, and the remaining 7 are added incrementally.
For each voxel, the extracted patches are connected to other voxels to construct the patch graph.

During training, we employ a basic NMS sampling strategy to select patches, ensuring alignment with the proposed CasNMS strategy applied during inference.
Each voxel contains $P=\text{80}$ patches with a size of $p=\text{3}$ in the event feature space.
Following~\citep{Teed2023NeurIPS_DPVO}, during the first 1000 training steps, the network focuses on estimating patch depths with fixed poses, which helps facilitate a more stable early training phase.
The subsequent training steps jointly update both the poses and event patch inverse depths. 
The overall frontend in DEMO is implemented in PyTorch~\citep{Paszke2019NeurIPS_PyTorch} and trained on a server with an Intel Xeon Gold 6226R CPU, 192GB RAM, and 2 NVIDIA RTX-3090 GPUs, taking approximately 3.5 days.

\section{Sparse Learning-Optimization Backend}
\label{sec:backend}

The learning-based frontend in Sec.~\ref{sec:frontend} estimates sparse event correspondences through the event patch graph and produces projection-based residuals through the DBA layer.
Building on these learned event constraints, the backend formulates state estimation as a nonlinear factor graph optimization problem.
This formulation integrates the event constraints with IMU factors and, when proximity associations are detected, additional historical event constraints, as shown in Fig.~\ref{fig:framework_overview}~(b).

\subsection{Multi-Factor Graph}

We formulate state estimation on a sparse co-visibility factor \mbox{graph~\citep{Dellaert2017FNTR_FactorGraph}} that couples the patch-based event constraints with inertial measurements.
Let $\mathcal{G}=(\mathcal{U},\mathcal{V},\mathcal{E})$ denote the event patch graph that supplies the event observations. For keyframe $k$, define the state vector:
\begin{equation}
\boldsymbol{X}_{k}=\left(\boldsymbol{T}_{w}^{b_k},\boldsymbol{v}_{b_k}^{w},\boldsymbol{b}_{k}\right),\qquad
\boldsymbol{b}_{k}=\left[\boldsymbol{b}_{a_k}^{\mathsf T},\boldsymbol{b}_{g_k}^{\mathsf T}\right]^{\mathsf T}.
\label{eq:state}
\end{equation}
Here, $\boldsymbol{T}_{w}^{b_k}\in\mathbb{SE}(3)$ maps world coordinates to the body (IMU) frame, $\boldsymbol{v}_{b_k}^{w}$ is the body velocity in world coordinates, and $\boldsymbol{b}_{a_k}$ and $\boldsymbol{b}_{g_k}$ are the accelerometer and gyroscope biases.
The camera pose used by the event factors is $\boldsymbol{T}_{w}^{c_k}=\boldsymbol{T}_{b}^{c}\boldsymbol{T}_{w}^{b_k}$, where $\boldsymbol{T}_{b}^{c}$ is the body-to-camera extrinsic transform.

We use global keyframe indexing, with index $N-1$ assigned to the latest keyframe represented in the current patch graph $\mathcal{G}$.
The pose-update set is denoted by $\mathcal{W}$.
Poses indexed by $\mathcal{W}$ are optimized, while poses in $\mathcal{G}$ outside this set are held at their stored estimates.
We denote by $\mathcal{I}=\{i\mid\exists j:\,(i,j)\in\mathcal{E}_{\mathrm{pair}}\}$ the source-frame indices whose patch-depth variables are included in the solve.
With this notation, the joint nonlinear objective is
\begin{equation}\label{eq:joint_nonlinear}
\begin{aligned}
\min_{\substack{\{\boldsymbol{X}_{k}\}_{k\in\mathcal{W}}\\
\{\boldsymbol{d}_{i}\}_{i\in\mathcal{I}}}}
\! \Bigl[\! E_{\mathrm{event}}
\! + \!
E_{\mathrm{prox}}
\! + \!
E_{\mathrm{marg}}
\! + \!\!\!\!
\sum_{\scriptsize{\substack{k:\,k,\! k+1\in\mathcal{W}}}}
\!\!\!\! E_{\mathrm{imu}}^{(k)}(\!\boldsymbol{X}_{k},\! \boldsymbol{X}_{k+1}\!)\! \Bigr].
\end{aligned}
\end{equation}
$E_{\mathrm{event}}$ is the graph-aggregated event cost over the active patch graph $\mathcal{G}$ (Sec.~\ref{subsec:event_factor}).
$E_{\mathrm{prox}}$ denotes the cost of the additional observations introduced by a proximity update and is zero when no proximity association is triggered (Sec.~\ref{subsec:lc_factor}).
$E_{\mathrm{imu}}^{(k)}$ is the IMU pre-integration cost (Sec.~\ref{subsec:imu_factor}) and $E_{\mathrm{marg}}$ is the boundary prior (Sec.~\ref{subsubsec:margin_factor}).

\begin{figure}[tb]
    \centering
    \includegraphics[width=\columnwidth]{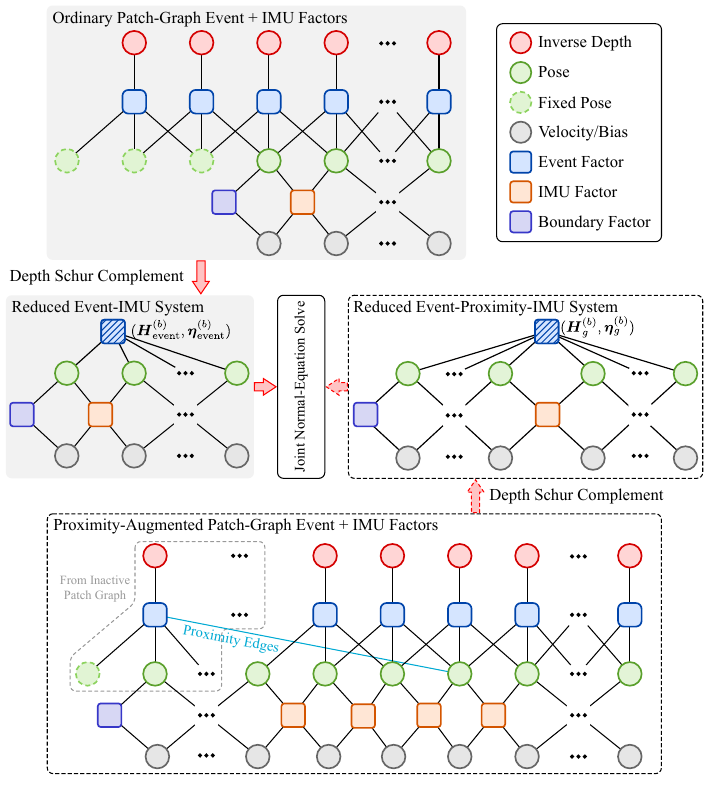}
    \caption{
        Factor-graph configurations and reduced systems for ordinary and proximity-triggered updates.
        Each depth node represents the inverse-depth vector $\boldsymbol{d}_i$ of patches hosted by source frame $i$, and each event factor represents the frame-pair grouped cost $E_{\mathrm{event}}^{(i,j)}$ in Eq.~(\ref{eq:event_pair_cost}).
        In both cases, patch-depth increments are eliminated by a Schur complement, and the resulting pose-only event information is jointly solved with the IMU factors and boundary prior.
    }
    \label{fig:factor_graph}
\end{figure}

At iteration $\nu$, let $\Delta\boldsymbol{x}_{\nu}$ stack the pose, velocity, and bias increments of the navigation states indexed by $\mathcal{W}$. We linearize the measurement residuals at the current state and inverse depth estimates $(\widehat{\boldsymbol{X}}_{\nu},\widehat{\boldsymbol{d}}_{\nu})$, express the stored prior in the same local coordinates, and eliminate the patch-depth increments.
The resulting joint normal equations are
\begin{equation}\label{eq:joint_normal_eq}
\begin{aligned}
\boldsymbol{H}_{\nu}\Delta\boldsymbol{x}_{\nu}&=\boldsymbol{\eta}_{\nu},\\
\boldsymbol{H}_{\nu}&=\boldsymbol{H}_{\mathrm{event},\nu}
+\boldsymbol{H}_{\mathrm{imu},\nu}+\boldsymbol{H}_{\mathrm{marg},\nu},\\
\boldsymbol{\eta}_{\nu}&=\boldsymbol{\eta}_{\mathrm{event},\nu}
+\boldsymbol{\eta}_{\mathrm{imu},\nu}+\boldsymbol{\eta}_{\mathrm{marg},\nu}.
\end{aligned}
\end{equation}
$(\boldsymbol{H}_{\mathrm{event},\nu},\boldsymbol{\eta}_{\mathrm{event},\nu})$ denotes the graph-based event contribution embedded in the full navigation-state system.
It is obtained from the event-only factors for an ordinary update and from the combined event and proximity factors for an expanded update.
$(\boldsymbol{H}_{\mathrm{imu},\nu},\boldsymbol{\eta}_{\mathrm{imu},\nu})$ and $(\boldsymbol{H}_{\mathrm{marg},\nu},\boldsymbol{\eta}_{\mathrm{marg},\nu})$ are the assembled IMU and marginalization contributions, respectively.
Each right-hand side is the negative gradient at zero increment.
Each navigation state contributes a 15-dimensional increment comprising pose, velocity, and IMU-bias components.
After eliminating the patch-depth increments, the reduced system has size $15|\mathcal{W}|\times15|\mathcal{W}|$.
The graph configurations and their corresponding reduced systems are illustrated in Fig.~\ref{fig:factor_graph}.

\subsubsection{Sparse Event Constraint Factor:}
\label{subsec:event_factor}

The event term in Eq.~(\ref{eq:joint_nonlinear}) is obtained by summing the event costs grouped by frame pair over all source-target pairs represented in the active patch graph $\mathcal{G}$:
\begin{equation}\label{eq:event_graph_cost}
E_{\mathrm{event}}=\sum_{(i,j)\in\mathcal{E}_{\mathrm{pair}}}
E_{\mathrm{event}}^{(i,j)}\!
\left(\widetilde{\boldsymbol{T}}_{w}^{c_i},\boldsymbol{d}_{i},
\widetilde{\boldsymbol{T}}_{w}^{c_j}\right),
\end{equation}
For an ordinary update, $\mathcal{W}=\{s,\ldots,N-1\}$ with $s=N-W$, as in Eq.~(\ref{eq:dba}).
Poses outside this window that occur in retained observations are fixed.
At the current estimates, we use left camera-pose perturbations $\operatorname{Exp}(\Delta\boldsymbol{\xi}_{c_k})\widehat{\boldsymbol{T}}_{w,\nu}^{c_k}$ and additive depth increments.
$\mathrm{Exp}:\mathbb{R}^{6}\to\mathbb{SE}(3)$ maps a tangent vector to its corresponding transformation.
For clarity, let $\Delta\boldsymbol{\xi}_{c}$ and $\Delta\boldsymbol{d}$ denote the vectors obtained by stacking, respectively, the camera-pose increments $\{\Delta\boldsymbol{\xi}_{c_k}\}_{k\in\mathcal{W}}$ and the inverse-depth increments $\{\Delta\boldsymbol{d}_{i}\}_{i\in\mathcal{I}}$.
A first-order expansion of the stacked event residuals yields the local quadratic approximation to $E_{\mathrm{event}}$:
\begin{equation}\label{eq:event_linearization}
\begin{aligned}
&\Phi_{\mathrm{event},\nu}(\Delta\boldsymbol{\xi}_{c},\Delta\boldsymbol{d})\\
&\quad=\frac{1}{2}\left\|\boldsymbol{r}_{\mathrm{event},\nu}^{0}
+\boldsymbol{J}_{c,\nu}\Delta\boldsymbol{\xi}_{c}
+\boldsymbol{J}_{d,\nu}\Delta\boldsymbol{d}\right\|_{\boldsymbol{W}_{\mathrm{event},\nu}}^{2}.
\end{aligned}
\end{equation}
Here, $\boldsymbol{r}_{\mathrm{event},\nu}^{0}$ is evaluated at the current estimates, $\boldsymbol{J}_{c,\nu}$ and $\boldsymbol{J}_{d,\nu}$ are its pose and depth Jacobians, and $\boldsymbol{W}_{\mathrm{event},\nu}$ stacks the pair-level weights defined in Eq.~(\ref{eq:event_pair_cost}). Fixed poses have no columns in $\boldsymbol{J}_{c,\nu}$. Minimizing this quadratic model gives
\begin{equation}\label{eq:normal_eq}
\begin{bmatrix}\boldsymbol{B}_{\nu}&\boldsymbol{E}_{\nu}\\
\boldsymbol{E}_{\nu}^{\mathsf T}&\boldsymbol{C}_{\nu}\end{bmatrix}
\begin{bmatrix}\Delta\boldsymbol{\xi}_{c}\\\Delta\boldsymbol{d}\end{bmatrix}
=\begin{bmatrix}\boldsymbol{\eta}_{c,\nu}\\\boldsymbol{\eta}_{d,\nu}\end{bmatrix}.
\end{equation}
With $\boldsymbol{J}_{\nu}=[\boldsymbol{J}_{c,\nu},\boldsymbol{J}_{d,\nu}]$, the blocks $\boldsymbol{B}_{\nu}$, $\boldsymbol{E}_{\nu}$, and $\boldsymbol{C}_{\nu}$ partition $\boldsymbol{J}_{\nu}^{\mathsf T}\boldsymbol{W}_{\mathrm{event},\nu}\boldsymbol{J}_{\nu}$ into pose, coupling, and depth terms.
The right-hand side of Eq.~(\ref{eq:normal_eq}) is $-\boldsymbol{J}_{\nu}^{\mathsf T}\boldsymbol{W}_{\mathrm{event},\nu}\boldsymbol{r}_{\mathrm{event},\nu}^{0}$.

Eliminating the patch-depth increments with the \mbox{Schur complement~\citep{Triggs2000IWVA_BA}} gives a pose-only quadratic approximation:
\begin{equation}\label{eq:event_factor}
\begin{aligned}
&\Phi_{\mathrm{event},\nu}^{(c)}(\Delta\boldsymbol{\xi}_{c})
=\min_{\Delta\boldsymbol{d}}\Phi_{\mathrm{event},\nu}
(\Delta\boldsymbol{\xi}_{c},\Delta\boldsymbol{d})\\
&\quad=\frac{1}{2}\Delta\boldsymbol{\xi}_{c}^{\mathsf T}
\boldsymbol{H}_{\mathrm{event},\nu}^{(c)}\Delta\boldsymbol{\xi}_{c}
-{\boldsymbol{\eta}_{\mathrm{event},\nu}^{(c)}}^{\mathsf T}
\Delta\boldsymbol{\xi}_{c}+\mathrm{const}.
\end{aligned}
\end{equation}
The corresponding camera-pose normal equations are
\begin{equation}\label{eq:cam_hessian}
\begin{aligned}
\boldsymbol{H}_{\mathrm{event},\nu}^{(c)}\Delta\boldsymbol{\xi}_{c}
&=\boldsymbol{\eta}_{\mathrm{event},\nu}^{(c)},\\
\boldsymbol{H}_{\mathrm{event},\nu}^{(c)}
&=\boldsymbol{B}_{\nu}-\boldsymbol{E}_{\nu}\boldsymbol{C}_{\nu}^{-1}\boldsymbol{E}_{\nu}^{\mathsf T},\\
\boldsymbol{\eta}_{\mathrm{event},\nu}^{(c)}
&=\boldsymbol{\eta}_{c,\nu}-\boldsymbol{E}_{\nu}\boldsymbol{C}_{\nu}^{-1}\boldsymbol{\eta}_{d,\nu}.
\end{aligned}
\end{equation}

The joint optimization uses body states, whose reference poses satisfy $\widehat{\boldsymbol{T}}_{w,\nu}^{c_k}=\boldsymbol{T}_{b}^{c}\widehat{\boldsymbol{T}}_{w,\nu}^{b_k}$.
To express the reduced event system in the backend pose coordinates, we use right perturbations of the body pose, $\widehat{\boldsymbol{T}}_{b_k,\nu}^{w}\operatorname{Exp}(\Delta\boldsymbol{\xi}_{b_k})$, where $\boldsymbol{T}_{b_k}^{w}=(\boldsymbol{T}_{w}^{b_k})^{-1}$.
Using the same translation-first twist ordering for both increments, comparison with the camera left perturbation $\operatorname{Exp}(\Delta\boldsymbol{\xi}_{c_k})\widehat{\boldsymbol{T}}_{w,\nu}^{c_k}$ gives
\begin{equation}\label{eq:camera_body_increment}
\begin{aligned}
\Delta\boldsymbol{\xi}_{c}&=-\boldsymbol{A}_{bc}\Delta\boldsymbol{\xi}_{b},\\
\boldsymbol{A}_{bc}&=\boldsymbol{I}\otimes\operatorname{Ad}_{\boldsymbol{T}_{b}^{c}}
=\boldsymbol{I}\otimes
\begin{bmatrix}
\boldsymbol{R}_{b}^{c} & [\boldsymbol{t}_{b}^{c}]_{\times}\boldsymbol{R}_{b}^{c}\\
\boldsymbol{0} & \boldsymbol{R}_{b}^{c}
\end{bmatrix}.
\end{aligned}
\end{equation}
Here, $\operatorname{Ad}_{\boldsymbol{T}_{b}^{c}}$ is the adjoint matrix of $\boldsymbol{T}_{b}^{c}=(\boldsymbol{R}_{b}^{c},\boldsymbol{t}_{b}^{c})$, and $[\boldsymbol{t}_{b}^{c}]_{\times}$ denotes the skew-symmetric matrix of $\boldsymbol{t}_{b}^{c}$.
The vector $\Delta\boldsymbol{\xi}_{b}$ stacks the body-pose increments indexed by $\mathcal{W}$, $\boldsymbol{I}\in\mathbb{R}^{|\mathcal{W}|\times|\mathcal{W}|}$ is the identity matrix, and $\otimes$ denotes the Kronecker product.
Substituting Eq.~(\ref{eq:camera_body_increment}) into Eq.~(\ref{eq:event_factor}) yields the body-pose normal equations $\boldsymbol{H}_{\mathrm{event},\nu}^{(b)}\Delta\boldsymbol{\xi}_{b}=\boldsymbol{\eta}_{\mathrm{event},\nu}^{(b)}$, where $\boldsymbol{H}_{\mathrm{event},\nu}^{(b)}=\boldsymbol{A}_{bc}^{\mathsf T}\boldsymbol{H}_{\mathrm{event},\nu}^{(c)}\boldsymbol{A}_{bc}$ and $\boldsymbol{\eta}_{\mathrm{event},\nu}^{(b)}=-\boldsymbol{A}_{bc}^{\mathsf T}\boldsymbol{\eta}_{\mathrm{event},\nu}^{(c)}$.
To assemble this pose-only information with the complete navigation-state system, define the selection matrix $\boldsymbol{S}_{\mathrm{pose}}$ by $\Delta\boldsymbol{\xi}_{b}=\boldsymbol{S}_{\mathrm{pose}}\Delta\boldsymbol{x}_{\nu}$. The event-factor contribution in Eq.~(\ref{eq:joint_normal_eq}) is then
\begin{equation}
\begin{aligned}
\boldsymbol{H}_{\mathrm{event},\nu}
&=\boldsymbol{S}_{\mathrm{pose}}^{\mathsf T}\boldsymbol{H}_{\mathrm{event},\nu}^{(b)}\boldsymbol{S}_{\mathrm{pose}},\\
\boldsymbol{\eta}_{\mathrm{event},\nu}
&=\boldsymbol{S}_{\mathrm{pose}}^{\mathsf T}\boldsymbol{\eta}_{\mathrm{event},\nu}^{(b)}.
\end{aligned}
\end{equation}

\subsubsection{Proximity Factor:}
\label{subsec:lc_factor}
To enhance the system's robustness against accumulated errors, we propose to use a camera-proximity association mechanism.
This mechanism is seamlessly integrated into the co-visibility factor graph by periodically adding long-range edges from historical event patches to recent keyframes.
Ordinary patch observations leaving the active patch graph as the retention window advances are cached in an inactive patch graph for subsequent proximity updates.
When a proximity association is detected, we augment the active patch graph $\mathcal{G}$ with the new proximity edges and selected cached observations from the inactive patch graph to form a temporary graph $\mathcal{G}^{+}$.
The cached observations are selected from the interval between the earliest proximity source keyframe and the latest keyframe.

In this case, $E_{\mathrm{event}}$ is the cost over the current active patch graph $\mathcal{G}$, and $E_{\mathrm{prox}}$ accounts for both the new proximity associations and the selected cached observations.
The combined cost over this expanded patch graph is obtained by grouping its observations by frame pair as in Eq.~(\ref{eq:event_graph_cost}), with each patch-level observation counted once:
\begin{equation}\label{eq:proximity_graph_cost}
E_{\mathrm{event}}+E_{\mathrm{prox}}
=\sum_{(i,j)\in\mathcal{E}_{\mathrm{pair}}^{+}}
E_{\mathrm{event}}^{(i,j)}\!
\left(\widetilde{\boldsymbol{T}}_{w}^{c_i},\boldsymbol{d}_{i},
\widetilde{\boldsymbol{T}}_{w}^{c_j}\right),
\end{equation}
where $\mathcal{E}_{\mathrm{pair}}^{+}$ and the patch indices in each grouped term are induced by $\mathcal{G}^{+}$.
The pose-update set expands to $\mathcal{W}^{+}=\{a,\ldots,N-1\}$, where $a$ is the index of the earliest proximity source keyframe.
In Eq.~(\ref{eq:proximity_graph_cost}), $\widetilde{\boldsymbol{T}}_{w}^{c_\ell}$ denotes a variable pose for $\ell\in\mathcal{W}^{+}$ and the stored estimate $\overline{\boldsymbol{T}}_{w}^{c_\ell}$ otherwise.
The vector $\Delta\boldsymbol{\xi}_{g}$ stacks the camera-pose increments indexed by $\mathcal{W}^{+}$, and $\Delta\boldsymbol{d}_{g}$ stacks the inverse-depth increments of the patches included in $\mathcal{G}^{+}$.

Linearizing the combined cost and jointly eliminating the patch-depth increments yields the expanded camera-pose normal equation $\boldsymbol{H}_{g,\nu}^{(c)}\Delta\boldsymbol{\xi}_{g}=\boldsymbol{\eta}_{g,\nu}^{(c)}$. Its Hessian and right-hand side follow the Schur-complement expressions in Eq.~(\ref{eq:cam_hessian}), with the blocks formed from the combined event and proximity costs. Applying Eq.~(\ref{eq:camera_body_increment}) over $\mathcal{W}^{+}$ and transforming the Hessian and right-hand side accordingly gives the body-pose information $(\boldsymbol{H}_{g,\nu}^{(b)},\boldsymbol{\eta}_{g,\nu}^{(b)})$. Embedding this pose-only system into the complete navigation-state increments gives the event contribution used in Eq.~(\ref{eq:joint_normal_eq}):
\begin{equation}
\begin{aligned}
\boldsymbol{H}_{\mathrm{event},\nu}
&=\boldsymbol{S}_{\mathrm{pose}}^{\mathsf T}\boldsymbol{H}_{g,\nu}^{(b)}\boldsymbol{S}_{\mathrm{pose}},\\
\boldsymbol{\eta}_{\mathrm{event},\nu}
&=\boldsymbol{S}_{\mathrm{pose}}^{\mathsf T}\boldsymbol{\eta}_{g,\nu}^{(b)}.
\end{aligned}
\end{equation}

We exploit the sparse structure of the expanded system using the CUDA-accelerated block-sparse implementation~\citep{Lipson2024ECCV_DPVS}.
Please note that, beyond this proximity association mechanism, our framework is also flexible with other visual constraints, such as learning-based event matching~\citep{Chen2025arXiv_SuperEIO} or conventional event loop closure techniques~\citep{Guan2022IROS_EVIO}.

\subsubsection{IMU Pre-integration Factor:}
\label{subsec:imu_factor}
The IMU pre-integration factor constrains consecutive navigation states through the nonlinear cost
\begin{equation}\label{eq:imu_cost}
E_{\mathrm{imu}}^{(k)}(\boldsymbol{X}_{k},\boldsymbol{X}_{k+1})
=\frac{1}{2}{\boldsymbol{r}_{\mathrm{imu}}^{(k)}}^{\mathsf T}
\boldsymbol{\Sigma}_{\mathrm{imu},k}^{-1}\boldsymbol{r}_{\mathrm{imu}}^{(k)}.
\end{equation}
Its covariance $\boldsymbol{\Sigma}_{\mathrm{imu},k}$ is propagated during preintegration from the IMU measurement and bias random-walk noise.
The residual compares the relative motion and bias changes implied by the two states and can be derived as follows:
\begin{equation}\label{eq:imu_factor}
\resizebox{0.95\columnwidth}{!}{$\displaystyle
\boldsymbol{r}^{(k)}_{\mathrm{imu}}=
\left[
\begin{array}{c}
\boldsymbol{R}^{b_k}_{w}(\boldsymbol{t}^{w}_{b_{k+1}}-\boldsymbol{t}^{w}_{b_k}-\boldsymbol{v}^{w}_{b_k}\Delta t-\frac{1}{2}\boldsymbol{g}^{w}\Delta t^{2})-\hat{\boldsymbol{\alpha}}^{b_k}_{b_{k+1}}\\
\boldsymbol{R}^{b_k}_{w}(\boldsymbol{v}^{w}_{b_{k+1}}-\boldsymbol{v}^{w}_{b_k}-\boldsymbol{g}^{w}\Delta t)-\hat{\boldsymbol{\beta}}^{b_k}_{b_{k+1}}\\
2\left[(\boldsymbol{q}^{w}_{b_k})^{-1}\otimes\boldsymbol{q}^{w}_{b_{k+1}}\otimes(\hat{\boldsymbol{\gamma}}^{b_k}_{b_{k+1}})^{-1}\right]_{xyz}\\
\boldsymbol{b}_{a_{k+1}}-\boldsymbol{b}_{a_k}\\
\boldsymbol{b}_{g_{k+1}}-\boldsymbol{b}_{g_k}
\end{array}
\right]$}
\end{equation}
where $\hat{\boldsymbol{\alpha}}$, $\hat{\boldsymbol{\beta}}$, and $\hat{\boldsymbol{\gamma}}$ are the IMU pre-integration term~\citep{Guan2024TASE_PL-EVIO}.
$\Delta t$ is the keyframe interval and $\boldsymbol{g}^{w}$ is gravity.
The translation $\boldsymbol{t}_{b_k}^{w}$ and quaternion $\boldsymbol{q}_{b_k}^{w}$ describe the pose $\boldsymbol{T}_{b_k}^{w}$, and $[\cdot]_{xyz}$ extracts the quaternion's vector part.
Linearizing and assembling these residuals gives $\boldsymbol{H}_{\mathrm{imu},\nu}\Delta\boldsymbol{x}_{\nu}=\boldsymbol{\eta}_{\mathrm{imu},\nu}$, whose coefficients enter Eq.~(\ref{eq:joint_normal_eq}).

\subsubsection{Marginalization:}
\label{subsubsec:margin_factor}

In an ordinary update, Eq.~(\ref{eq:joint_nonlinear}) is solved with $E_{\mathrm{prox}}=0$ and $\mathcal{W}=\{s,\ldots,N-1\}$, where $s=N-W$.
The optimized variables are the navigation states $\{\boldsymbol{X}_k\}_{k\in\mathcal{W}}$ and graph depths $\{\boldsymbol{d}_i\}_{i\in\mathcal{I}}$.
This is the local event--IMU problem described in Secs.~\ref{subsec:event_factor} and~\ref{subsec:imu_factor}.
The marginalization term is $E_{\mathrm{marg}}=P_s(\boldsymbol{X}_s)$, where $P_s$ denotes the stored prior at boundary $s$.
Poses outside $\mathcal{W}$ that occur in the active patch graph are held at their stored estimates.
After this solve, the local pose window advances from $s$ to $s+1$, and the prior is updated by marginalizing the departing state.

Let $L$ denote the patch lifetime: a patch hosted by keyframe $i$ may connect only to target keyframes $j$ satisfying $i-L+1\leq j\leq i+L-1$.
Let $R$ denote the source-retention length in the active patch graph $\mathcal{G}$: ordinary observations hosted by source keyframes older than this horizon are moved to the inactive graph.
The oldest source keyframe that leaves the active graph is $i_{\mathrm{old}}=N-R-1$, and its latest possible target is $j_{\max}=i_{\mathrm{old}}+L-1$.
After the pose-window boundary advances from $s$ to $s+1$, poses with indices $j\leq s=N-W$ are held at their stored estimates.
Therefore, pruning an expiring source's observations without dropping event constraints on poses that remain variable requires $j_{\max}\leq N-W$, which gives $R\geq W+L-2$.
Once the boundary advances to $s+1$, all ordinary observations hosted by an expiring source keyframe involve only fixed poses and the inverse depths of patches hosted by that keyframe.
Since these depth variables are not shared with retained patches, the corresponding edges can be pruned from the active patch graph without changing the retained-state optimization.
The event contribution to each subsequent local solve is assembled from the remaining active patch graph.

At the system level, advancing the pose window requires transferring the departing state's inertial information to the new boundary.
Following the patch-graph treatment of historical poses, consider holding the departing pose at its optimized estimate $\overline{\boldsymbol{T}}_{w}^{b_s}$ when forming the IMU boundary prior.
This leaves only its velocity and bias $\boldsymbol{q}_s=(\boldsymbol{v}_{b_s}^{w},\boldsymbol{b}_s)$ to be eliminated.
Writing $\boldsymbol{X}_s^{\mathrm{fix}}=(\overline{\boldsymbol{T}}_{w}^{b_s},\boldsymbol{q}_s)$, the resulting boundary-prior update is
\begin{equation}\label{eq:fixed_pose_marginalization}
P_{s+1}^{\mathrm{fix}}(\boldsymbol{X}_{s+1})
=\min_{\boldsymbol{q}_s}\Bigl[
P_s^{\mathrm{fix}}(\boldsymbol{X}_s^{\mathrm{fix}})
+E_{\mathrm{imu}}^{(s)}(\boldsymbol{X}_s^{\mathrm{fix}},\boldsymbol{X}_{s+1})\Bigr].
\end{equation}
The event factors do not depend on $\boldsymbol{q}_s$ and therefore do not enter this elimination. This fixed-pose treatment regards the departing pose estimate as known and does not propagate its uncertainty.

To account for uncertainty in the departing pose, our design keeps historical poses fixed in the event graph but allows the complete departing state to vary in a separate IMU-only elimination.
Advancing the boundary after the ordinary local solve gives
\begin{equation}\label{eq:imu_marginalization}
P_{s+1}(\boldsymbol{X}_{s+1})
=\min_{\boldsymbol{X}_{s}}
\left[P_s(\boldsymbol{X}_{s})
+E_{\mathrm{imu}}^{(s)}(\boldsymbol{X}_{s},\boldsymbol{X}_{s+1})\right].
\end{equation}
The resulting $P_{s+1}(\boldsymbol{X}_{s+1})$ is used as $E_{\mathrm{marg}}$ in the next local solve.
This elimination lets the departing pose increment contribute to the IMU information transferred to $\boldsymbol{X}_{s+1}$.
The departing pose increment is eliminated during prior construction without updating the stored pose estimate.
The retention bound above allows event constraints to remain in the patch graph, so the boundary prior is updated using only the IMU factor while event constraints are assembled in each local solve.
When proximity expands the pose-update set to $\mathcal{W}^{+}=\{a,\ldots,N-1\}$ with $a<s$, the solve restores the intervening IMU chain and uses the stored prior at the expanded boundary, $E_{\mathrm{marg}}=P_a(\boldsymbol{X}_a)$.

\subsection{Implementation Details}
\label{subsec:system_details}
The full state estimation flow of our DEMO system can be summarized in Algorithm~\ref{alg:demo}.

\begin{algorithm}[t]
\caption{DEMO State Estimation}\label{alg:demo}
\SetArgSty{textit}
\KwIn{Events and IMU measurements;
active graph $\mathcal{G}$ and inactive graph;
saved priors; latest keyframe index $N\!-\!1$;}
\KwResult{Updated states $\{\!\boldsymbol{X}_k\!\}$ and inverse depths $\{\!\boldsymbol{d}_i\!\}$;}

Construct the event voxel $\mathbf{E}_{f}$ and extract features\;
$\boldsymbol{S}_f\leftarrow\operatorname{PPN}(\mathbf{E}_f)$ (Sec.~\ref{subsubsec:ppn_design})\;
Sample $P$ patches from $\boldsymbol{S}_f$ by CasNMS (Sec.~\ref{subsubsec:casnms})\;

\eIf{event-only system not initialized}{
    Accumulate distinct voxels and update $(\mathcal{G},N)$\;
    \If{$N=8$}{
        Initialize the event-only system (Sec.~\ref{subsubsec:init})\;
    }
}{
    Extend $\mathcal{G}$ and update $N$ (Sec.~\ref{subsubsec:patch_graph_expansion})\;
    Pre-integrate IMU measurements\;
    \eIf{proximity update triggered}{
        Form $\mathcal{G}^{+}$ and $\mathcal{W}^{+}$ (Sec.~\ref{subsec:lc_factor})\;
        $(\mathcal{G}_{\star},\mathcal{W}_{\star},E_{\mathrm{marg}})
        \leftarrow(\mathcal{G}^{+},\mathcal{W}^{+},P_a(\boldsymbol{X}_a))$\;
    }{
        $(\mathcal{G}_{\star},\mathcal{W}_{\star},E_{\mathrm{marg}})
        \leftarrow(\mathcal{G},\mathcal{W},P_s(\boldsymbol{X}_s))$\;
    }
    Predict $\boldsymbol{\delta}_{inj}$ and $\boldsymbol{\omega}_{inj}$ on $\mathcal{G}_{\star}$\;
    \If{visual-inertial system not initialized}{
        $E_{\mathrm{imu}}^{(k)}\leftarrow0\ (\forall k),\quad E_{\mathrm{marg}}\leftarrow0$\;
        Restrict variables to poses and inverse depths\;
    }
    Solve Eq.~(\ref{eq:joint_nonlinear}) on $(\mathcal{G}_{\star},\mathcal{W}_{\star})$
    using Eq.~(\ref{eq:joint_normal_eq})\;
    Manage keyframes and update $\!(\mathcal{G},\!N)\!$ (Sec.~\ref{subsubsec:keyframe})\;
    \If{visual-inertial system initialized and local boundary advances}{
        Update $P_{s+1}$ using Eq.~(\ref{eq:imu_marginalization})\;
    }
    \If{visual-inertial system not initialized and $N>12$}{
        Initialize the visual-inertial system \!(Sec. \!\ref{subsubsec:init})\;
    }
}
\end{algorithm}

\subsubsection{Factor Graph Optimization:}
\label{subsubsec:optimization}
To solve Eq.~(\ref{eq:joint_nonlinear}), we use \mbox{GTSAM~\citep{Georgia2022_GTSAM}} to construct and linearize the IMU and prior factors.
The joint normal equations in Eq.~(\ref{eq:joint_normal_eq}) are assembled and solved on the GPU within a CUDA-accelerated Levenberg--Marquardt scheme.
We use $W=\text{10}$ keyframes for the ordinary pose window. For proximity updates, the window extends to the earliest source keyframe selected by the procedure described in Sec.~\ref{subsubsec:patch_graph_expansion}.
After each joint solve, the body-pose increments are mapped to camera increments and the patch depths are recovered by back-substitution in the same linearized event system.
The updated poses and depths are fed back to refine the frontend flow estimates.

\subsubsection{Initialization:}
\label{subsubsec:init}
The integration of the IMU, which offers scale awareness and gravity direction information, requires proper initialization of system states within a metric-scale local frame to facilitate improved convergence.
We adopt an initialization strategy similar to \citep{Qin2018TRO_VINSMono}, where the vision-only structure from motion is replaced by the event-only bundle adjustment.
The initialization process begins with event-only constraints using 8 distinct event voxels.
Body poses are initially set to identity transformations with small perturbations along the z-axis to improve optimization robustness, which are then transformed to camera poses via the extrinsic calibration $\boldsymbol{T}_b^c$, while inverse depths of the event patches are initialized to 1.
New event patches are incrementally added until a total of 8 keyframes are accumulated.
We perform 12 optimization iterations, each consisting of one iteration of the update operator for optical flow prediction and two iterations of event-only bundle adjustment, which refines the camera poses and inverse depths based on event correspondences.
A critical prerequisite for successful event-only initialization is sufficient camera motion.
To ensure this, we selectively accumulate event voxels if their median predicted patch flow magnitude exceeds 8 pixels relative to the previous voxel.

After an initial warm-up of more than 12 keyframes and once sufficient visual motion and inertial excitation are available, visual-inertial alignment is performed over the most recent 10 keyframes.
IMU measurements between consecutive keyframes are pre-integrated to establish relative motion constraints.
The gyroscope bias is first estimated from rotational consistency, followed by estimation of the metric scale, gravity direction, velocities, and accelerometer bias, with regularization on the latter.
We alternate event-based bundle adjustment with visual-inertial alignment, incorporating gyroscope-derived rotation constraints when needed.
After successful alignment, all historical body poses and velocities are transformed to the gravity-aligned metric frame, and camera poses and inverse depths are updated accordingly.
The system then performs joint event--inertial optimization on the co-visibility factor graph by solving Eq.~(\ref{eq:joint_nonlinear}) through the normal equations in Eq.~(\ref{eq:joint_normal_eq}).

\subsubsection{Patch Graph Expansion:}
\label{subsubsec:patch_graph_expansion}
For each incoming event segment, we apply the PPN to extract event patches and corresponding features.
The pose of the newly added event voxel is initialized using a constant velocity motion model.
The inverse depth of each event patch is initialized to the median inverse depth of nearby patches observed in the most recent three keyframes.
We use a patch lifetime of $L=\text{13}$, connecting each new event patch to the latest 13 keyframe-associated voxels, and connecting patches from the previous 12 keyframes to the current voxel.

We assess camera proximity to historical locations at a low frequency (once every 15 event segments) by computing the optical flow from previous patches external to the current active patch graph to voxels associated with the 15th to 5th most recent keyframes.
A proximity association is established when the average optical flow magnitude of patches linked to a historical keyframe voxel, relative to recent keyframe voxels, falls below the threshold of 64 feature pixels.
Upon detection, new edges are added from the corresponding old patches to the recent keyframe voxels to update the patch graph.
In practice, we limit the number of historical patch edges retained in the inactive graph and restrict the temporal range of proximity associations to limit the historical information introduced in each update.

\subsubsection{Keyframe Management:}
\label{subsubsec:keyframe}
The most recent 3 event voxels are always considered keyframes.
After each update operation on the co-visibility factor graph, the average optical flow magnitude between the 5th and 3rd most recent keyframes is computed.
If this magnitude is less than 15 feature pixels, we remove the 4th most recent keyframe along with its connected edges, associated frame and patch-edge features, without caching them in the inactive graph.

The retention bound $R\geq W+L-2$ is satisfied in our system by setting the pose-window size, patch lifetime, and source-retention length to 10, 13, and 22 keyframes, respectively.
After the pose window advances, ordinary observation edges from source keyframes outside the retention window can therefore be pruned without affecting the subsequent optimization of retained variables.
We cache only these pruned edges and their associated patch-edge features in the inactive patch graph for subsequent proximity detection and updates, while discarding the corresponding host-frame dense feature maps.
Each cached patch-edge feature represents a sparse observation and requires far less storage than its host frame's complete dense feature map.

\section{Experiments}
\label{sec:exp}

We evaluate DEMO on four challenging real-world datasets that span a wide range of camera resolutions, platforms, and application scenarios.
The evaluation first compares DEMO with state-of-the-art (SOTA) methods including those leveraging various modalities, and then analyzes the contributions of individual components and the runtime characteristics across datasets with different resolutions.

\subsection{Experimental Setups}
\label{subsec:exp_setup}

To ensure fair and consistent comparisons, we follow benchmark-specific alignment protocols and evaluation criteria consistent with those used by the compared baseline methods.
For the DAVIS240C benchmark~\citep{Mueggler2017IJRR_DAVIS240C}, we align the estimated and ground truth trajectories over 5-second intervals.
In other benchmarks in our experiments, the alignment spans the entire sequence.
The experiments use the mean position error (MPE)~\citep{Vidal2018RAL_UltimateSLAM,Chen2023RAL_ESVIO} and the absolute trajectory error (ATE)~\citep{Sturm2012IROS_RGBD} as evaluation criteria.
The MPE is defined as the average Euclidean position error normalized by the total length of the ground truth trajectory, thereby yielding a normalized error.
The ATE is calculated as the root mean squared error (RMSE) between the estimated and ground truth trajectories, reflecting the absolute position error.
These metrics are computed using the publicly available evaluation toolkit~\citep{Grupp2017EVO}.
For stereo datasets, only the left camera stream is utilized to evaluate monocular-based methods.
Unless otherwise specified, all experiments are conducted over five independent runs, and we report the median results as the primary performance metric.

DEMO adopts the frontend network configuration described in Sec.~\ref{subsubsec:frontend_model}.
Following the training protocol in Sec.~\ref{subsubsec:frontend_training_protocol}, the frontend is trained exclusively on simulated events generated from TartanAir~\citep{Wang2020IROS_TartanAir}, without exposure to any real event data.
The same trained model weights are consistently used across all experiments.
For the proposed CasNMS strategy, the initial radius is set to $R_1=\text{3}$ across all evaluated datasets.
Additionally, extensive parameter tuning in DEMO is generally restrained, with minimal specific adjustments made where necessary to incorporate scene priors.
The backend implementation details, including factor-graph optimization, system initialization, patch-graph expansion, and keyframe management, are provided in Sec.~\ref{subsec:system_details}.
IMU parameters are held consistent within scenes of the same benchmark to preserve internal consistency.
The keyframe threshold is set to 5 feature pixels for the UZH-FPV dataset~\citep{Delmerico2019ICRA_UZH-FPV} and 15 for all other datasets.

\subsection{Extensive Comparisons on Benchmarks}

In the evaluations, the \textit{failed} annotation in each table indicates that a method is executed but fails to initialize or is unable to maintain successful tracking, thus yielding no valid results.
For sequences where a method failed, its results are excluded from the average metric computation on those sequences and should be interpreted together with the failure annotations.
Results obtained using a stereo configuration are shown in \textcolor[rgb]{ .502,  .502,  .502}{gray} font.
To ensure fair comparisons, we mainly include methods with comparable system configurations, where most baselines adopt similarly lightweight back-end designs such as light-weight bundle adjustment or sliding-window optimization.
The top three results are highlighted with \textcolor[rgb]{ 1,  0,  0}{\textbf{red}}, \textcolor[rgb]{ 0,  .69,  .314}{green}, and \textcolor[rgb]{ 0,  .439,  .753}{blue} fonts, respectively.

\subsubsection{VECtor:}
\begin{table*}[t]
  \centering
  \caption{Accuracy Comparison [MPE (\%)] of DEMO with Other Baselines on VECtor~\citep{Gao2022RAL_VECtor} (640$\times$480)
  }
    \resizebox{\textwidth}{!}{
    \begin{threeparttable}
    \begin{tabular}{ll@{\hspace{4pt}}c@{\hspace{1pt}}c@{\hspace{1pt}}c@{\hspace{4pt}}c@{\hspace{4pt}}c@{\hspace{4pt}}c@{\hspace{4pt}}c@{\hspace{4pt}}c@{\hspace{4pt}}c@{\hspace{4pt}}c@{\hspace{4pt}}c@{\hspace{4pt}}c@{\hspace{4pt}}c@{\hspace{4pt}}cc}
    \toprule
    \multirow{2}{*}{\textbf{Methods}} & 
    \multirow{2}{*}{\textbf{Venues}} & 
    \multicolumn{3}{c}{\textbf{Modality}} & 
    \makebox[3em][c]{\multirow{2}{*}{\textit{\makecell{robot\_\\normal}}}} & 
    \makebox[3em][c]{\multirow{2}{*}{\textit{\makecell{robot\_\\fast}}}} & 
    \makebox[3em][c]{\multirow{2}{*}{\textit{\makecell{desk\_\\normal}}}} & 
    \makebox[3em][c]{\multirow{2}{*}{\textit{\makecell{desk\_\\fast}}}} & 
    \makebox[3em][c]{\multirow{2}{*}{\textit{\makecell{sofa\_\\normal}}}} & 
    \makebox[3em][c]{\multirow{2}{*}{\textit{\makecell{sofa\_\\fast}}}} & 
    \makebox[4.5em][c]{\multirow{2}{*}{\textit{\makecell{mountain\_\\normal}}}} & 
    \makebox[4em][c]{\multirow{2}{*}{\textit{\makecell{mountain\_\\fast}}}} & 
    \makebox[3em][c]{\multirow{2}{*}{\textit{\makecell{hdr\_\\normal}}}} & 
    \makebox[3em][c]{\multirow{2}{*}{\textit{\makecell{hdr\_\\fast}}}} & 
    \multirow{2}{*}{\textbf{Avg.}} \\
    \cline{3-5}          
    &       & \multirow{1.3}{*}{\scriptsize \textbf{Image}} & \multirow{1.3}{*}{\scriptsize \textbf{Event}} & \multirow{1.3}{*}{\scriptsize \textbf{IMU}} &       &       &       &       &       &       &       &       &       &       &  \\
    \midrule
    \textcolor[rgb]{ .502,  .502,  .502}{VINS-Fusion~\citep{Qin2019arXiv_VINSFusionL}} & \textcolor[rgb]{ .502,  .502,  .502}{arXiv} & \textcolor[rgb]{ .502,  .502,  .502}{\ding{51}$^\text{2}$} & \textcolor[rgb]{ .502,  .502,  .502}{} & \textcolor[rgb]{ .502,  .502,  .502}{\ding{51}} & \textcolor[rgb]{ .502,  .502,  .502}{0.58} & \textcolor[rgb]{ .502,  .502,  .502}{\textit{failed}} & \textcolor[rgb]{ .502,  .502,  .502}{0.47} & \textcolor[rgb]{ .502,  .502,  .502}{0.32} & \textcolor[rgb]{ .502,  .502,  .502}{0.13} & \textcolor[rgb]{ .502,  .502,  .502}{0.57} & \textcolor[rgb]{ .502,  .502,  .502}{4.05} & \textcolor[rgb]{ .502,  .502,  .502}{\textit{failed}} & \textcolor[rgb]{ .502,  .502,  .502}{1.27} & \textcolor[rgb]{ .502,  .502,  .502}{0.3} & \textcolor[rgb]{ .502,  .502,  .502}{0.961} \\
    \textcolor[rgb]{ .502,  .502,  .502}{ORB-SLAM3~\citep{Campos2021TRO_ORB-SLAM3}} & \textcolor[rgb]{ .502,  .502,  .502}{TRO} & \textcolor[rgb]{ .502,  .502,  .502}{\ding{51}$^\text{2}$} & \textcolor[rgb]{ .502,  .502,  .502}{} & \textcolor[rgb]{ .502,  .502,  .502}{\ding{51}} & \textcolor[rgb]{ .502,  .502,  .502}{0.73} & \textcolor[rgb]{ .502,  .502,  .502}{0.71} & \textcolor[rgb]{ .502,  .502,  .502}{0.46} & \textcolor[rgb]{ .502,  .502,  .502}{0.31} & \textcolor[rgb]{ .502,  .502,  .502}{0.15} & \textcolor[rgb]{ .502,  .502,  .502}{0.21} & \textcolor[rgb]{ .502,  .502,  .502}{0.35} & \textcolor[rgb]{ .502,  .502,  .502}{2.11} & \textcolor[rgb]{ .502,  .502,  .502}{0.64} & \textcolor[rgb]{ .502,  .502,  .502}{0.22} & \textcolor[rgb]{ .502,  .502,  .502}{0.589} \\
    \textcolor[rgb]{ .502,  .502,  .502}{ESVO~\citep{Zhou2021TRO_ESVO}} & \textcolor[rgb]{ .502,  .502,  .502}{TRO} & \textcolor[rgb]{ .502,  .502,  .502}{} & \textcolor[rgb]{ .502,  .502,  .502}{\ding{51}$^\text{2}$} & \textcolor[rgb]{ .502,  .502,  .502}{} & \textcolor[rgb]{ .502,  .502,  .502}{\textit{failed}} & \textcolor[rgb]{ .502,  .502,  .502}{\textit{failed}} & \textcolor[rgb]{ .502,  .502,  .502}{\textit{failed}} & \textcolor[rgb]{ .502,  .502,  .502}{\textit{failed}} & \textcolor[rgb]{ .502,  .502,  .502}{1.77} & \textcolor[rgb]{ .502,  .502,  .502}{\textit{failed}} & \textcolor[rgb]{ .502,  .502,  .502}{\textit{failed}} & \textcolor[rgb]{ .502,  .502,  .502}{\textit{failed}} & \textcolor[rgb]{ .502,  .502,  .502}{\textit{failed}} & \textcolor[rgb]{ .502,  .502,  .502}{\textit{failed}} & \textcolor[rgb]{ .502,  .502,  .502}{1.770} \\
    \textcolor[rgb]{ .502,  .502,  .502}{ESVIO~\citep{Chen2023RAL_ESVIO}} & \textcolor[rgb]{ .502,  .502,  .502}{RAL} & \textcolor[rgb]{ .502,  .502,  .502}{\ding{51}$^\text{2}$} & \textcolor[rgb]{ .502,  .502,  .502}{\ding{51}$^\text{2}$} & \textcolor[rgb]{ .502,  .502,  .502}{\ding{51}} & \textcolor[rgb]{ .502,  .502,  .502}{1.08} & \textcolor[rgb]{ .502,  .502,  .502}{0.2} & \textcolor[rgb]{ .502,  .502,  .502}{0.61} & \textcolor[rgb]{ .502,  .502,  .502}{0.13} & \textcolor[rgb]{ .502,  .502,  .502}{0.16} & \textcolor[rgb]{ .502,  .502,  .502}{0.17} & \textcolor[rgb]{ .502,  .502,  .502}{0.59} & \textcolor[rgb]{ .502,  .502,  .502}{0.16} & \textcolor[rgb]{ .502,  .502,  .502}{0.57} & \textcolor[rgb]{ .502,  .502,  .502}{0.21} & \textcolor[rgb]{ .502,  .502,  .502}{0.388} \\
    \midrule
    Ultimate-SLAM~\citep{Vidal2018RAL_UltimateSLAM} & RAL   & \ding{51} & \ding{51} & \ding{51} & 1.18  & 1.65  & 2.24  & 1.08  & 5.74  & 2.54  & 3.64  & 4.13  & 5.69  & 2.61  & 3.050 \\
    DPVO~\citep{Teed2023NeurIPS_DPVO} & NIPS  & \ding{51} &       &       & \textcolor[rgb]{ .933,  0,  0}{\textbf{0.15}} & \textcolor[rgb]{ .933,  0,  0}{\textbf{0.07}} & \textcolor[rgb]{ 0,  .69,  .314}{0.09} & \textcolor[rgb]{ 0,  .69,  .314}{0.05} & \textcolor[rgb]{ 0,  .69,  .314}{0.06} & \textcolor[rgb]{ 0,  .69,  .314}{0.07} & \textcolor[rgb]{ .933,  0,  0}{\textbf{0.08}} & \textcolor[rgb]{ 0,  .69,  .314}{0.11} & \textcolor[rgb]{ .933,  0,  0}{\textbf{0.13}} & \textcolor[rgb]{ .933,  0,  0}{\textbf{0.06}} & \textcolor[rgb]{ .933,  0,  0}{\textbf{0.087}} \\
    PL-EVIO~\citep{Guan2024TASE_PL-EVIO} & TASE  & \ding{51} & \ding{51} & \ding{51} & 0.68  & 0.17  & 3.66  & 0.14  & 0.19  & \textcolor[rgb]{ 0,  .439,  .753}{0.17} & 4.32  & \textcolor[rgb]{ 0,  .439,  .753}{0.13} & 4.02  & \textcolor[rgb]{ 0,  .439,  .753}{0.2} & 1.368 \\
    EVI-SAM~\citep{Guan2024AIS_EVI-SAM} & AIS   & \ding{51} & \ding{51} & \ding{51} & 0.67  & 0.22  & 1.45  & 0.18  & 0.19  & 0.98  & 1.39  & 0.38  & 5.74  & 0.67  & 1.187 \\
    DEVO~\citep{Klenk20243DV_DEVO} & 3DV   &       & \ding{51} &       & 0.17  & 0.13  & \textcolor[rgb]{ 0,  .439,  .753}{0.11} & 0.15  & 0.13  & 0.38  & \textcolor[rgb]{ 0,  .439,  .753}{0.09} & 0.37  & \textcolor[rgb]{ 0,  .439,  .753}{0.6} & 0.24  & \textcolor[rgb]{ 0,  .439,  .753}{0.237} \\
    DEIO~\citep{Guan2025ICCVW_DEIO} & ICCVW &       & \ding{51} & \ding{51} & \textcolor[rgb]{ 0,  .69,  .314}{0.162} & \textcolor[rgb]{ 0,  .439,  .753}{0.087} & 0.130 & \textcolor[rgb]{ 0,  .439,  .753}{0.100} & \textcolor[rgb]{ 0,  .439,  .753}{0.125} & 0.440 & 0.687 & 0.240 & \textcolor[rgb]{ 0,  .69,  .314}{0.334} & 0.218 & 0.252 \\
    \textbf{DEMO} & \textbf{Ours} &       & \ding{51} & \ding{51} & \textcolor[rgb]{ 0,  .439,  .753}{0.163} & \textcolor[rgb]{ 0,  .69,  .314}{0.080} & \textcolor[rgb]{ .933,  0,  0}{\textbf{0.086}} & \textcolor[rgb]{ .933,  0,  0}{\textbf{0.049}} & \textcolor[rgb]{ .933,  0,  0}{\textbf{0.041}} & \textcolor[rgb]{ .933,  0,  0}{\textbf{0.061}} & \textcolor[rgb]{ 0,  .69,  .314}{0.084} & \textcolor[rgb]{ .933,  0,  0}{\textbf{0.052}} & 0.684 & \textcolor[rgb]{ 0,  .69,  .314}{0.137} & \textcolor[rgb]{ 0,  .69,  .314}{0.144} \\
    \bottomrule
    \end{tabular}%
    \begin{tablenotes}
      \item \ding{51}$^{\text{2}}$ indicates the setting of stereo input.
    \end{tablenotes}
    \end{threeparttable}
    }
  \label{table:sota_comp_vector}%
\end{table*}%

\begin{table*}[t]
  \centering
  \caption{
      Accuracy Comparison [MPE (\%)] of DEMO with Other Baselines on DAVIS240C~\citep{Mueggler2017IJRR_DAVIS240C} (240$\times$180)
  }
    \resizebox{\textwidth}{!}{
    \begin{threeparttable}
    \begin{tabular}{ll@{\hspace{2pt}}c@{\hspace{1pt}}c@{\hspace{4pt}}c@{\hspace{4pt}}ccccccccc}
    \toprule
    \multirow{2}{*}{\textbf{Methods}} & 
    \multirow{2}{*}{\textbf{Venue}} & 
    \multicolumn{3}{c}{\textbf{Modality}} & 
    \multirow{2}{*}{\makecell{\textit{boxes\_}\\\textit{6dof}}} & 
    \makebox[3em][c]{\multirow{2}{*}{\makecell{\textit{boxes\_}\\\textit{translation}}}} & 
    \multirow{2}{*}{\makecell{\textit{dynamic\_}\\\textit{6dof}}} & 
    \makebox[3em][c]{\multirow{2}{*}{\makecell{\textit{dynamic\_}\\\textit{translation}}}} & 
    \makebox[2.5em][c]{\multirow{2}{*}{\makecell{\textit{hdr\_}\\\textit{boxes}}}} & 
    \makebox[2.5em][c]{\multirow{2}{*}{\makecell{\textit{hdr\_}\\\textit{poster}}}} & 
    \makebox[2.5em][c]{\multirow{2}{*}{\makecell{\textit{poster\_}\\\textit{6dof}}}} & 
    \makebox[4em][c]{\multirow{2}{*}{\makecell{\textit{poster\_}\\\textit{translation}}}} & 
    \multirow{2}{*}{\textbf{Avg.}} \\
    \cline{3-5}
    & & {\multirow{1.3}{*}{\scriptsize \textbf{Image}}} & {\multirow{1.3}{*}{\scriptsize \textbf{Event}}} & {\multirow{1.3}{*}{\scriptsize \textbf{IMU}}} & & & & & & & & & \\
    \midrule
    Zhu \etal~\citep{Zhu2017CVPR_EVIO} & CVPR  &       & \ding{51} & \ding{51} & 3.61  & 2.69  & 4.07  & 1.90  & 1.23  & 2.63  & 3.56  & 0.94  & 2.579 \\
    Henri \etal~\citep{Rebecq2017BMVC_EventFrame} & BMVC  &       & \ding{51} & \ding{51} & 0.69  & 0.57  & 0.54  & 0.47  & 0.92  & 0.59  & 0.82  & 0.89  & 0.686 \\
    Ultimate-SLAM~\citep{Vidal2018RAL_UltimateSLAM} & RAL   &       & \ding{51} & \ding{51} & 0.44  & 0.76  & 0.38  & 0.59  & 0.67  & 0.49  & 0.30  & 0.15  & 0.473 \\
    Ultimate-SLAM~\citep{Vidal2018RAL_UltimateSLAM} & RAL   & \ding{51} & \ding{51} & \ding{51} & 0.30  & 0.27  & 0.19  & 0.18  & 0.37  & 0.31  & 0.28  & 0.12  & 0.253 \\
    HASTE-VIO~\citep{Alzugaray20193DV_HASTE-VIO} & 3DV   &       & \ding{51} & \ding{51} & 2.03  & 2.55  & 0.52  & 1.32  & 1.75  & 0.57  & 1.50  & 1.34  & 1.448 \\
    Jung \etal~\citep{Jung2020ICRA} & ICRA  &       & \ding{51} & \ding{51} & 2.88  & 1.50  & 6.23  & 4.92  & 2.45  & 2.38  & 2.53  & 3.43  & 3.290 \\
    Jung \etal~\citep{Jung2020ICRA} & ICRA  & \ding{51} & \ding{51} & \ding{51} & 0.98  & 1.24  & 0.98  & 0.89  & 1.15  & 0.57  & 0.97  & 1.83  & 1.076 \\
    Dai \etal~\citep{Dai2022IROS} & IROS  &       & \ding{51} & \ding{51} & 1.50  & 1.00  & 1.50  & 0.90  & 1.80  & 2.80  & 1.20  & 1.90  & 1.575 \\
    Mono-EIO~\citep{Guan2022IROS_EVIO} & IROS  &       & \ding{51} & \ding{51} & 0.61  & 0.34  & 0.43  & 0.26  & 0.40  & 0.40  & 0.26  & 0.40  & 0.388 \\
    EKLT-VIO~\citep{Mahlknecht2022RAL_EKLT-VIO} & RAL   & \ding{51} & \ding{51} & \ding{51} & 0.84  & 0.48  & 0.79  & 0.40  & 0.46  & 0.65  & 0.35  & 0.35  & 0.540 \\
    DPVO~\citep{Teed2023NeurIPS_DPVO} & NIPS  & \ding{51} &       &       & 0.59  & \textcolor[rgb]{ 1,  0,  0}{\textbf{0.02}} & \textcolor[rgb]{ 0,  .439,  .753}{0.05} & \textcolor[rgb]{ 0,  .69,  .314}{0.09} & 0.71  & 0.49  & 0.44  & 0.20  & 0.324 \\
    PL-EVIO~\citep{Guan2024TASE_PL-EVIO} & TASE  & \ding{51} & \ding{51} & \ding{51} & 0.21  & 0.06  & 0.48  & 0.24  & 0.10  & \textcolor[rgb]{ 0,  .439,  .753}{0.12} & \textcolor[rgb]{ 0,  .439,  .753}{0.14} & 0.54  & 0.236 \\
    Lee \etal~\citep{Lee2024RAL} & RAL   & \ding{51} & \ding{51} & \ding{51} & 0.77  & 0.74  & 0.86  & 0.71  & 0.69  & 0.52  & 0.59  & 0.28  & 0.645 \\
    Kai \etal~\citep{Tang2024IROS} & IROS  &       & \ding{51} & \ding{51} & 0.32  & 0.36  & 0.49  & 0.59  & 0.31  & 0.18  & 0.31  & 0.23  & 0.349 \\
    EVI-SAM~\citep{Guan2024AIS_EVI-SAM} & AIS   & \ding{51} & \ding{51} & \ding{51} & 0.16  & 0.11  & 0.27  & 0.30  & 0.13  & 0.15  & 0.24  & 0.34  & 0.213 \\
    DBA-Fusion~\citep{Zhou2024RAL_DBA-Fusion} & RAL   & \ding{51} &       & \ding{51} & \textcolor[rgb]{ 0,  .439,  .753}{0.10} & 0.07  & 0.11  & 0.56  & 0.27  & 0.38  & 0.19  & 0.13  & 0.226 \\
    DEVO~\citep{Klenk20243DV_DEVO} & 3DV   &       & \ding{51} &       & 0.71  & 0.06  & 0.08  & \textcolor[rgb]{ 0,  .69,  .314}{0.09} & \textcolor[rgb]{ 0,  .69,  .314}{0.06} & 0.14  & 0.44  & 0.06  & \textcolor[rgb]{ 0,  .439,  .753}{0.205} \\
    RAMP-VO~\citep{Pellerito2024IROS_RAMPVO} & IROS  & \ding{51} & \ding{51} &       & 0.66  & \textcolor[rgb]{ 0,  .69,  .314}{0.02} & 0.49  & 0.10  & 0.69  & 0.51  & 0.44  & \textcolor[rgb]{ 0,  .69,  .314}{0.03} & 0.367 \\
    DEIO~\citep{Guan2025ICCVW_DEIO} & ICCVW &       & \ding{51} & \ding{51} & \textcolor[rgb]{ 0,  .69,  .314}{0.05} & 0.07  & \textcolor[rgb]{ 0,  .69,  .314}{0.04} & \textcolor[rgb]{ 1,  0,  0}{\textbf{0.06}} & \textcolor[rgb]{ 0,  .439,  .753}{0.09} & \textcolor[rgb]{ 0,  .69,  .314}{0.06} & \textcolor[rgb]{ 0,  .69,  .314}{0.08} & \textcolor[rgb]{ 0,  .439,  .753}{0.04} & \textcolor[rgb]{ 0,  .69,  .314}{0.061} \\
    Choi \etal~\citep{Choi2025RAL} & RAL   &       & \ding{51} & \ding{51} & 0.70  & 0.91  & 0.45  & 0.37  & 0.53  & 0.44  & 0.52  & 0.22  & 0.518 \\
    Choi \etal~\citep{Choi2025RAL} & RAL   & \ding{51} & \ding{51} & \ding{51} & 0.17  & 0.33  & 0.32  & 0.19  & 0.37  & 0.23  & 0.19  & 0.11  & 0.239 \\
    \textbf{DEMO} & \textbf{Ours} &       & \ding{51} & \ding{51} & \textcolor[rgb]{ 1,  0,  0}{\textbf{0.024}} & \textcolor[rgb]{ 0,  .439,  .753}{0.034} & \textcolor[rgb]{ 1,  0,  0}{\textbf{0.031}} & 0.119 & \textcolor[rgb]{ 1,  0,  0}{\textbf{0.025}} & \textcolor[rgb]{ 1,  0,  0}{\textbf{0.045}} & \textcolor[rgb]{ 1,  0,  0}{\textbf{0.028}} & \textcolor[rgb]{ 1,  0,  0}{\textbf{0.025}} & \textcolor[rgb]{ 1,  0,  0}{\textbf{0.041}} \\
    \bottomrule
    \end{tabular}
    \begin{tablenotes}
      \item Trajectories are aligned with the ground truth over the initial 5 seconds.
    \end{tablenotes}
    \end{threeparttable}
    }
  \label{table:sota_comp_davis240c}
\end{table*}

\begin{table*}[t]
  \centering
  \caption{
    Accuracy Comparison [MPE (\%)] of DEMO with Other Baselines on Stereo-HKU~\citep{Chen2023RAL_ESVIO} (346$\times$260)
  }
    \resizebox{\textwidth}{!}{
    \begin{threeparttable}
    \begin{tabular}{llccccccccccccc}
    \toprule
    \multirow{2}{*}{\textbf{Methods}} & 
    \multirow{2}{*}{\textbf{Venue}} & 
    \multicolumn{3}{c}{\textbf{Modality}} & 
    \makebox[4em][c]{\multirow{2}{*}{\makecell{\textit{agg\_}\\\textit{translation}}}} & 
    \makebox[2.8em][c]{\multirow{2}{*}{\makecell{\textit{agg\_}\\\textit{rotation}}}} & 
    \multirow{2}{*}{\makecell{\textit{agg\_}\\\textit{flip}}} & 
    \multirow{2}{*}{\makecell{\textit{agg\_}\\\textit{walk}}} & 
    \multirow{2}{*}{\makecell{\textit{hdr\_}\\\textit{circle}}} & 
    \multirow{2}{*}{\makecell{\textit{hdr\_}\\\textit{slow}}} & 
    \makebox[3em][c]{\multirow{2}{*}{\makecell{\textit{hdr\_}\\\textit{tran\_rota}}}} & 
    \multirow{2}{*}{\makecell{\textit{hdr\_}\\\textit{agg}}} & 
    \multirow{2}{*}{\makecell{\textit{dark\_}\\\textit{normal}}} & 
    \multirow{2}{*}{\textbf{Avg.}} \\
    \cline{3-5}
    &       & \makebox[0.5em][c]{\multirow{1.3}{*}{\scriptsize \textbf{Image}}} & \makebox[0.5em][c]{\multirow{1.3}{*}{\scriptsize \textbf{Event}}} & \makebox[0.8em][c]{\multirow{1.3}{*}{\scriptsize \textbf{IMU}}} &       &       &       &       &       &       &       &       &       &  \\
    \midrule
    \textcolor[rgb]{ .502,  .502,  .502}{VINS-Fusion~\citep{Qin2019arXiv_VINSFusionL}} & \textcolor[rgb]{ .502,  .502,  .502}{arXiv} & \textcolor[rgb]{ .502,  .502,  .502}{\ding{51}$^\text{2}$} & \textcolor[rgb]{ .502,  .502,  .502}{} & \textcolor[rgb]{ .502,  .502,  .502}{\ding{51}} & \textcolor[rgb]{ .502,  .502,  .502}{0.11} & \textcolor[rgb]{ .502,  .502,  .502}{1.34} & \textcolor[rgb]{ .502,  .502,  .502}{1.16} & \textcolor[rgb]{ .502,  .502,  .502}{\textit{failed}} & \textcolor[rgb]{ .502,  .502,  .502}{5.03} & \textcolor[rgb]{ .502,  .502,  .502}{0.13} & \textcolor[rgb]{ .502,  .502,  .502}{0.11} & \textcolor[rgb]{ .502,  .502,  .502}{1.21} & \textcolor[rgb]{ .502,  .502,  .502}{0.86} & \textcolor[rgb]{ .502,  .502,  .502}{1.244} \\
    \textcolor[rgb]{ .502,  .502,  .502}{ORB-SLAM3~\citep{Campos2021TRO_ORB-SLAM3}} & \textcolor[rgb]{ .502,  .502,  .502}{TRO} & \textcolor[rgb]{ .502,  .502,  .502}{\ding{51}$^\text{2}$} & \textcolor[rgb]{ .502,  .502,  .502}{} & \textcolor[rgb]{ .502,  .502,  .502}{\ding{51}} & \textcolor[rgb]{ .502,  .502,  .502}{0.15} & \textcolor[rgb]{ .502,  .502,  .502}{0.35} & \textcolor[rgb]{ .502,  .502,  .502}{0.36} & \textcolor[rgb]{ .502,  .502,  .502}{\textit{failed}} & \textcolor[rgb]{ .502,  .502,  .502}{0.17} & \textcolor[rgb]{ .502,  .502,  .502}{0.16} & \textcolor[rgb]{ .502,  .502,  .502}{0.30} & \textcolor[rgb]{ .502,  .502,  .502}{0.29} & \textcolor[rgb]{ .502,  .502,  .502}{\textit{failed}} & \textcolor[rgb]{ .502,  .502,  .502}{0.254} \\
    \textcolor[rgb]{ .502,  .502,  .502}{EnVIO~\citep{Jung2022TRO_EnVIO}} & \textcolor[rgb]{ .502,  .502,  .502}{TRO} & \textcolor[rgb]{ .502,  .502,  .502}{\ding{51}$^\text{2}$} & \textcolor[rgb]{ .502,  .502,  .502}{} & \textcolor[rgb]{ .502,  .502,  .502}{\ding{51}} & \textcolor[rgb]{ .502,  .502,  .502}{\textit{failed}} & \textcolor[rgb]{ .502,  .502,  .502}{2.12} & \textcolor[rgb]{ .502,  .502,  .502}{2.94} & \textcolor[rgb]{ .502,  .502,  .502}{3.38} & \textcolor[rgb]{ .502,  .502,  .502}{0.85} & \textcolor[rgb]{ .502,  .502,  .502}{0.43} & \textcolor[rgb]{ .502,  .502,  .502}{0.37} & \textcolor[rgb]{ .502,  .502,  .502}{0.50} & \textcolor[rgb]{ .502,  .502,  .502}{\textit{failed}} & \textcolor[rgb]{ .502,  .502,  .502}{1.513} \\
    \textcolor[rgb]{ .502,  .502,  .502}{MSOC-S-IKF~\citep{Zhang2023TRO_MSOC-S-IKF}} & \textcolor[rgb]{ .502,  .502,  .502}{TRO} & \textcolor[rgb]{ .502,  .502,  .502}{\ding{51}$^\text{2}$} & \textcolor[rgb]{ .502,  .502,  .502}{} & \textcolor[rgb]{ .502,  .502,  .502}{\ding{51}} & \textcolor[rgb]{ .502,  .502,  .502}{\textit{failed}} & \textcolor[rgb]{ .502,  .502,  .502}{1.52} & \textcolor[rgb]{ .502,  .502,  .502}{\textit{failed}} & \textcolor[rgb]{ .502,  .502,  .502}{\textit{failed}} & \textcolor[rgb]{ .502,  .502,  .502}{\textit{failed}} & \textcolor[rgb]{ .502,  .502,  .502}{\textit{failed}} & \textcolor[rgb]{ .502,  .502,  .502}{\textit{failed}} & \textcolor[rgb]{ .502,  .502,  .502}{\textit{failed}} & \textcolor[rgb]{ .502,  .502,  .502}{\textit{failed}} & \textcolor[rgb]{ .502,  .502,  .502}{1.520} \\
    \textcolor[rgb]{ .502,  .502,  .502}{ESIO~\citep{Chen2023RAL_ESVIO}} & \textcolor[rgb]{ .502,  .502,  .502}{RAL} & \textcolor[rgb]{ .502,  .502,  .502}{} & \textcolor[rgb]{ .502,  .502,  .502}{\ding{51}$^\text{2}$} & \textcolor[rgb]{ .502,  .502,  .502}{\ding{51}} & \textcolor[rgb]{ .502,  .502,  .502}{0.55} & \textcolor[rgb]{ .502,  .502,  .502}{0.78} & \textcolor[rgb]{ .502,  .502,  .502}{3.17} & \textcolor[rgb]{ .502,  .502,  .502}{1.30} & \textcolor[rgb]{ .502,  .502,  .502}{0.46} & \textcolor[rgb]{ .502,  .502,  .502}{0.31} & \textcolor[rgb]{ .502,  .502,  .502}{0.91} & \textcolor[rgb]{ .502,  .502,  .502}{1.41} & \textcolor[rgb]{ .502,  .502,  .502}{0.35} & \textcolor[rgb]{ .502,  .502,  .502}{1.027} \\
    \textcolor[rgb]{ .502,  .502,  .502}{ESVIO~\citep{Chen2023RAL_ESVIO}} & \textcolor[rgb]{ .502,  .502,  .502}{RAL} & \textcolor[rgb]{ .502,  .502,  .502}{\ding{51}$^\text{2}$} & \textcolor[rgb]{ .502,  .502,  .502}{\ding{51}$^\text{2}$} & \textcolor[rgb]{ .502,  .502,  .502}{\ding{51}} & \textcolor[rgb]{ .502,  .502,  .502}{0.10} & \textcolor[rgb]{ .502,  .502,  .502}{0.17} & \textcolor[rgb]{ .502,  .502,  .502}{0.36} & \textcolor[rgb]{ .502,  .502,  .502}{0.31} & \textcolor[rgb]{ .502,  .502,  .502}{0.16} & \textcolor[rgb]{ .502,  .502,  .502}{0.11} & \textcolor[rgb]{ .502,  .502,  .502}{0.10} & \textcolor[rgb]{ .502,  .502,  .502}{0.10} & \textcolor[rgb]{ .502,  .502,  .502}{0.42} & \textcolor[rgb]{ .502,  .502,  .502}{0.203} \\
    \midrule
    DPVO~\citep{Teed2023NeurIPS_DPVO} & NIPS  & \ding{51} &       &       & 0.07  & \textcolor[rgb]{ 0,  .69,  .314}{0.04} & 0.99  & 1.17  & 0.31  & 0.23  & 0.67  & 0.29  & \textit{failed} & 0.471 \\
    RAMP-VO~\citep{Pellerito2024IROS_RAMPVO} & IROS  & \ding{51} & \ding{51} &       & 0.09  & 0.06  & 1.23  & 1.36  & 1.06  & 0.12  & 0.10  & 0.58  & 0.62  & 0.580 \\
    PL-EVIO~\citep{Guan2024TASE_PL-EVIO} & TASE  & \ding{51} & \ding{51} & \ding{51} & 0.07  & 0.23  & 0.39  & 0.42  & \textcolor[rgb]{ 0,  .439,  .753}{0.14} & 0.13  & 0.10  & 0.14  & 1.35  & 0.330 \\
    DBA-Fusion~\citep{Zhou2024RAL_DBA-Fusion} & RAL   & \ding{51} &       & \ding{51} & 0.13  & 0.16  & 0.83  & 0.37  & 0.18  & \textit{failed} & \textit{failed} & \textcolor[rgb]{ 0,  .439,  .753}{0.10} & 0.27  & 0.291 \\
    Kai \etal~\citep{Tang2024IROS} & IROS  &       & \ding{51} & \ding{51} & 0.21  & 0.28  & 0.81  & \textcolor[rgb]{ 0,  .439,  .753}{0.35} & 0.71  & 0.43  & 0.50  & 0.27  & 0.52  & 0.453 \\
    EVI-SAM~\citep{Guan2024AIS_EVI-SAM} & AIS   & \ding{51} & \ding{51} & \ding{51} & 0.17  & 0.24  & \textcolor[rgb]{ 0,  .439,  .753}{0.32} & \textcolor[rgb]{ 0,  .69,  .314}{0.26} & \textcolor[rgb]{ 0,  .69,  .314}{0.13} & 0.11  & 0.11  & \textcolor[rgb]{ 0,  .439,  .753}{0.10} & 0.85  & \textcolor[rgb]{ 0,  .439,  .753}{0.254} \\
    DEVO~\citep{Klenk20243DV_DEVO} & 3DV   &       & \ding{51} &       & \textcolor[rgb]{ 0,  .69,  .314}{0.06} & \textcolor[rgb]{ 0,  .439,  .753}{0.05} & 0.71  & 0.90  & 0.39  & \textcolor[rgb]{ 0,  .439,  .753}{0.08} & \textcolor[rgb]{ 0,  .69,  .314}{0.08} & 0.26  & \textcolor[rgb]{ 0,  .69,  .314}{0.06} & 0.288 \\
    DEIO~\citep{Guan2025ICCVW_DEIO} & ICCVW &       & \ding{51} & \ding{51} & \textcolor[rgb]{ 0,  .69,  .314}{0.06} & 0.09  & \textcolor[rgb]{ 0,  .69,  .314}{0.2} & 0.48  & \textcolor[rgb]{ 0,  .439,  .753}{0.14} & \textcolor[rgb]{ 0,  .69,  .314}{0.07} & \textcolor[rgb]{ 0,  .439,  .753}{0.09} & \textcolor[rgb]{ 0,  .69,  .314}{0.06} & \textcolor[rgb]{ 0,  .439,  .753}{0.11} & \textcolor[rgb]{ 0,  .69,  .314}{0.144} \\
    \textbf{DEMO} & \textbf{Ours} &       & \ding{51} & \ding{51} & \textcolor[rgb]{ 1,  0,  0}{\textbf{0.026}} & \textcolor[rgb]{ 1,  0,  0}{\textbf{0.025}} & \textcolor[rgb]{ 1,  0,  0}{\textbf{0.114}} & \textcolor[rgb]{ 1,  0,  0}{\textbf{0.076}} & \textcolor[rgb]{ 1,  0,  0}{\textbf{0.065}} & \textcolor[rgb]{ 1,  0,  0}{\textbf{0.038}} & \textcolor[rgb]{ 1,  0,  0}{\textbf{0.036}} & \textcolor[rgb]{ 1,  0,  0}{\textbf{0.034}} & \textcolor[rgb]{ 1,  0,  0}{\textbf{0.022}} & \textcolor[rgb]{ 1,  0,  0}{\textbf{0.048}} \\
    \bottomrule
    \end{tabular}
    \begin{tablenotes}
      \item \ding{51}$^{\text{2}}$ indicates the setting of stereo input. 
      Note that results for the event-based methods ESVO~\citep{Zhou2021TRO_ESVO}, ESVIO\_AA~\citep{Niu2024ICRA_ESVIOAA}, ESVO2~\citep{Niu2025TRO_ESVO2}, and CMaX-SLAM~\citep{Guo2024TRO_CMax-SLAM} are omitted due to unsuccessful runs under these sequences.
    \end{tablenotes}
    \end{threeparttable}
    }
  \label{table:sota_comp_hku}
\end{table*}

\begin{table*}[t]
  \centering
  \caption{
    Accuracy Comparison [MPE (\%)] of DEMO with Other Baselines on UZH-FPV~\citep{Delmerico2019ICRA_UZH-FPV} (346$\times$260)
  }
    \resizebox{0.85\textwidth}{!}{
    \begin{threeparttable}
    \begin{tabular}{llcccc@{\hspace{1pt}}ccccccc@{\hspace{0.5pt}}c}
    \toprule
    \multicolumn{1}{c}{\multirow{2}{*}{\textbf{Methods}}} & 
    \multirow{2}{*}{\textbf{Venue}} & 
    \multicolumn{3}{c}{\textbf{Modality}} &       
    & 
    \multicolumn{6}{c}{\textit{indoor\_forward}}  &       
    & 
    \multirow{2}{*}{\textbf{Avg.}} \\
    \cline{3-5}\cline{7-12}          
    &       & \makebox[0.5em][c]{\multirow{1.3}{*}{\scriptsize \textbf{Image}}} & \makebox[0.5em][c]{\multirow{1.3}{*}{\scriptsize \textbf{Event}}} & \makebox[0.8em][c]{\multirow{1.3}{*}{\scriptsize \textbf{IMU}}} &       & \multirow{1.3}{*}{\textit{3}} & \multirow{1.3}{*}{\textit{5}} & \multirow{1.3}{*}{\textit{6}} & \multirow{1.3}{*}{\textit{7}} & \multirow{1.3}{*}{\textit{9}} & \multirow{1.3}{*}{\textit{10}} &       &  \\
    \midrule
    \textcolor[rgb]{ .502,  .502,  .502}{VINS-Fusion~\citep{Qin2019arXiv_VINSFusionL}} & \textcolor[rgb]{ .502,  .502,  .502}{arXiv} & \textcolor[rgb]{ .502,  .502,  .502}{\ding{51}$^\text{2}$} & \textcolor[rgb]{ .502,  .502,  .502}{} & \textcolor[rgb]{ .502,  .502,  .502}{\ding{51}} & \textcolor[rgb]{ .502,  .502,  .502}{} & \textcolor[rgb]{ .502,  .502,  .502}{0.84} & \textcolor[rgb]{ .502,  .502,  .502}{\textit{failed}} & \textcolor[rgb]{ .502,  .502,  .502}{1.45} & \textcolor[rgb]{ .502,  .502,  .502}{0.61} & \textcolor[rgb]{ .502,  .502,  .502}{2.87} & \textcolor[rgb]{ .502,  .502,  .502}{4.48} & \textcolor[rgb]{ .502,  .502,  .502}{} & \textcolor[rgb]{ .502,  .502,  .502}{2.050} \\
    \textcolor[rgb]{ .502,  .502,  .502}{ORB-SLAM3~\citep{Campos2021TRO_ORB-SLAM3}} & \textcolor[rgb]{ .502,  .502,  .502}{TRO} & \textcolor[rgb]{ .502,  .502,  .502}{\ding{51}$^\text{2}$} & \textcolor[rgb]{ .502,  .502,  .502}{} & \textcolor[rgb]{ .502,  .502,  .502}{\ding{51}} & \textcolor[rgb]{ .502,  .502,  .502}{} & \textcolor[rgb]{ .502,  .502,  .502}{0.55} & \textcolor[rgb]{ .502,  .502,  .502}{1.19} & \textcolor[rgb]{ .502,  .502,  .502}{\textit{failed}} & \textcolor[rgb]{ .502,  .502,  .502}{0.36} & \textcolor[rgb]{ .502,  .502,  .502}{0.77} & \textcolor[rgb]{ .502,  .502,  .502}{1.02} & \textcolor[rgb]{ .502,  .502,  .502}{} & \textcolor[rgb]{ .502,  .502,  .502}{0.778} \\
    \midrule
    Ultimate-SLAM~\citep{Vidal2018RAL_UltimateSLAM} & RAL   & \ding{51} & \ding{51} & \ding{51} & \textcolor[rgb]{ .502,  .502,  .502}{} & \textit{failed} & \textit{failed} & \textit{failed} & \textit{failed} & \textit{failed} & \textit{failed} & \textcolor[rgb]{ .502,  .502,  .502}{} & --- \\
    VINS-MONO~\citep{Qin2018TRO_VINSMono} & TRO   & \ding{51} &       & \ding{51} &       & 0.65  & 1.07  & \textcolor[rgb]{ 0,  .439,  .753}{0.25} & 0.37  & 0.51  & 0.92  &       & 0.628 \\
    DPVO~\citep{Teed2023NeurIPS_DPVO} & NIPS  & \ding{51} &       &       &       & \textit{failed} & \textit{failed} & \textit{failed} & \textit{failed} & \textit{failed} & \textit{failed} &       & --- \\
    RAMP-VO~\citep{Pellerito2024IROS_RAMPVO} & IROS  & \ding{51} & \ding{51} &       &       & \textit{failed} & \textit{failed} & \textit{failed} & \textit{failed} & \textit{failed} & \textit{failed} &       & --- \\
    PL-EVIO~\citep{Guan2024TASE_PL-EVIO} & TASE  & \ding{51} & \ding{51} & \ding{51} &       & 0.38  & 0.9   & 0.3   & 0.55  & \textcolor[rgb]{ 0,  .439,  .753}{0.44} & 1.06  &       & 0.605 \\
    DBA-Fusion~\citep{Zhou2024RAL_DBA-Fusion} & RAL   & \ding{51} &       & \ding{51} &       & \textit{failed} & \textit{failed} & \textit{failed} & \textit{failed} & \textit{failed} & \textit{failed} &       & --- \\
    DEVO~\citep{Klenk20243DV_DEVO} & 3DV   &       & \ding{51} &       &       & \textcolor[rgb]{ 0,  .439,  .753}{0.37} & \textcolor[rgb]{ 0,  .439,  .753}{0.4} & 0.31  & 0.5   & 0.61  & \textcolor[rgb]{ 0,  .439,  .753}{0.52} &       & 0.452 \\
    DEIO~\citep{Guan2025ICCVW_DEIO} & ICCVW &       & \ding{51} & \ding{51} &       & 0.39  & \textcolor[rgb]{ 0,  .69,  .314}{0.36} & 0.33  & \textcolor[rgb]{ 0,  .439,  .753}{0.32} & 0.59  & 0.55  &       & \textcolor[rgb]{ 0,  .439,  .753}{0.423} \\
    Choi \etal~\citep{Choi2025RAL} & RAL   & \ding{51} & \ding{51} & \ding{51} &       & \textcolor[rgb]{ 0,  .69,  .314}{0.19} & 1.05  & \textcolor[rgb]{ 0,  .69,  .314}{0.14} & \textcolor[rgb]{ 0,  .69,  .314}{0.21} & \textcolor[rgb]{ 0,  .69,  .314}{0.32} & \textcolor[rgb]{ 0,  .69,  .314}{0.33} &       & \textcolor[rgb]{ 0,  .69,  .314}{0.373} \\
    \textbf{DEMO} & \textbf{Ours} &       & \ding{51} & \ding{51} &       & \textcolor[rgb]{ 1,  0,  0}{\textbf{0.067}} & \textcolor[rgb]{ 1,  0,  0}{\textbf{0.095}} & \textcolor[rgb]{ 1,  0,  0}{\textbf{0.063}} & \textcolor[rgb]{ 1,  0,  0}{\textbf{0.153}} & \textcolor[rgb]{ 1,  0,  0}{\textbf{0.104}} & \textcolor[rgb]{ 1,  0,  0}{\textbf{0.071}} &       & \textcolor[rgb]{ 1,  0,  0}{\textbf{0.092}} \\
    \bottomrule
    \end{tabular}
    \begin{tablenotes}
      \item \ding{51}$^{\text{2}}$ indicates the setting of stereo input. 
    \end{tablenotes}
    \end{threeparttable}
    }
  \label{table:sota_comp_uzhfpv}
\end{table*}

VECtor~\citep{Gao2022RAL_VECtor} is the first comprehensive dataset captured using a multi-sensor setup, providing stereo event data at 640$\times$480 resolution along with other sensors.
As shown in Table~\ref{table:sota_comp_vector}, our DEMO achieves the best MPE in 5 out 10 sequences.
Benefiting from high-quality frames rich in texture, DPVO~\citep{Teed2023NeurIPS_DPVO} achieves the best average MPE using only image data.
Nevertheless, our method demonstrates competitive performance relying solely on event data and IMU.
Compared to other event-based methods, DEMO reduces the average MPE by 39.4\% over DEVO~\citep{Klenk20243DV_DEVO} and 43.1\% over DEIO~\citep{Guan2025ICCVW_DEIO}.
Furthermore, ESVO~\citep{Zhou2021TRO_ESVO} fails on 9 out of the 10 sequences.
DEMO also achieves substantial gains over other stereo-based methods, outperforming ESVIO~\citep{Chen2023RAL_ESVIO} and ORB-SLAM3~\citep{Campos2021TRO_ORB-SLAM3} by 63.0\% and 75.6\%, respectively.

\subsubsection{DAVIS240C:}

DAVIS240C~\citep{Mueggler2017IJRR_DAVIS240C} is a classical monocular event-based SLAM benchmark that provides event and image data at a resolution of 240$\times$180.
All baseline results, except for DPVO~\citep{Teed2023NeurIPS_DPVO}, DBA-Fusion~\citep{Zhou2024RAL_DBA-Fusion}, and DEVO~\citep{Klenk20243DV_DEVO}, are directly taken from the original papers, which used the same trajectory alignment protocol.
The evaluations of these three methods are conducted using their publicly released source codes.
Table~\ref{table:sota_comp_davis240c} presents the MPE results of our DEMO and other 20 advanced methods, including monocular image-based, event-based, and their combined approaches.
The results show that DEMO has the best average MPE, achieving the lowest MPE in 6 out of 8 scenes.
Compared to other methods that incorporate image modalities, among which EVI-SAM~\citep{Guan2024AIS_EVI-SAM} achieves the best MPE (0.213), DEMO demonstrates that high localization accuracy can be achieved without using image data, reaching an MPE of 0.047 in challenging scenarios characterized by motion blur and HDR.
In particular, DEMO attains a 32.4\% reduction in average MPE compared to DEIO~\citep{Guan2025ICCVW_DEIO}, which also uses both event and IMU data, and a 79.8\% reduction compared to DEVO~\citep{Klenk20243DV_DEVO}, which relies solely on event data.

\subsubsection{Stereo-HKU:}
Stereo-HKU~\citep{Chen2023RAL_ESVIO} offers 346$\times$260 stereo event and image data under rapid 6-DoF motion and challenging HDR scenarios.
Table~\ref{table:sota_comp_hku} compares our DEMO with 13 baseline methods, covering stereo and monocular approaches with different modality configurations.
Our DEMO outperforms all baseline methods across all nine sequences and achieves the best average MPE of 0.048, followed by DEIO~\citep{Guan2025ICCVW_DEIO} (0.144) and EVI-SAM~\citep{Guan2024AIS_EVI-SAM} (0.254).
ESVO~\citep{Zhou2021TRO_ESVO}, ESVIO\_AA~\citep{Niu2024ICRA_ESVIOAA}, and ESVO2~\citep{Niu2025TRO_ESVO2}, which are stereo-based methods, fail to produce valid results on all sequences, despite the latter two incorporating IMU data.
On the challenging sequences \textit{agg\_flip}, \textit{agg\_walk}, and \textit{dark\_norm}, our DEMO achieves marked reductions in MPE of 43.0\%, 84.1\%, and 79.6\%, respectively, compared to the second-best DEIO~\citep{Guan2025ICCVW_DEIO}, which employs the same modality setup.

\begin{table}[tb]
  \small
  \centering
  \caption{
    Translational ATE (RMSE, cm), Translational Drift (\%), and Rotational Drift (deg/m) on UZH-FPV
  }
    \begin{tabular}{ccccc}
    \toprule
    \multicolumn{1}{l}{\textit{\makecell{indoor\_forward}}} & \textbf{Metric} & \textbf{DEVO}  & \textbf{DEIO}  & \textbf{DEMO} \\
    \midrule
    \multirow{3}{*}{\textit{3}} & ATE   & 118.628 & 126.693 & \textbf{23.360} \\
          & Trans. & 2.133 & 2.158 & \textbf{0.955} \\
          & Rot.  & 0.060 & 0.060 & \textbf{0.047} \\
    \midrule
    \multirow{3}{*}{\textit{5}} & ATE   & 25.228 & 21.505 & \textbf{5.255} \\
          & Trans. & 1.955 & \textbf{1.000} & 1.236 \\
          & Rot.  & 0.049 & 0.065 & \textbf{0.035} \\
    \midrule
    \multirow{3}{*}{\textit{6}} & ATE   & 72.077 & 76.765 & \textbf{16.724} \\
          & Trans. & 2.232 & 2.304 & \textbf{1.517} \\
          & Rot.  & 0.108 & 0.106 & \textbf{0.091} \\
    \midrule
    \multirow{3}{*}{\textit{7}} & ATE   & 173.582 & 114.050 & \textbf{54.047} \\
          & Trans. & 2.927 & 1.914 & \textbf{1.062} \\
          & Rot.  & 0.176 & 0.128 & \textbf{0.042} \\
    \midrule
    \multirow{3}{*}{\textit{9}} & ATE   & 83.667 & 86.467 & \textbf{13.986} \\
          & Trans. & 1.713 & 1.712 & \textbf{0.426} \\
          & Rot.  & \textbf{0.024} & 0.026 & 0.030 \\
    \midrule
    \multirow{3}{*}{\textit{10}} & ATE   & 84.791 & 84.134 & \textbf{9.985} \\
          & Trans. & 1.975 & 2.026 & \textbf{0.275} \\
          & Rot.  & 0.028 & 0.024 & \textbf{0.024} \\
    \midrule
    \multirow{3}{*}{\textbf{Avg.}} & ATE   & 92.995 & 84.936 & \textbf{20.560} \\
          & Trans. & 2.156 & 1.852 & \textbf{0.912} \\
          & Rot.  & 0.074 & 0.068 & \textbf{0.045} \\
    \bottomrule
    \end{tabular}%
  \label{table:sota3_comp_uzhfpv}%
\end{table}%

\subsubsection{UZH-FPV:}

UZH-FPV~\citep{Delmerico2019ICRA_UZH-FPV} is a dataset for drone racing and provides a series of aggressive flight scenarios, captured at a resolution of 346$\times$260.
Table~\ref{table:sota_comp_uzhfpv} presents the MPE results of our DEMO and 10 SOTA methods on six challenging sequences.
The presence of large accelerations and rapid rotations in the dataset severely degrades the performance of image-based methods such as VINS-Fusion~\citep{Qin2019arXiv_VINSFusionL} and ORB-SLAM3~\citep{Campos2021TRO_ORB-SLAM3}, as well as learning-based approaches like DPVO~\citep{Teed2023NeurIPS_DPVO} and DBA-Fusion~\citep{Zhou2024RAL_DBA-Fusion}.
In contrast, our DEMO, which leverages event and IMU data, achieves the lowest MPE across all sequences.
Particularly, DEMO reduces the average MPE by 75.3\% and 78.2\% compared to the second- and third-best methods, Choi~\etal~\citep{Choi2025RAL} and DEIO~\citep{Guan2025ICCVW_DEIO}, respectively, where the former uses image, event, and IMU data, and the latter adopts the same event and IMU setup as DEMO.

In addition to MPE, Table~\ref{table:sota3_comp_uzhfpv} reports the translational ATE (RMSE, cm), translational drift (\%), and rotational drift (deg/m) of \mbox{DEVO~\citep{Klenk20243DV_DEVO}}, \mbox{DEIO~\citep{Guan2025ICCVW_DEIO}}, and DEMO.
Following the evaluation definition used by the UZH-FPV benchmark, we evaluate available subtrajectories with nominal lengths of 40, 60, 80, 100, and 120~m.
Translational drift (\%) and rotational drift (deg/m) are computed by averaging the relative translation error and rotation angle, respectively, each normalized by the nominal segment length.
For each sequence, we average over valid subtrajectories and omit unsupported lengths.
DEMO achieves the lowest ATE on all six sequences, with an average of 20.560~cm, which is 77.9\% lower than DEVO and 75.8\% lower than DEIO.
It also achieves the lowest translational drift on five sequences and the lowest rotational drift on four, with comparable rotational results on the other two.
The average translational and rotational drifts are 0.912\% and 0.045~deg/m, respectively.
Compared with DEVO and DEIO, these represent reductions of 57.7\% and 50.8\% in translational drift, and 39.5\% and 34.3\% in rotational drift, respectively.
These improvements provide additional evidence of DEMO's positional accuracy and rotational consistency under aggressive motion conditions.

\begin{figure*}[t]
    \centering
    \includegraphics[width=2\columnwidth]{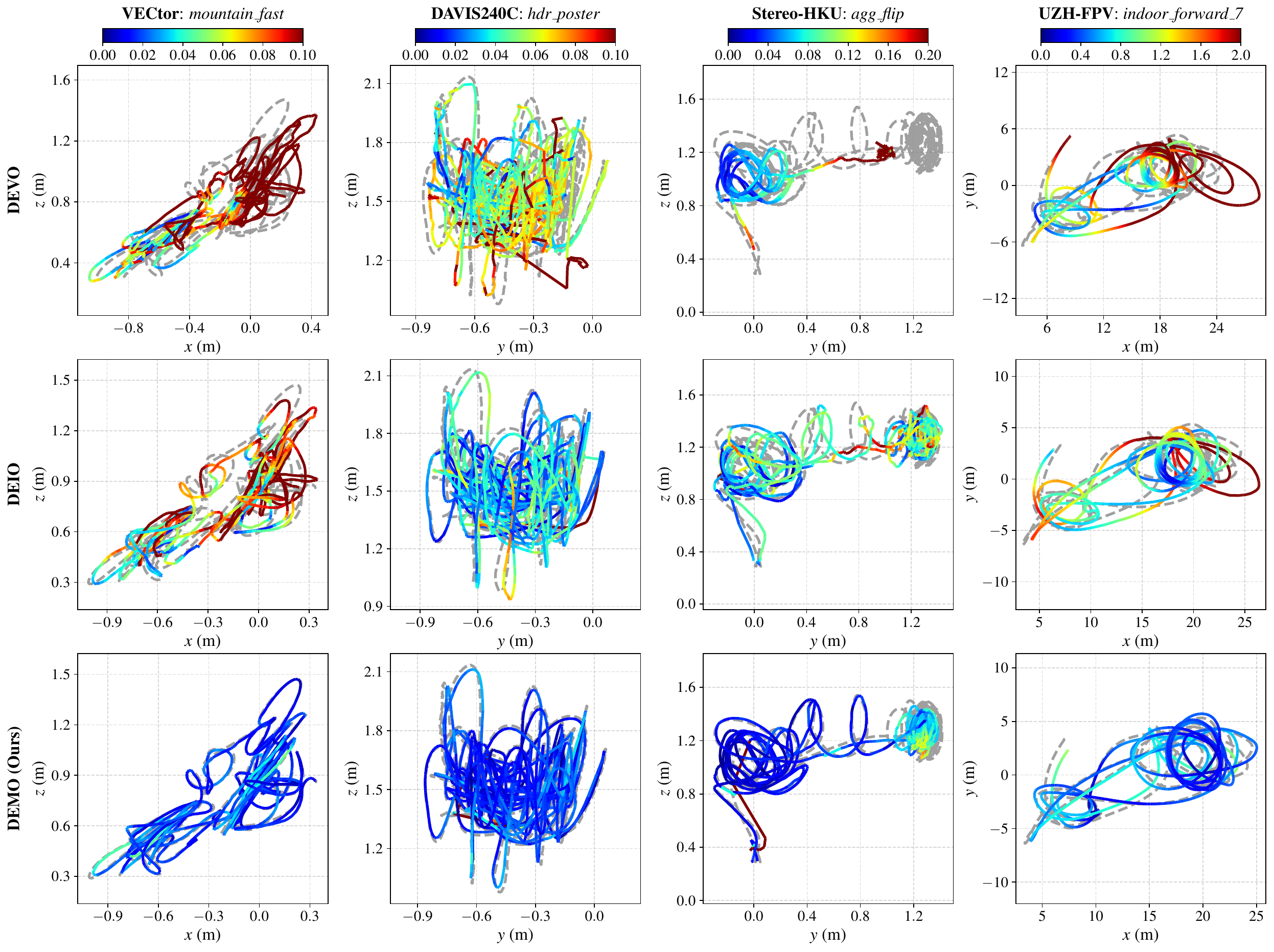}
    \caption{
    Trajectory comparisons of our DEMO and two top-performing methods, DEVO~\citep{Klenk20243DV_DEVO} and DEIO~\citep{Guan2025ICCVW_DEIO}, across diverse scenarios.
    Colored and dashed lines represent estimated and ground truth trajectories, respectively.
    The color bar indicates the magnitude of instantaneous MPE along the trajectory.
    }
    \label{fig:comp_traj}
\end{figure*}

\begin{figure*}[tb]
    \centering
    \includegraphics[width=2\columnwidth]{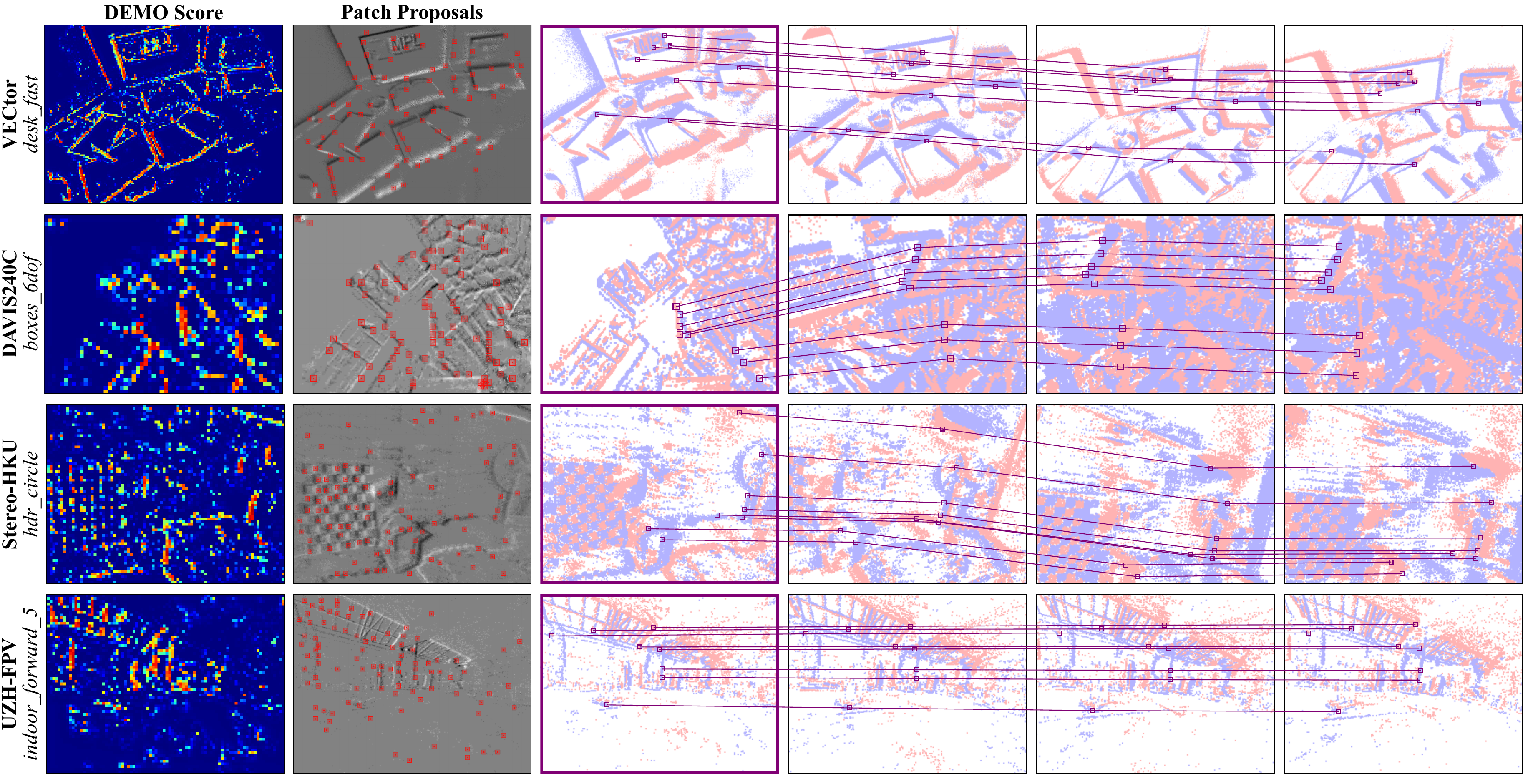}
    \caption{
    Visualization of score maps, event patch proposals, and patch trajectories.
    The score maps predicted by PPN exhibit strong discriminative responses, and the resulting patch proposals are concentrated in regions with significant events.
    Each patch is then tracked across frames, with its trajectory formed by reprojections into multiple frames, rather than repeated use of the original patch region.
    }
    \label{fig:inno}
\end{figure*}

\begin{table*}[tb]
  \centering
  \caption{Ablation Study [MPE (\%)] of Scoring Architecture, Score Supervision, and Patch Sampling}
    \resizebox{\textwidth}{!}{
    \begin{tabular}{lcccccccccc}
    \toprule
    \multirow{3}{*}{\textbf{Variants}} & \multicolumn{3}{c}{\textbf{Score Predictor}} &       & \multicolumn{2}{c}{\textbf{Sampling}} &       & \multirow{3}{*}{\textbf{UZH-FPV}} & \multirow{3}{*}{\textbf{Stereo-HKU}} & \multirow{3}{*}{\textbf{Avg.}} \\
\cline{2-4}\cline{6-7}          & \textbf{Structure} & \textbf{Loss} & \makecell{\textbf{PPN Loss}\\\textbf{Aggregation}} &       & \textbf{Training} & \textbf{Inference} &       &       &       &  \\
    \midrule
    DEMO\_V0 & Scorer & Scorer & ---   &       & 3P-Random & PG-Multinomial &       & 0.678 & 0.382 & 0.530 \\
    DEMO\_V0-RF51 & Scorer-RF51 & Scorer & ---   &       & 3P-Random & PG-Multinomial &       & 0.636 & 0.348 & 0.492 \\
    DEMO\_V1 & PPN   & Scorer & ---   &       & 3P-Random & PG-Multinomial &       & 0.525 & 0.338 & 0.432 \\
    DEMO\_V2 & PPN   & PPN   & $\rm{min}$ &       & 3P-Random & PG-Multinomial &       & 0.571 & 0.376 & 0.473 \\
    DEMO\_V3 & PPN   & PPN   & $\rm{min}$ &       & NMS   & PG-Multinomial &       & 0.581 & \textcolor[rgb]{ 0,  .439,  .753}{0.305} & 0.443 \\
    DEMO\_V4 & PPN   & PPN   & $\rm{min}$ &       & NMS   & NMS   &       & \textcolor[rgb]{ 0,  .439,  .753}{0.514} & \textcolor[rgb]{ 0,  .69,  .314}{0.286} & \textcolor[rgb]{ 0,  .69,  .314}{0.400} \\
    DEMO\_B-MD & PPN   & PPN   & $\rm{median}$ &       & NMS   & CasNMS &       & \textcolor[rgb]{ 0,  .69,  .314}{0.415} & 0.390 & \textcolor[rgb]{ 0,  .439,  .753}{0.403} \\
    DEMO\_B & PPN   & PPN   & $\rm{min}$ &       & NMS   & CasNMS &       & \textcolor[rgb]{ 1,  0,  0}{\textbf{0.403}} & \textcolor[rgb]{ 1,  0,  0}{\textbf{0.258}} & \textcolor[rgb]{ 1,  0,  0}{\textbf{0.331}} \\
    \bottomrule
    \end{tabular}%
    }
  \label{table:ablation_ppn}%
\end{table*}%

\subsubsection{Qualitative Evaluations:}

Fig.~\ref{fig:comp_traj} illustrates a qualitative comparison of the estimated trajectories from the proposed DEMO and the two top-performing SOTA methods, \ie, DEVO~\citep{Klenk20243DV_DEVO} and DEIO~\citep{Guan2025ICCVW_DEIO}.
In these challenging scenarios characterized by low lighting and rapid motion, the trajectories estimated by DEMO align more closely with the ground truth.
Additionally, as depicted in Fig.~\ref{fig:inno}, our proposed PPN effectively extracts discriminative event patches and ensures stable tracking across consecutive frames.
The resulting trajectory consists of reprojections of the same patch into multiple frames, rather than the original patch regions themselves.
More video demos, including the challenges presented by our evaluated sequence and the estimated trajectory, are available on our project website.

\subsection{Ablation Study}

To ensure a fair comparison across all experimental variants, we standardized the system initialization by uniformly setting the inverse depths of all event patches to 1, thereby eliminating potential biases introduced by random depth initialization.

\subsubsection{Impact of PPN Design and Patch Sampling:}

Table~\ref{table:ablation_ppn} evaluates the effects of scorer architecture, score supervision, and patch sampling on the UZH-FPV~\citep{Delmerico2019ICRA_UZH-FPV} and Stereo-HKU~\citep{Chen2023RAL_ESVIO} datasets. The Avg. column reports the mean of the two dataset-level MPE values.
DEMO\_V0 follows the DEVO training scheme and applies pooled-grid multinomial sampling for patch selection during inference.

We first evaluate the effects of receptive-field size and scoring architecture on odometry accuracy.
DEMO\_V0-RF51 enlarges the independent scorer's receptive field from 12$\times$12 to 51$\times$51 by adjusting its convolution kernels and dilations with only 224 additional parameters (6465 vs. 6689), while retaining the original voxel-based scoring branch, score loss, and sampling strategy.
This reduces the average MPE from 0.530 to 0.492.
With the same receptive-field size, loss, and sampling settings, DEMO\_V1 reuses the matching feature encoder and employs a PPN scoring head with only 4161 parameters, further reducing the average MPE to 0.432.
These results support the proposed PPN architecture, which scores shared matching features to ensure receptive-field consistency while achieving lower odometry error with fewer additional scoring parameters.

The benefit of the proposed PPN supervision also depends on how the predicted scores are used for patch selection.
With Grid-Multinomial sampling during inference, replacing the scorer loss with the PPN loss in DEMO\_V2 increases the average MPE from 0.432 to 0.473 compared with DEMO\_V1.
Using NMS during training in DEMO\_V3 lowers the average MPE to 0.443, but it remains above that of DEMO\_V1.
Applying NMS during inference as well in DEMO\_V4 reduces the average MPE to 0.400, yielding lower error than DEMO\_V1 on both datasets.
This configuration combines the proposed PPN supervision with spatial suppression during patch selection.
Replacing standard inference NMS with the proposed CasNMS in DEMO\_B further reduces the average MPE to 0.331, demonstrating the additional gain from the cascaded selection strategy.

Within-patch residual aggregation also affects the effectiveness of PPN supervision.
DEMO\_B-MD constructs the PPN confidence target in Eq.~(\ref{eq:scoring_func}) using the median instead of the within-patch minimum defined in Eq.~(\ref{eq:flow_residual}), while retaining the flow loss and all other configurations of DEMO\_B.
This increases the average MPE from 0.331 to 0.403, with higher errors on both datasets.
These results suggest that emphasizing the strongest local agreement between the ground-truth and optimized projections within each patch provides more effective PPN supervision than using the typical agreement across its pixels.
Overall, DEMO\_B achieves the lowest error on both datasets among the evaluated variants.

\begin{figure}[t]
    \centering
    \includegraphics[width=\columnwidth]{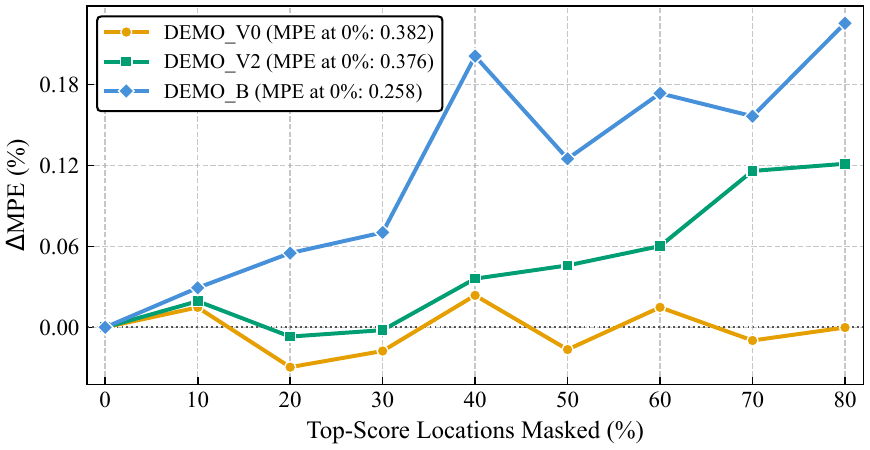}
    \caption{
    Effect of excluding high-scoring locations from patch selection on Stereo-HKU.
    Curves show changes in MPE (\%) relative to each variant's unmasked baseline, whose MPE is given in the legend.
    Refer to Table~\ref{table:ablation_ppn} for detailed configurations of each variant.
    }
    \label{fig:score_mask_analysis}
\end{figure}

\subsubsection{Utility of Learned Patch Scores:}

We further examine whether the predicted scores identify locations useful for odometry by selectively excluding high-scoring locations during inference.
We evaluate DEMO\_V0, DEMO\_V2, and DEMO\_B, whose configurations are defined in Table~\ref{table:ablation_ppn}, on Stereo-HKU.
For each predicted score map, locations are ranked by their scores, and the highest-scoring fraction is excluded from patch selection.
The number of selected patches per frame is fixed at 96 for all variants and mask ratios.
Fig.~\ref{fig:score_mask_analysis} shows the resulting changes in MPE relative to each variant's unmasked baseline for mask ratios from 0\% to 80\%.

DEMO\_V0 uses the scorer architecture and score supervision adopted in DEVO~\citep{Klenk20243DV_DEVO}.
DEMO\_V2 adopts the proposed PPN architecture and supervision while retaining the same training and inference sampling strategies.
As the mask ratio grows, DEMO\_V0's MPE fluctuates around its unmasked baseline without a sustained increase.
In contrast, DEMO\_V2's MPE generally increases as more high-scoring locations are excluded.
This contrast suggests that the scores learned with PPN and its supervision better reflect the usefulness of candidate locations for accurate odometry.

DEMO\_B further combines the PPN architecture and supervision with NMS during training and CasNMS during inference.
It achieves its lowest MPE without masking.
Across all tested mask ratios from 10\% to 80\%, excluding high-scoring locations increases its MPE, with a larger increase than that observed for DEMO\_V2.
This stronger sensitivity is consistent with the sampling process in DEMO\_B relying more strongly on the high-scoring locations identified by PPN.
Together, these results support the role of learned PPN scores in guiding patch selection towards locations useful for odometry.

\subsubsection{Run-to-Run Stability:}

\begin{figure}[t]
    \centering
    \includegraphics[width=\columnwidth]{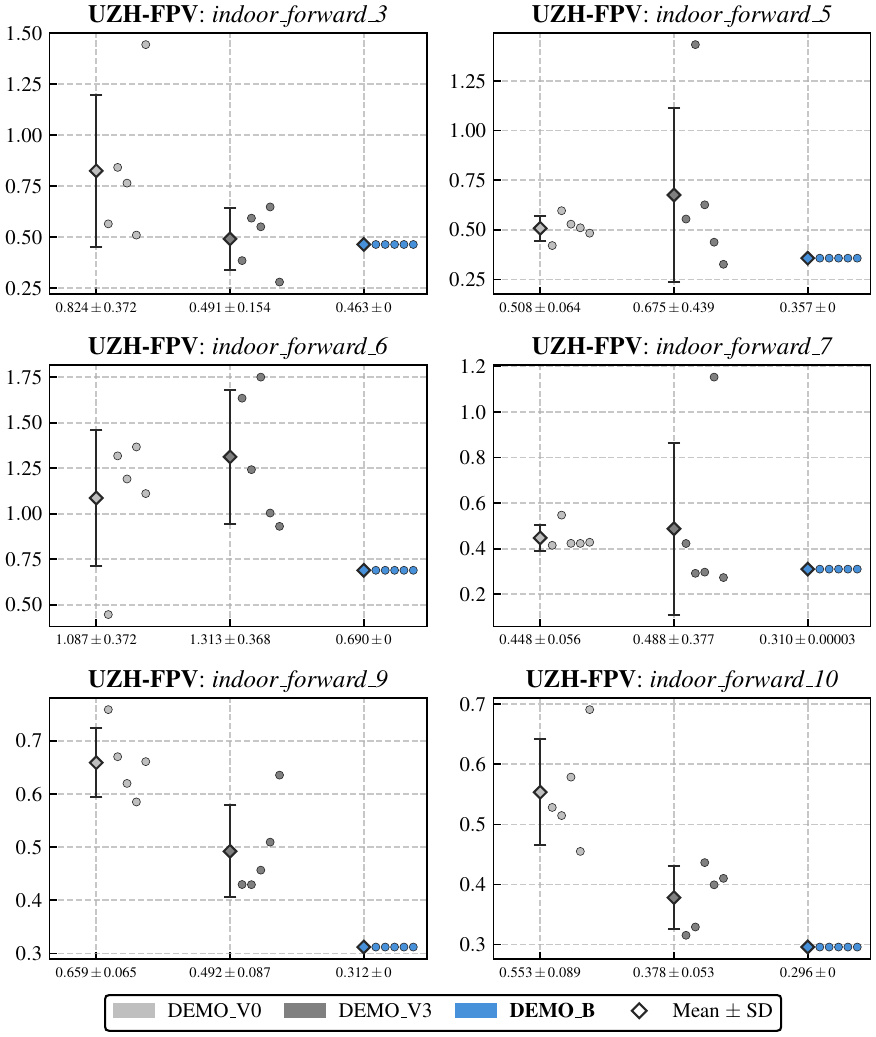}
    \caption{
    Run-to-run variability of MPE (\%) over five inference runs on each of six UZH-FPV sequences.
    Circles show individual runs, diamonds indicate the mean, and error bars represent one sample standard deviation above and below the mean.
    Refer to Table~\ref{table:ablation_ppn} for detailed configurations of each variant.
    }
    \label{fig:casnms_variance}
\end{figure}

We further evaluate how patch sampling during inference affects the run-to-run stability of odometry estimates.
We compare DEMO\_V0, DEMO\_V3, and DEMO\_B, whose configurations are defined in Table~\ref{table:ablation_ppn}, over five inference runs on each of six UZH-FPV sequences.
For each variant, the input sequence, trained model weights, and initialization are held fixed across runs, with inference restarted for every trial.
DEMO\_V0 and DEMO\_V3 use stochastic pooled-grid multinomial sampling, whereas DEMO\_B uses deterministic CasNMS.
DEMO\_V3 and DEMO\_B share the PPN architecture and training configuration, allowing us to examine their behavior under different inference sampling strategies.

Fig.~\ref{fig:casnms_variance} shows the individual MPE values and their mean with one sample standard deviation.
The mean of the per-sequence sample standard deviations across the six sequences is 0.170 and 0.246 percentage points for DEMO\_V0 and DEMO\_V3, respectively.
DEMO\_B exhibits negligible variation: the observed standard deviation is zero on five sequences and approximately 3.4$\times$10\textsuperscript{-5} percentage points on the remaining sequence.
The near-zero variation observed with CasNMS is consistent with its deterministic patch selection, supporting improved repeatability of odometry estimates under the evaluated conditions.

\subsubsection{\texorpdfstring{Impact of $R_1$ in CasNMS:}{Impact of R1 in CasNMS:}}

\begin{figure}[t]
    \centering
    \includegraphics[width=\columnwidth]{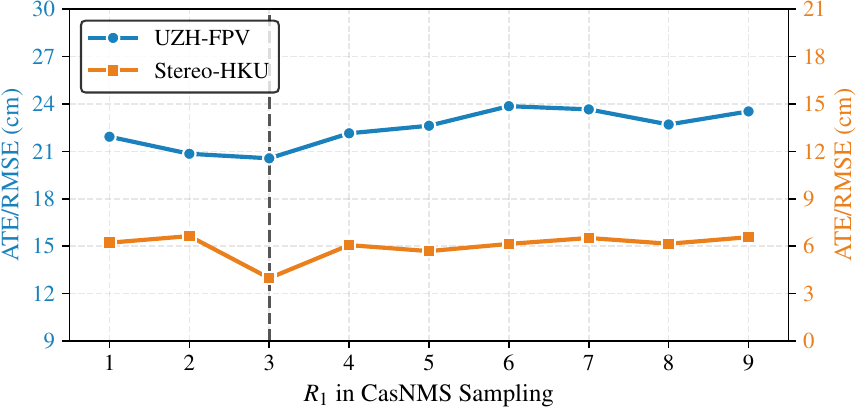}
    \caption{
    Sensitivity of accuracy [ATE/RMSE (cm)] to the radius $R_1$ in CasNMS sampling using the full DEMO configuration across datasets of different resolutions.
    }
    \label{fig:ablation_nmsr}
\end{figure}

We analyze the sensitivity of DEMO to the CasNMS radius $R_1$ using the full configuration defined in Table~\ref{table:ablation_factor}.
The experiment varies $R_1$ from 1 to 9 on UZH-FPV and Stereo-HKU while keeping all other settings fixed.
Fig.~\ref{fig:ablation_nmsr} reports the average ATE across the evaluated sequences of each dataset.
Both datasets achieve their lowest ATE at $R_1 = \text{3}$, with 20.56\,cm on UZH-FPV and 3.974\,cm on Stereo-HKU.
The ATE varies non-monotonically with $R_1$, and increasing the suppression radius beyond 3 provides no consistent improvement on either dataset.
Based on these results, we use a setting of $R_1 = \text{3}$ in this work.

\subsubsection{Multi-Factor Ablation:}

\begin{table*}[tb]
  \centering
  \caption{
      Ablation Study of Multi-Factor Graph Based on MPE (\%), Relative Translation Error (RTE, \%), Relative Rotation Error (RRE, deg/m), and RMS Log-Scale Drift
    }
    \resizebox{0.9\textwidth}{!}{
    \begin{threeparttable}
    \begin{tabular}{lcccccccc@{\hspace{0.5pt}}cccc}
    \toprule
    \multirow{2}[2]{*}{\textbf{Variants}} & \multirow{2}[2]{*}{\textbf{\makecell{Event\\Factor}}} & \multirow{2}[2]{*}{\textbf{\makecell{Proximity\\Factor}}} & \multirow{2}[2]{*}{\textbf{\makecell{IMU\\Factor}}} & \multicolumn{4}{c}{\textbf{Stereo-HKU}} &       & \multicolumn{4}{c}{\textbf{DAVIS240C}} \\
\cmidrule{5-8}\cmidrule{10-13}          &       &       &       & \textbf{MPE} & \textbf{RTE} & \textbf{RRE} & \textbf{Scale Drift} &       & \textbf{MPE} & \textbf{RTE} & \textbf{RRE} & \textbf{Scale Drift} \\
    \midrule
    DEMO\_B & \ding{51} &       &       & 0.258 & 1.413 & 0.356 & 0.240 &       & 0.359 & 1.424 & 1.001 & 0.772 \\
    DEMO\_P & \ding{51} & \ding{51} &       & 0.217 & \textcolor[rgb]{ 0,  .439,  .753}{1.201} & \textcolor[rgb]{ 0,  .439,  .753}{0.342} & \textcolor[rgb]{ 0,  .439,  .753}{0.183} &       & \textcolor[rgb]{ 0,  .439,  .753}{0.228} & \textcolor[rgb]{ 0,  .439,  .753}{0.874} & \textcolor[rgb]{ 0,  .439,  .753}{0.792} & \textcolor[rgb]{ 0,  .439,  .753}{0.515} \\
    DEMO\_I & \ding{51} &       & \ding{51} & 0.091 & \textcolor[rgb]{ 0,  .69,  .314}{0.590} & \textcolor[rgb]{ 0,  .69,  .314}{0.213} & \textcolor[rgb]{ 0,  .69,  .314}{0.053} &       & \textcolor[rgb]{ 0,  .69,  .314}{0.061} & \textcolor[rgb]{ 0,  .69,  .314}{0.221} & \textcolor[rgb]{ 0,  .69,  .314}{0.095} & \textcolor[rgb]{ 0,  .69,  .314}{0.047} \\
    \textbf{DEMO} & \ding{51} & \ding{51} & \ding{51} & 0.048 & \textcolor[rgb]{ 1,  0,  0}{\textbf{0.397}} & \textcolor[rgb]{ 1,  0,  0}{\textbf{0.171}} & \textcolor[rgb]{ 1,  0,  0}{\textbf{0.035}} &       & \textcolor[rgb]{ 1,  0,  0}{\textbf{0.041}} & \textcolor[rgb]{ 1,  0,  0}{\textbf{0.148}} & \textcolor[rgb]{ 1,  0,  0}{\textbf{0.069}} & \textcolor[rgb]{ 1,  0,  0}{\textbf{0.037}} \\
    \midrule
    \textcolor[rgb]{ .502,  .502,  .502}{DEMO\_I\textsuperscript{\textdagger}} & \textcolor[rgb]{ .502,  .502,  .502}{\ding{51}} & \textcolor[rgb]{ .502,  .502,  .502}{} & \textcolor[rgb]{ .502,  .502,  .502}{\ding{51}} & \textcolor[rgb]{ .502,  .502,  .502}{0.118} & \textcolor[rgb]{ .502,  .502,  .502}{0.717} & \textcolor[rgb]{ .502,  .502,  .502}{0.213} & \textcolor[rgb]{ .502,  .502,  .502}{0.053} & \textcolor[rgb]{ .502,  .502,  .502}{} & \textcolor[rgb]{ .502,  .502,  .502}{0.061} & \textcolor[rgb]{ .502,  .502,  .502}{0.221} & \textcolor[rgb]{ .502,  .502,  .502}{0.095} & \textcolor[rgb]{ .502,  .502,  .502}{0.047} \\
    \textcolor[rgb]{ .502,  .502,  .502}{DEMO\textsuperscript{\textdagger}} & \textcolor[rgb]{ .502,  .502,  .502}{\ding{51}} & \textcolor[rgb]{ .502,  .502,  .502}{\ding{51}} & \textcolor[rgb]{ .502,  .502,  .502}{\ding{51}} & \textcolor[rgb]{ .502,  .502,  .502}{0.055} & \textcolor[rgb]{ .502,  .502,  .502}{0.413} & \textcolor[rgb]{ .502,  .502,  .502}{0.171} & \textcolor[rgb]{ .502,  .502,  .502}{0.035} & \textcolor[rgb]{ .502,  .502,  .502}{} & \textcolor[rgb]{ .502,  .502,  .502}{0.039} & \textcolor[rgb]{ .502,  .502,  .502}{0.145} & \textcolor[rgb]{ .502,  .502,  .502}{0.069} & \textcolor[rgb]{ .502,  .502,  .502}{0.037} \\
    \bottomrule
    \end{tabular}%
    \begin{tablenotes}
      \item \textsuperscript{\textdagger} denotes variants evaluated without scale refinement.
    \end{tablenotes}
    \end{threeparttable}
    }
  \label{table:ablation_factor}%
\end{table*}%

Table~\ref{table:ablation_factor} compares the individual and combined contributions of proximity and IMU factors on Stereo-HKU~\citep{Chen2023RAL_ESVIO} and DAVIS240C~\citep{Mueggler2017IJRR_DAVIS240C}.
In addition to MPE, we report 20-m relative translation and rotation errors (RTE and RRE) and scale drift.
For each starting pose, the endpoint is the first pose at which the ground-truth trajectory distance exceeds 20~m.
RTE (\%) and RRE (deg/m) are the mean relative translation and rotation errors over valid segments, normalized by the nominal segment length.
Scale drift is the root mean square log-ratio of each segment's estimate-to-ground-truth scale to that of the first segment valid across all variants and trials.

DEMO\_B includes only the sparse event factor and serves as the baseline.
DEMO\_P reduces the mean MPE across the two datasets by 28.0\% relative to DEMO\_B, and DEMO\_I reduces it by 75.4\%.
With both factors enabled, DEMO achieves an 85.5\% reduction.
Averaged over the two datasets, RTE decreases from 1.418\% to 0.273\%, while RRE decreases from 0.678 to 0.120~deg/m between DEMO\_B and DEMO.
The corresponding mean scale drift follows the same overall trend.
Each factor-enabled variant reduces scale drift relative to DEMO\_B, with DEMO achieving a 92.8\% reduction from 0.506 to 0.036.
These results indicate that both factors contribute to scale consistency, with the largest reduction associated with adding the IMU factor.
The dagger-marked variants, evaluated without scale refinement, achieve MPE and RTE values comparable to their scale-refined counterparts.
Their RRE and scale drift are identical to those of the corresponding scale-refined variants because global scaling does not affect relative rotations and cancels in the local-to-reference scale ratios.

These results highlight that our proposed learning-optimization backend architecture enables flexible factor configuration, allowing the integration of multiple optimization constraints to enhance performance, while fully leveraging the generalization capability of the end-to-end trained frontend without requiring retaining or fine-tuning.

\subsubsection{Impact of Marginalization Strategy:}

\begin{figure}[t]
    \centering
    \includegraphics[width=\columnwidth]{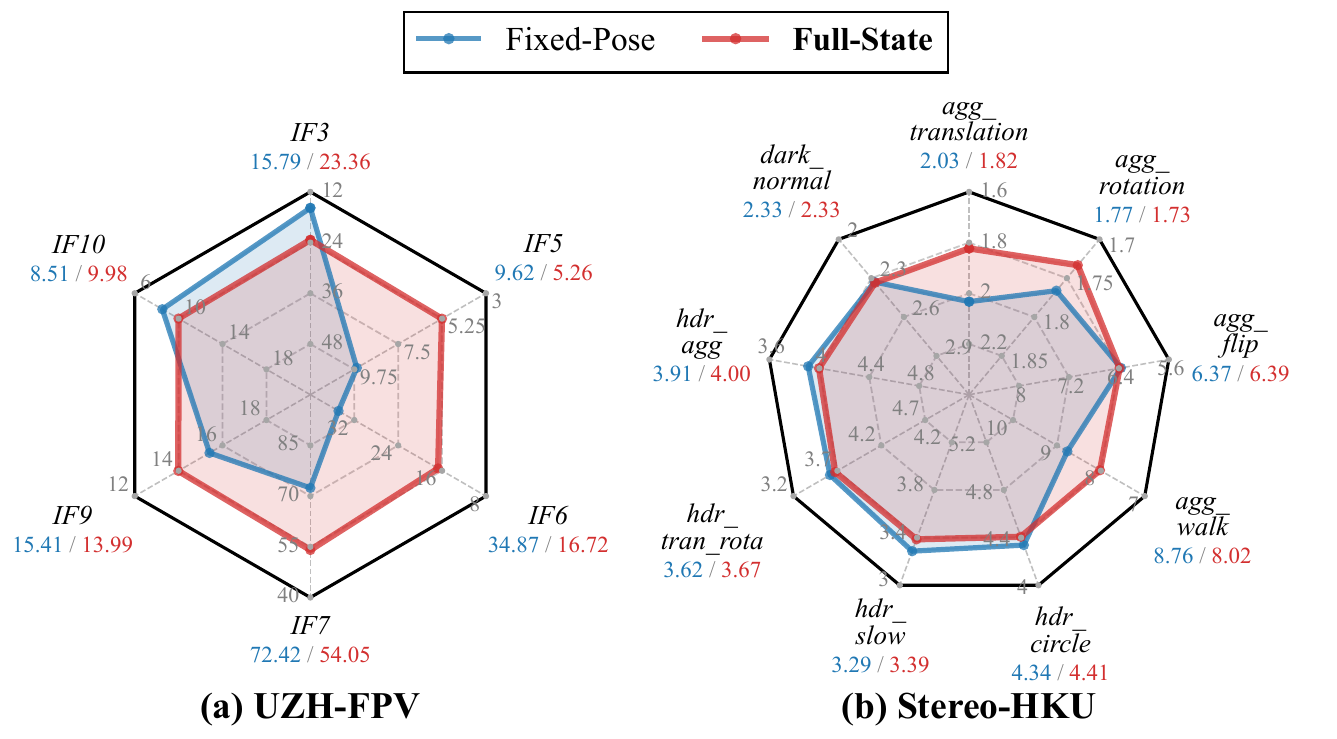}
    \caption{
    Effect of the marginalization strategy on sequence-wise translational ATE (cm) on UZH-FPV and Stereo-HKU.
    Each sequence has its own radial range, with lower ATE mapped farther from the center.
    }
    \label{fig:marginalization}
\end{figure}

The fixed-pose and full-state marginalization strategies correspond to the optimization problems defined in Eqs.~(\ref{eq:fixed_pose_marginalization}) and~(\ref{eq:imu_marginalization}), respectively.
Fig.~\ref{fig:marginalization} compares these two strategies using sequence-wise translational ATE (cm) on UZH-FPV and Stereo-HKU.
Fixed-pose marginalization holds the departing pose at its optimized estimate and eliminates only its velocity and bias, whereas full-state marginalization eliminates the complete departing state, allowing its pose increment to contribute to the prior at the new boundary.

On UZH-FPV, full-state marginalization yields lower ATE on four of the six sequences and reduces the mean across sequences from 26.10 to 20.56~cm, with the largest reductions on \textit{indoor\_forward\_6} and \textit{indoor\_forward\_7} at 18.15 and 18.37~cm, respectively.
On Stereo-HKU, ATE remains similar between the strategies on seven sequences, while full-state marginalization markedly reduces it on \textit{agg\_translation} and \textit{agg\_walk} by 10.3\% and 8.5\%, respectively.
These results support retaining the departing pose as a variable when constructing the IMU boundary prior.
In our implementation, we form this prior through a separate IMU-only marginalization, so the visual factors remain in the patch-graph optimization and are not included in the boundary-prior elimination.

\subsubsection{Impact of Proximity Association Threshold:}

To evaluate the sensitivity of proximity association to its threshold, we vary the threshold from 8 to 96 feature pixels on DAVIS240C and UZH-FPV.
We report the mean ATE, the mean number of frame-pair observations upon proximity activation, and an offline proxy false association rate.
The mean pair count is computed by dividing the total number of admitted frame-pair observations by the number of distinct input frames at which proximity adds at least one frame pair, pooling both counts across sequences.

\begin{figure}[t]
    \centering
    \includegraphics[width=\columnwidth]{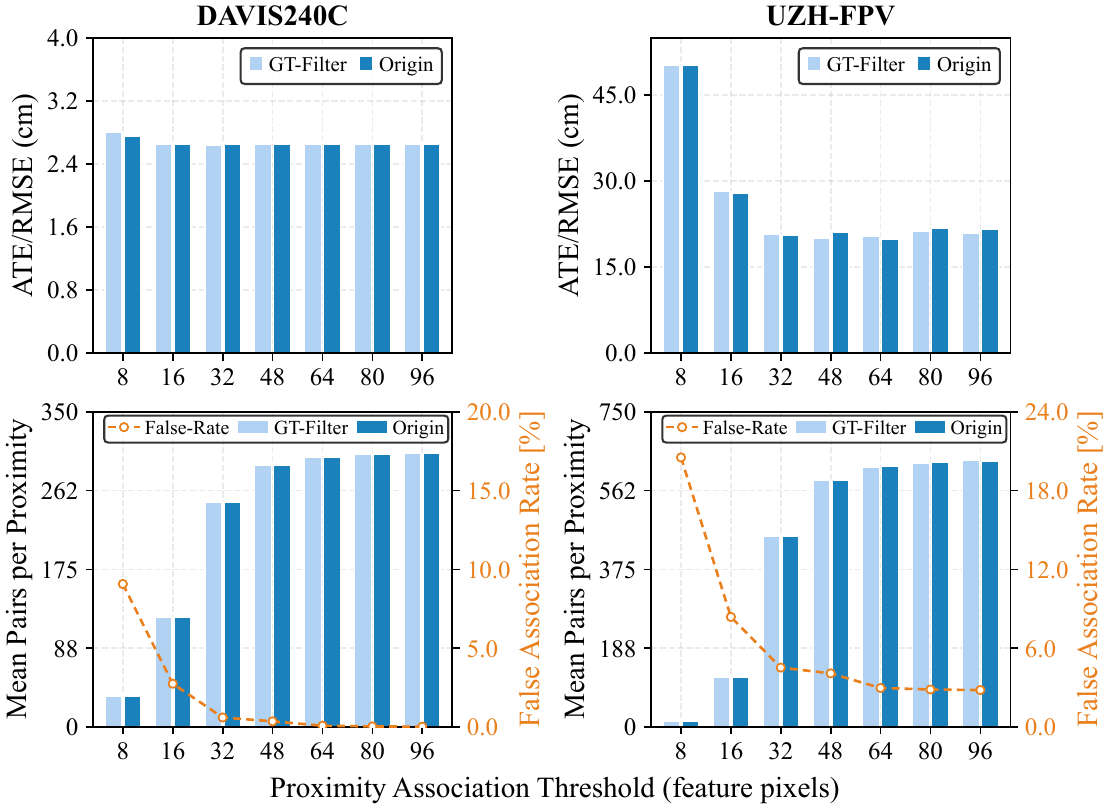}
    \caption{
    Effect of the proximity association threshold.
    Top: mean ATE/RMSE (cm) across sequences.
    Bottom: mean pair count and the proxy false association rate.
    Origin denotes the full DEMO system, while GT-filter additionally rejects candidate associations using a lookup constructed from ground-truth poses and estimated patch depths.
    }
    \label{fig:proximity_threshold}
    \vspace{-0.3cm}
\end{figure}

As shown in Fig.~\ref{fig:proximity_threshold}, DAVIS240C exhibits limited sensitivity to the threshold, with the mean ATE remaining between 2.6 and 2.75~cm for Origin.
UZH-FPV is more sensitive to restrictive association settings: increasing the threshold from 8 to 48 reduces the mean ATE from 50.28 to 21.14~cm, accompanied by an increase in the mean pair count from 14.0 to 588.1.
Further increasing the threshold from 48 to 96 produces smaller gains in association count, while the mean ATE remains within 19.95--21.80~cm.
Increasing the threshold from 64 to 96 raises the mean pair count by only 1.4\% on DAVIS240C and 2.2\% on UZH-FPV.
These results support the threshold setting of 64 feature pixels, which lies within the stable accuracy range and is close to saturation in the number of admitted associations.

To examine association consistency, we recompute the flow score of each admitted pair offline using ground-truth camera poses and the estimated patch depths recorded when the association is established.
An observation is labeled false if its recomputed score violates the same geometric acceptance criterion, and the rate is computed over evaluable observations.
Since ground-truth depths are unavailable, this rate serves as a threshold-dependent geometric proxy.
The proxy false association rate decreases overall as the threshold increases, reaching 0.09\% on DAVIS240C and 2.98\% on UZH-FPV at the threshold of 64.
This trend is interpreted together with the progressively relaxed acceptance criterion as the threshold increases.

We additionally evaluate GT-filter, which reruns the system using a fixed lookup of pseudo flow magnitudes computed offline from ground-truth camera poses and patch depths triangulated from network-predicted correspondences recorded in a reference run.
Candidate frame pairs are rejected when their lookup values are greater than or equal to the association threshold.
GT-filter yields mean ATE values close to those of Origin across the tested thresholds.
The comparable accuracy suggests that DEMO is tolerant of the geometric inconsistencies identified by this proxy evaluation.

\subsection{Runtime Analysis}

Runtime performance is analyzed from three complementary perspectives: (1) variant-wise comparison among DEMO configurations to examine the overhead of different design choices, (2) inter-method module-wise comparison with DEVO~\citep{Klenk20243DV_DEVO} and RAMP-VO~\citep{Pellerito2024IROS_RAMPVO} to identify the main sources of computational cost, and (3) sequence-level resource utilization to characterize per-input processing time, GPU memory, and frame-pair growth.
All experiments are conducted on a workstation with an Intel Xeon Gold 6226R CPU and NVIDIA RTX-3090 GPU. 
The variant-wise and module-wise comparisons are averaged over three trials across five datasets~\citep{Mueggler2017IJRR_DAVIS240C,Klenk2021IROS_TUM-VIE,Gao2022RAL_VECtor,Chen2023RAL_ESVIO,Delmerico2019ICRA_UZH-FPV} at varying resolutions.

\subsubsection{Variant-Wise Performance:}

\begin{figure}[t]
    \centering
    \includegraphics[width=\columnwidth]{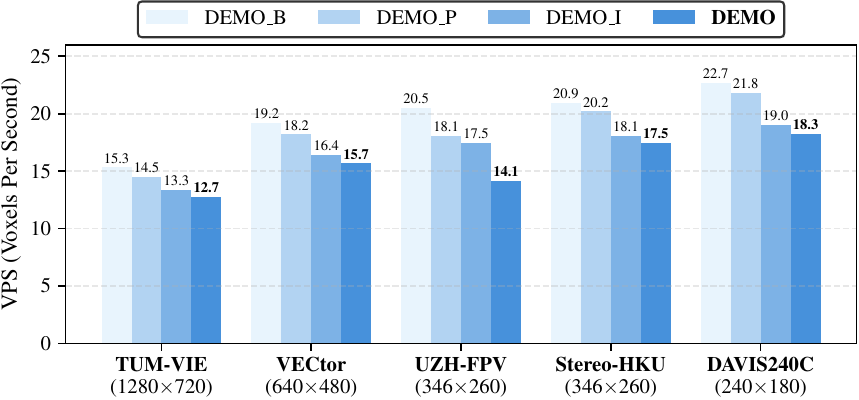}
    \caption{
    Runtime performance of different system variants evaluated on multiple datasets with varying input resolutions. 
    Refer to Table~\ref{table:ablation_factor} for detailed configurations of each variant.
    }
    \label{fig:runtime}
\end{figure}

Fig.~\ref{fig:runtime} presents the runtime performance of different DEMO variants.
Across all resolutions, most variants exceed 15 voxels per second (VPS).
The incremental overhead from incorporating inertial constraints and proximity factors remains limited, demonstrating the scalability and efficiency of the proposed framework.
As resolution increases, a slight decrease in speed is observed across all variants, primarily due to the growing computational cost of extracting high-resolution event features. 
Even at 1280$\times$720, the proposed DEMO system still runs at 12.7 VPS.
The UZH-FPV dataset remains an exception: DEMO runs at 14.1 VPS, below DEMO\_I (17.5 VPS) and DEMO on Stereo-HKU (17.5 VPS), although UZH-FPV and Stereo-HKU share the same input resolution (346$\times$260).
This discrepancy is primarily attributable to denser keyframe scheduling under aggressive motion: UZH-FPV uses a keyframe threshold of 5 feature pixels, compared with 15 feature pixels for the other datasets.
The DEMO-specific module-wise breakdown further illustrates this effect.

\subsubsection{Module-Wise Decomposition:}

\begin{figure}[t]
    \centering
    \includegraphics[width=\columnwidth]{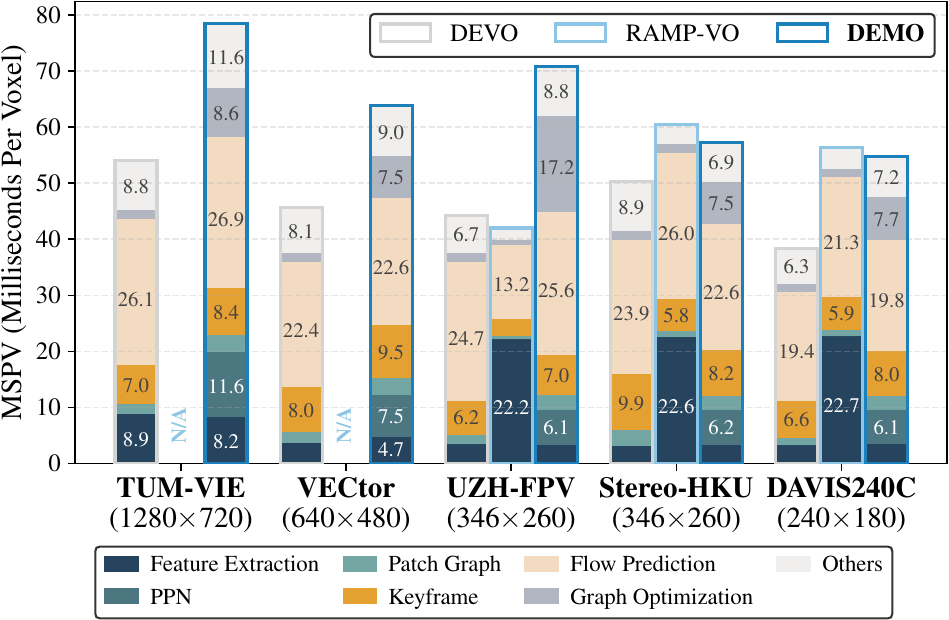}
    \caption{
    Module-based runtime performance of DEVO, RAMP-VO, and DEMO on multiple datasets with varying input resolutions. 
    Values under 4 milliseconds per voxel are not annotated on the bars.
    ``N/A'' indicates that results are not applicable.
    }
    \label{fig:runtime_module}
\end{figure}

Fig.~\ref{fig:runtime_module} illustrates the per-module runtime in milliseconds per voxel (MSPV) of DEMO compared with DEVO and RAMP-VO.
Major computational modules are grouped by function, while the ``Others'' module captures all remaining operations, including bidirectional GPU--CPU data transfers and miscellaneous tasks.
For TUM-VIE and VECtor, RAMP-VO is not evaluated because its event-frame fusion assumes spatially aligned inputs, whereas TUM-VIE and VECtor provide event and image streams from different camera viewpoints.

The comparison shows that DEVO and DEMO exhibit similar runtime profiles in their GPU-based frontends: optical flow prediction is the dominant component, averaging 23.5 MSPV across datasets, while patch graph construction and keyframe determination together cost 9.4 MSPV in DEVO and 11.0 MSPV in DEMO.
RAMP-VO exhibits a different profile, with a larger feature extraction cost associated with its event-frame fusion.
At 1280$\times$720, high-resolution event feature extraction costs 8.9 MSPV in DEVO and 8.2 MSPV in DEMO, compared with averages of 3.4 and 3.7 MSPV, respectively, at the other resolutions.
This accounts for the resolution-dependent slowdown observed in variant-wise analysis.
The proposed PPN requires 7.5 MSPV on average.
The main additional computation in DEMO comes from graph optimization, which incorporates inertial and proximity constraints absent from DEVO and RAMP-VO.
This module costs 9.7 MSPV on average across all five datasets, but only 7.8 MSPV when UZH-FPV is excluded. Its cost on UZH-FPV is 17.2 MSPV.
This is attributed to the tighter keyframe threshold, which triggers more frequent keyframe updates and accumulates a larger historical buffer.
During camera-proximity association, more historical keyframes are retrieved and incorporated as constraints into the factor graph, substantially increasing the optimization workload.
This explains the speed drop observed in the variant-wise analysis and shows that DEMO's additional runtime mainly stems from scene-dependent multi-factor optimization.
Nonetheless, these results demonstrate that DEMO preserves practical runtime in most scenarios while allocating additional computation in aggressive-motion cases to maintain high accuracy.

Overall, DEMO achieves practical performance across a range of resolutions, offering a scalable solution adaptable to various backend configurations and providing a solid foundation for further optimization.

\subsubsection{Sequence-Level Resource Utilization:}

\begin{figure}[t]
    \centering
    \includegraphics[width=\columnwidth]{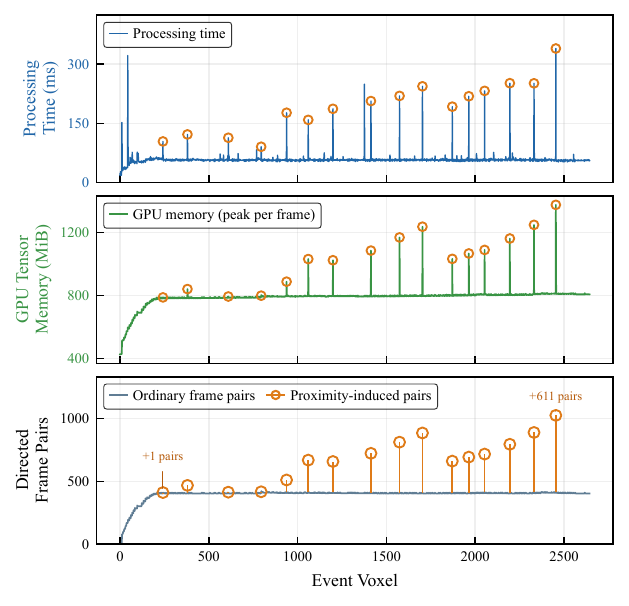}
    \caption{
    Sequence-level resource utilization in a representative run on the \textit{dark\_normal} sequence.
    Orange markers indicate proximity-triggered updates, and the bottom panel shows the corresponding proximity-induced pairs.
    }
    \label{fig:runtime_memory}
\end{figure}

We record the per-input processing time, peak GPU tensor memory, and directed frame-pair counts over the 2645 event voxels in the \textit{dark\_normal} sequence from Stereo-HKU.
The frame-pair statistics distinguish ordinary directed frame pairs from additional pairs induced by proximity.

The first two processing-time spikes correspond to visual-odometry and IMU initialization.
Before the first proximity-triggered update, the 42 ordinary updates from event voxels 200 to 241 have a mean processing time of 60.6~ms and a mean per-frame peak GPU tensor memory of 781.8~MiB.
Over the full sequence, the mean and 95\textsuperscript{th}-percentile processing times are 57.8~ms and 60.6~ms, respectively, while the maximum reaches 339.9~ms.
The largest update adds 611 pairs and coincides with the maximum processing time of 339.9~ms and a peak GPU tensor memory of 1375.2~MiB.
Overall, ordinary patch-graph updates maintain stable processing time and GPU memory, whereas proximity-triggered updates introduce additional factors and coincide with higher per-update resource peaks, with larger pair additions associated with more pronounced peaks.
The additional optimization workload can cause transient increases in processing time and GPU memory, suggesting scope for further backend optimization.

\section{Conclusion}
\label{sec:conclusion}
In this paper, we propose DEMO, a unified framework for EIO that combines a learning-based frontend with a flexible multi-factor optimization backend. 
By introducing a novel PPN with shared backbone encoding and the CasNMS sampling strategy, our system achieved robust and efficient event data association. 
The proposed sparse learning-optimization backend further decouples the frontend through a DBA layer and models the system state estimation as a factor graph optimization problem, allowing seamless integration of additional constraints such as inertial and proximity factors.
Extensive experiments on diverse real-world benchmarks showed that DEMO achieves state-of-the-art accuracy, 
while demonstrating robust generalization across diverse scenarios without retraining and flexible adaptation to different backend configurations.
We believe that DEMO offers a promising foundation for building future event-based SLAM systems that are scalable, adaptable, and capable of integrating diverse sensing modalities, while fully leveraging the power of deep learning.

\begin{acks}
    The authors are grateful to Prof. Guillermo Gallego for his valuable discussions and constructive feedback on this work.
\end{acks}

\begin{funding}
    This work was supported by the General Research Fund under Grant 17204222 and 17217726.
\end{funding}

\begin{dci}
    The authors declared no potential conflicts of interest with respect to the research, authorship, and/or publication of this article.
\end{dci}

\normalem
\bibliographystyle{SageH}
\bibliography{references.bib}

\begin{thebibliography}{65}
\providecommand{\natexlab}[1]{#1}
\providecommand{\url}[1]{\texttt{#1}}
\providecommand{\urlprefix}{URL }
\expandafter\ifx\csname urlstyle\endcsname\relax
  \providecommand{\doi}[1]{DOI:\discretionary{}{}{}#1}\else
  \providecommand{\doi}{DOI:\discretionary{}{}{}\begingroup
  \urlstyle{rm}\Url}\fi

\bibitem[{Alzugaray and Chli(2019)}]{Alzugaray20193DV_HASTE-VIO}
Alzugaray I and Chli M (2019) Asynchronous multi-hypothesis tracking of
  features with event cameras.
\newblock In: \emph{International {{Conference}} on {{3D Vision}} ({{3DV}})}.
  pp. 269--278.

\bibitem[{Bryner et~al.(2019)Bryner, Gallego, Rebecq and
  Scaramuzza}]{Bryner2019ICRA}
Bryner S, Gallego G, Rebecq H and Scaramuzza D (2019) Event-based, direct
  camera tracking from a photometric 3d map using nonlinear optimization.
\newblock In: \emph{International {{Conference}} on {{Robotics}} and
  {{Automation}} ({{ICRA}})}. pp. 325--331.

\bibitem[{Burkhardt et~al.(2025)Burkhardt, Schaefer and
  Leutenegger}]{Burkhardt2025arXiv_SuperEvent}
Burkhardt Y, Schaefer S and Leutenegger S (2025) Superevent: Cross-modal
  learning of event-based keypoint detection.

\bibitem[{Campos et~al.(2021)Campos, Elvira, Rodriguez, M.~Montiel and
  D.~Tardos}]{Campos2021TRO_ORB-SLAM3}
Campos C, Elvira R, Rodriguez JJG, M~Montiel JM and D~Tardos J (2021)
  Orb-slam3: An accurate open-source library for visual, visual--inertial, and
  multimap slam.
\newblock \emph{IEEE Transactions on Robotics} 37(6): 1874--1890.

\bibitem[{Chamorro et~al.(2022)Chamorro, Sol{\`a} and
  {Andrade-Cetto}}]{Chamorro2022RAL}
Chamorro W, Sol{\`a} J and {Andrade-Cetto} J (2022) Event-based line slam in
  real-time.
\newblock \emph{IEEE Robotics and Automation Letters} 7(3): 8146--8153.

\bibitem[{Chamorro et~al.(2023)Chamorro, Sol{\`a} and
  {Andrade-Cetto}}]{Chamorro2023CVPRW}
Chamorro W, Sol{\`a} J and {Andrade-Cetto} J (2023) Event-imu fusion strategies
  for faster-than-imu estimation throughput.
\newblock In: \emph{{{IEEE}}/{{CVF Conference}} on {{Computer Vision}} and
  {{Pattern Recognition Workshops}} ({{CVPRW}})}. pp. 3976--3983.

\bibitem[{Chen et~al.(2023)Chen, Guan and Lu}]{Chen2023RAL_ESVIO}
Chen P, Guan W and Lu P (2023) Esvio: Event-based stereo visual inertial
  odometry.
\newblock \emph{IEEE Robotics and Automation Letters} 8(6): 3661--3668.

\bibitem[{Chen et~al.(2025)Chen, Lin, Guan and Lu}]{Chen2025arXiv_SuperEIO}
Chen P, Lin F, Guan W and Lu P (2025) Supereio: Self-supervised event feature
  learning for event inertial odometry.

\bibitem[{Choi et~al.(2025)Choi, Lee and Gook~Park}]{Choi2025RAL}
Choi B, Lee H and Gook~Park C (2025) Event-frame-inertial odometry using point
  and line features based on coarse-to-fine motion compensation.
\newblock \emph{IEEE Robotics and Automation Letters} 10(3): 2622--2629.

\bibitem[{Dai et~al.(2022)Dai, Gentil and {Vidal-Calleja}}]{Dai2022IROS}
Dai B, Gentil CL and {Vidal-Calleja} T (2022) A tightly-coupled event-inertial
  odometry using exponential decay and linear preintegrated measurements.
\newblock In: \emph{{{IEEE}}/{{RSJ International Conference}} on {{Intelligent
  Robots}} and {{Systems}} ({{IROS}})}. pp. 9475--9482.

\bibitem[{Dellaert and Contributors(2022)}]{Georgia2022_GTSAM}
Dellaert F and Contributors G (2022) borglab/gtsam.
\newblock \url{https://github.com/borglab/gtsam}.

\bibitem[{Dellaert and Kaess(2017)}]{Dellaert2017FNTR_FactorGraph}
Dellaert F and Kaess M (2017) Factor graphs for robot perception.
\newblock \emph{Foundations and Trends in Robotics} 6(1-2): 1--139.

\bibitem[{Delmerico et~al.(2019)Delmerico, Cieslewski, Rebecq, Faessler and
  Scaramuzza}]{Delmerico2019ICRA_UZH-FPV}
Delmerico J, Cieslewski T, Rebecq H, Faessler M and Scaramuzza D (2019) Are we
  ready for autonomous drone racing? the uzh-fpv drone racing dataset.
\newblock In: \emph{International {{Conference}} on {{Robotics}} and
  {{Automation}} ({{ICRA}})}. pp. 6713--6719.

\bibitem[{DeTone et~al.(2018)DeTone, Malisiewicz and
  Rabinovich}]{DeTone2018CVPRW_SuperPoint}
DeTone D, Malisiewicz T and Rabinovich A (2018) Superpoint: Self-supervised
  interest point detection and description.
\newblock In: \emph{{{IEEE}}/{{CVF Conference}} on {{Computer Vision}} and
  {{Pattern Recognition Workshops}} ({{CVPRW}})}. pp. 337--349.

\bibitem[{Engel et~al.(2018)Engel, Koltun and Cremers}]{Engel2018TPAMI_DSO}
Engel J, Koltun V and Cremers D (2018) Direct sparse odometry.
\newblock \emph{IEEE Transactions on Pattern Analysis and Machine Intelligence}
  40(3): 611--625.

\bibitem[{Forster et~al.(2017)Forster, Zhang, Gassner, Werlberger and
  Scaramuzza}]{Forster2017TRO_SVO}
Forster C, Zhang Z, Gassner M, Werlberger M and Scaramuzza D (2017) Svo:
  Semidirect visual odometry for monocular and multicamera systems.
\newblock \emph{IEEE Transactions on Robotics} 33(2): 249--265.

\bibitem[{Gallego et~al.(2022)Gallego, Delbruck, Orchard, Bartolozzi, Taba,
  Censi, Leutenegger, Davison, Conradt, Daniilidis and
  Scaramuzza}]{Gallego2022TPAMI_EventCamera}
Gallego G, Delbruck T, Orchard G, Bartolozzi C, Taba B, Censi A, Leutenegger S,
  Davison AJ, Conradt J, Daniilidis K and Scaramuzza D (2022) Event-based
  vision: A survey.
\newblock \emph{IEEE Transactions on Pattern Analysis and Machine Intelligence}
  44(1): 154--180.

\bibitem[{Gallego et~al.(2018)Gallego, Lund, Mueggler, Rebecq, Delbruck and
  Scaramuzza}]{Gallego2018TPAMI}
Gallego G, Lund JE, Mueggler E, Rebecq H, Delbruck T and Scaramuzza D (2018)
  Event-based, 6-dof camera tracking from photometric depth maps.
\newblock \emph{IEEE Transactions on Pattern Analysis and Machine Intelligence}
  40(10): 2402--2412.

\bibitem[{Gao et~al.(2022)Gao, Liang, Yang, Wu, Wang, Chen and
  Kneip}]{Gao2022RAL_VECtor}
Gao L, Liang Y, Yang J, Wu S, Wang C, Chen J and Kneip L (2022) Vector: A
  versatile event-centric benchmark for multi-sensor slam.
\newblock \emph{IEEE Robotics and Automation Letters} 7(3): 8217--8224.

\bibitem[{Grupp(2017)}]{Grupp2017EVO}
Grupp M (2017) evo: Python package for the evaluation of odometry and slam.
\newblock \url{https://github.com/MichaelGrupp/evo}.

\bibitem[{Guan et~al.(2024{\natexlab{a}})Guan, Chen, Xie and
  Lu}]{Guan2024TASE_PL-EVIO}
Guan W, Chen P, Xie Y and Lu P (2024{\natexlab{a}}) Pl-evio: Robust monocular
  event-based visual inertial odometry with point and line features.
\newblock \emph{IEEE Transactions on Automation Science and Engineering} 21(4):
  6277--6293.

\bibitem[{Guan et~al.(2024{\natexlab{b}})Guan, Chen, Zhao, Wang and
  Lu}]{Guan2024AIS_EVI-SAM}
Guan W, Chen P, Zhao H, Wang Y and Lu P (2024{\natexlab{b}}) Evi-sam: Robust,
  real-time, tightly-coupled event--visual--inertial state estimation and 3d
  dense mapping.
\newblock \emph{Advanced Intelligent Systems} 6(12): 2400243.

\bibitem[{Guan et~al.(2025)Guan, Lin, Chen and Lu}]{Guan2025ICCVW_DEIO}
Guan W, Lin F, Chen P and Lu P (2025) Deio: Deep event inertial odometry.
\newblock In: \emph{ICCVW}. pp. 4665--4674.

\bibitem[{Guan and Lu(2022)}]{Guan2022IROS_EVIO}
Guan W and Lu P (2022) Monocular event visual inertial odometry based on
  event-corner using sliding windows graph-based optimization.
\newblock In: \emph{{{IEEE}}/{{RSJ International Conference}} on {{Intelligent
  Robots}} and {{Systems}} ({{IROS}})}. pp. 2438--2445.

\bibitem[{Guo and Gallego(2024)}]{Guo2024TRO_CMax-SLAM}
Guo S and Gallego G (2024) Cmax-slam: Event-based rotational-motion bundle
  adjustment and slam system using contrast maximization.
\newblock \emph{IEEE Transactions on Robotics} 40: 2442--2461.

\bibitem[{He et~al.(2016)He, Zhang, Ren and Sun}]{He2016CVPR_ResNet}
He K, Zhang X, Ren S and Sun J (2016) Deep residual learning for image
  recognition.
\newblock In: \emph{{{IEEE Conference}} on {{Computer Vision}} and {{Pattern
  Recognition}} ({{CVPR}})}. pp. 770--778.

\bibitem[{{Hidalgo-Carri{\'o}} et~al.(2022){Hidalgo-Carri{\'o}}, Gallego and
  Scaramuzza}]{Hidalgo-Carrio2022CVPR_EDS}
{Hidalgo-Carri{\'o}} J, Gallego G and Scaramuzza D (2022) Event-aided direct
  sparse odometry.
\newblock In: \emph{{{IEEE}}/{{CVF Conference}} on {{Computer Vision}} and
  {{Pattern Recognition}} ({{CVPR}})}. pp. 5771--5780.

\bibitem[{Jung et~al.(2022)Jung, Choe and Park}]{Jung2022TRO_EnVIO}
Jung JH, Choe Y and Park CG (2022) Photometric visual-inertial navigation with
  uncertainty-aware ensembles.
\newblock \emph{IEEE Transactions on Robotics} 38(4): 2039--2052.

\bibitem[{Jung and Gook~Park(2020)}]{Jung2020ICRA}
Jung JH and Gook~Park C (2020) Constrained filtering-based fusion of images,
  events, and inertial measurements for pose estimation.
\newblock In: \emph{{{IEEE International Conference}} on {{Robotics}} and
  {{Automation}} ({{ICRA}})}. pp. 644--650.

\bibitem[{Klenk et~al.(2021)Klenk, Chui, Demmel and
  Cremers}]{Klenk2021IROS_TUM-VIE}
Klenk S, Chui J, Demmel N and Cremers D (2021) Tum-vie: The tum stereo
  visual-inertial event dataset.
\newblock In: \emph{{{IEEE}}/{{RSJ International Conference}} on {{Intelligent
  Robots}} and {{Systems}} ({{IROS}})}. pp. 8601--8608.

\bibitem[{Klenk et~al.(2024)Klenk, Motzet, Koestler and
  Cremers}]{Klenk20243DV_DEVO}
Klenk S, Motzet M, Koestler L and Cremers D (2024) Deep event visual odometry.
\newblock In: \emph{International {{Conference}} on {{3D Vision}} ({{3DV}})}.
  pp. 739--749.

\bibitem[{Lee et~al.(2024)Lee, Jung, Kim and Park}]{Lee2024RAL}
Lee MS, Jung JH, Kim YJ and Park CG (2024) Event-and frame-based
  visual-inertial odometry with adaptive filtering based on 8-dof warping
  uncertainty.
\newblock \emph{IEEE Robotics and Automation Letters} 9(2): 1003--1010.

\bibitem[{Lipson et~al.(2024)Lipson, Teed and Deng}]{Lipson2024ECCV_DPVS}
Lipson L, Teed Z and Deng J (2024) Deep patch visual slam.
\newblock In: \emph{European {{Conference}} on {{Computer Vision}} ({{ECCV}})},
  volume 15060. pp. 424--440.

\bibitem[{Loshchilov and Hutter(2019)}]{Loshchilov2019ICLR_AdamW}
Loshchilov I and Hutter F (2019) Decoupled weight decay regularization.
\newblock In: \emph{International {{Conference}} on {{Learning
  Representations}} ({{ICLR}})}. pp. 1--11.

\bibitem[{Mahlknecht et~al.(2022)Mahlknecht, Gehrig, Nash, Rockenbauer,
  Morrell, Delaune and Scaramuzza}]{Mahlknecht2022RAL_EKLT-VIO}
Mahlknecht F, Gehrig D, Nash J, Rockenbauer FM, Morrell B, Delaune J and
  Scaramuzza D (2022) Exploring event camera-based odometry for planetary
  robots.
\newblock \emph{IEEE Robotics and Automation Letters} 7(4): 8651--8658.

\bibitem[{Mueggler et~al.(2018)Mueggler, Gallego, Rebecq and
  Scaramuzza}]{Mueggler2018TRO_Continuous-Time}
Mueggler E, Gallego G, Rebecq H and Scaramuzza D (2018) Continuous-time
  visual-inertial odometry for event cameras.
\newblock \emph{IEEE Transactions on Robotics} 34(6): 1425--1440.

\bibitem[{Mueggler et~al.(2017)Mueggler, Rebecq, Gallego, Delbruck and
  Scaramuzza}]{Mueggler2017IJRR_DAVIS240C}
Mueggler E, Rebecq H, Gallego G, Delbruck T and Scaramuzza D (2017) The
  event-camera dataset and simulator: Event-based data for pose estimation,
  visual odometry, and slam.
\newblock \emph{The International Journal of Robotics Research} 36(2):
  142--149.

\bibitem[{{Mur-Artal} et~al.(2015){Mur-Artal}, Montiel and
  Tardos}]{Mur-Artal2015TRO_ORB-SLAM}
{Mur-Artal} R, Montiel JMM and Tardos JD (2015) Orb-slam: A versatile and
  accurate monocular slam system.
\newblock \emph{IEEE Transactions on Robotics} 31(5): 1147--1163.

\bibitem[{Niu et~al.(2025)Niu, Zhong, Lu, Shen, Gallego and
  Zhou}]{Niu2025TRO_ESVO2}
Niu J, Zhong S, Lu X, Shen S, Gallego G and Zhou Y (2025) Esvo2: Direct
  visual-inertial odometry with stereo event cameras.
\newblock \emph{IEEE Transactions on Robotics} 41: 2164--2183.

\bibitem[{Niu et~al.(2024)Niu, Zhong and Zhou}]{Niu2024ICRA_ESVIOAA}
Niu J, Zhong S and Zhou Y (2024) Imu-aided event-based stereo visual odometry.
\newblock In: \emph{{{IEEE International Conference}} on {{Robotics}} and
  {{Automation}} ({{ICRA}})}. pp. 11977--11983.

\bibitem[{Paszke et~al.(2019)Paszke, Gross, Massa, Lerer, Bradbury, Chanan,
  Killeen, Lin, Gimelshein, Antiga, Desmaison, K{\"o}pf, Yang, DeVito, Raison,
  Tejani, Chilamkurthy, Steiner, Fang, Bai and
  Chintala}]{Paszke2019NeurIPS_PyTorch}
Paszke A, Gross S, Massa F, Lerer A, Bradbury J, Chanan G, Killeen T, Lin Z,
  Gimelshein N, Antiga L, Desmaison A, K{\"o}pf A, Yang E, DeVito Z, Raison M,
  Tejani A, Chilamkurthy S, Steiner B, Fang L, Bai J and Chintala S (2019)
  Pytorch: An imperative style, high-performance deep learning library.
\newblock In: \emph{Advances in Neural Information Processing Systems
  (NeurIPS)}. pp. 8024--8035.

\bibitem[{Pellerito et~al.(2024)Pellerito, Cannici, Gehrig, Belhadj,
  {Dubois-Matra}, Casasco and Scaramuzza}]{Pellerito2024IROS_RAMPVO}
Pellerito R, Cannici M, Gehrig D, Belhadj J, {Dubois-Matra} O, Casasco M and
  Scaramuzza D (2024) Deep visual odometry with events and frames.
\newblock In: \emph{{{IEEE}}/{{RSJ International Conference}} on {{Intelligent
  Robots}} and {{Systems}} ({{IROS}})}. pp. 8966--8973.

\bibitem[{Posch et~al.(2014)Posch, {Serrano-Gotarredona}, {Linares-Barranco}
  and Delbruck}]{Posch2014IEEE_EventCamera}
Posch C, {Serrano-Gotarredona} T, {Linares-Barranco} B and Delbruck T (2014)
  Retinomorphic event-based vision sensors: Bioinspired cameras with spiking
  output.
\newblock \emph{Proceedings of the IEEE} 102(10): 1470--1484.

\bibitem[{Qin et~al.(2018)Qin, Li and Shen}]{Qin2018TRO_VINSMono}
Qin T, Li P and Shen S (2018) Vins-mono: A robust and versatile monocular
  visual-inertial state estimator.
\newblock \emph{IEEE Transactions on Robotics} 34(4): 1004--1020.

\bibitem[{Qin et~al.(2019)Qin, Pan, Cao and Shen}]{Qin2019arXiv_VINSFusionL}
Qin T, Pan J, Cao S and Shen S (2019) A general optimization-based framework
  for local odometry estimation with multiple sensors.

\bibitem[{Rebecq et~al.(2018{\natexlab{a}})Rebecq, Gallego, Mueggler and
  Scaramuzza}]{Rebecq2018IJCV_EMVS}
Rebecq H, Gallego G, Mueggler E and Scaramuzza D (2018{\natexlab{a}}) Emvs:
  Event-based multi-view stereo---3d reconstruction with an event camera in
  real-time.
\newblock \emph{International Journal of Computer Vision} 126(12): 1394--1414.

\bibitem[{Rebecq et~al.(2018{\natexlab{b}})Rebecq, Gehrig and
  Scaramuzza}]{Rebecq2018CoRL_ESIM}
Rebecq H, Gehrig D and Scaramuzza D (2018{\natexlab{b}}) Esim: An open event
  camera simulator.
\newblock In: \emph{Conference on {{Robot Learning}} ({{CoRL}})}, volume~87.
  pp. 969--982.

\bibitem[{Rebecq et~al.(2017{\natexlab{a}})Rebecq, Horstschaefer, Gallego and
  Scaramuzza}]{Rebecq2017RAL_EVO}
Rebecq H, Horstschaefer T, Gallego G and Scaramuzza D (2017{\natexlab{a}}) Evo:
  A geometric approach to event-based 6-dof parallel tracking and mapping in
  real time.
\newblock \emph{IEEE Robotics and Automation Letters} 2(2): 593--600.

\bibitem[{Rebecq et~al.(2017{\natexlab{b}})Rebecq, Horstschaefer and
  Scaramuzza}]{Rebecq2017BMVC_EventFrame}
Rebecq H, Horstschaefer T and Scaramuzza D (2017{\natexlab{b}}) Real-time
  visual-inertial odometry for event cameras using keyframe-based nonlinear
  optimization.
\newblock In: \emph{British {{Machine Vision Conference}} ({{BMVC}})}. pp.
  1--12.

\bibitem[{Soliman et~al.(2024)Soliman, Bonardi, Sidib{\'e} and
  Bouchafa}]{Soliman2024TIV_DH-PTAM}
Soliman A, Bonardi F, Sidib{\'e} D and Bouchafa S (2024) Dh-ptam: A deep hybrid
  stereo events-frames parallel tracking and mapping system.
\newblock \emph{IEEE Transactions on Intelligent Vehicles} : 1--10.

\bibitem[{Sturm et~al.(2012)Sturm, Engelhard, Endres, Burgard and
  Cremers}]{Sturm2012IROS_RGBD}
Sturm J, Engelhard N, Endres F, Burgard W and Cremers D (2012) A benchmark for
  the evaluation of rgb-d slam systems.
\newblock In: \emph{{{IEEE}}/{{RSJ International Conference}} on {{Intelligent
  Robots}} and {{Systems}}}. pp. 573--580.

\bibitem[{Tang et~al.(2024)Tang, Lang, Ma, Huang, Li, Liu and
  Lv}]{Tang2024IROS}
Tang K, Lang X, Ma Y, Huang Y, Li L, Liu Y and Lv J (2024) Monocular
  event-inertial odometry with adaptive decay-based time surface and
  polarity-aware tracking.
\newblock In: \emph{{{IEEE}}/{{RSJ International Conference}} on {{Intelligent
  Robots}} and {{Systems}} ({{IROS}})}. pp. 12544--12551.

\bibitem[{Teed and Deng(2021)}]{Teed2021NeurIPS_DROID}
Teed Z and Deng J (2021) Droid-slam: Deep visual slam for monocular, stereo,
  and rgb-d cameras.
\newblock In: \emph{Advances in {{Neural Information Processing Systems}}
  ({{NeurIPS}})}. pp. 16558--16569.

\bibitem[{Teed et~al.(2023)Teed, Lipson and Deng}]{Teed2023NeurIPS_DPVO}
Teed Z, Lipson L and Deng J (2023) Deep patch visual odometry.
\newblock In: \emph{Advances in {{Neural Information Processing Systems}}
  ({{NeurIPS}})}. pp. 1--19.

\bibitem[{Triggs et~al.(2000)Triggs, McLauchlan, Hartley and
  Fitzgibbon}]{Triggs2000IWVA_BA}
Triggs B, McLauchlan PF, Hartley RI and Fitzgibbon AW (2000) Bundle adjustment
  -- a modern synthesis.
\newblock In: \emph{Vision Algorithms: Theory and Practice}, volume 1883. pp.
  298--372.

\bibitem[{Vidal et~al.(2018)Vidal, Rebecq, Horstschaefer and
  Scaramuzza}]{Vidal2018RAL_UltimateSLAM}
Vidal AR, Rebecq H, Horstschaefer T and Scaramuzza D (2018) Ultimate slam?
  combining events, images, and imu for robust visual slam in hdr and
  high-speed scenarios.
\newblock \emph{IEEE Robotics and Automation Letters} 3(2): 994--1001.

\bibitem[{Wang et~al.(2020)Wang, Zhu, Wang, Hu, Qiu, Wang, Hu, Kapoor and
  Scherer}]{Wang2020IROS_TartanAir}
Wang W, Zhu D, Wang X, Hu Y, Qiu Y, Wang C, Hu Y, Kapoor A and Scherer S (2020)
  Tartanair: A dataset to push the limits of visual slam.
\newblock In: \emph{{{IEEE}}/{{RSJ International Conference}} on {{Intelligent
  Robots}} and {{Systems}} ({{IROS}})}. pp. 4909--4916.

\bibitem[{Ye et~al.(2020)Ye, Mitrokhin, Fermuller, Yorke and
  Aloimonos}]{Ye2020IROS}
Ye C, Mitrokhin A, Fermuller C, Yorke JA and Aloimonos Y (2020) Unsupervised
  learning of dense optical flow, depth and egomotion with event-based sensors.
\newblock In: \emph{{{IEEE}}/{{RSJ International Conference}} on {{Intelligent
  Robots}} and {{Systems}} ({{IROS}})}. pp. 5831--5838.

\bibitem[{Zhang et~al.(2023)Zhang, Song, Huang, Xiong and
  Wang}]{Zhang2023TRO_MSOC-S-IKF}
Zhang Z, Song Y, Huang S, Xiong R and Wang Y (2023) Toward consistent and
  efficient map-based visual-inertial localization: Theory framework and filter
  design.
\newblock \emph{IEEE Transactions on Robotics} 39(4): 2892--2911.

\bibitem[{Zhou et~al.(2017)Zhou, Brown, Snavely and Lowe}]{Zhou2017CVPR}
Zhou T, Brown M, Snavely N and Lowe DG (2017) Unsupervised learning of depth
  and ego-motion from video.
\newblock In: \emph{{{IEEE Conference}} on {{Computer Vision}} and {{Pattern
  Recognition}} ({{CVPR}})}. pp. 6612--6619.

\bibitem[{Zhou et~al.(2021)Zhou, Gallego and Shen}]{Zhou2021TRO_ESVO}
Zhou Y, Gallego G and Shen S (2021) Event-based stereo visual odometry.
\newblock \emph{IEEE Transactions on Robotics} 37(5): 1433--1450.

\bibitem[{Zhou et~al.(2024)Zhou, Li, Li, Wang, Feng and
  Tan}]{Zhou2024RAL_DBA-Fusion}
Zhou Y, Li X, Li S, Wang X, Feng S and Tan Y (2024) Dba-fusion: Tightly
  integrating deep dense visual bundle adjustment with multiple sensors for
  large-scale localization and mapping.
\newblock \emph{IEEE Robotics and Automation Letters} 9(7): 6138--6145.

\bibitem[{Zhu et~al.(2017)Zhu, Atanasov and Daniilidis}]{Zhu2017CVPR_EVIO}
Zhu AZ, Atanasov N and Daniilidis K (2017) Event-based visual inertial
  odometry.
\newblock In: \emph{{{IEEE Conference}} on {{Computer Vision}} and {{Pattern
  Recognition}} ({{CVPR}})}. pp. 5816--5824.

\bibitem[{Zhu et~al.(2019)Zhu, Yuan, Chaney and Daniilidis}]{Zhu2019CVPR_Voxel}
Zhu AZ, Yuan L, Chaney K and Daniilidis K (2019) Unsupervised event-based
  learning of optical flow, depth, and egomotion.
\newblock In: \emph{{{IEEE}}/{{CVF Conference}} on {{Computer Vision}} and
  {{Pattern Recognition}} ({{CVPR}})}. pp. 989--997.

\bibitem[{Zuo et~al.(2024)Zuo, Xu, Wang, Wang and Kneip}]{Zuo2024TRO}
Zuo YF, Xu W, Wang X, Wang Y and Kneip L (2024) Cross-modal semidense 6-dof
  tracking of an event camera in challenging conditions.
\newblock \emph{IEEE Transactions on Robotics} 40: 1600--1616.

\end{thebibliography}

\end{document}